\pdfoutput=1
\documentclass{article}
\usepackage{preprint,times}

\usepackage{amsmath,amsfonts,bm}

\def\eqref#1{equation~\ref{#1}}
\def\1{\bm{1}}

\DeclareMathAlphabet{\mathsfit}{\encodingdefault}{\sfdefault}{m}{sl}
\SetMathAlphabet{\mathsfit}{bold}{\encodingdefault}{\sfdefault}{bx}{n}

\usepackage{hyperref}
\usepackage{url}

\usepackage{fontawesome5}
\usepackage{multirow}
\usepackage[table]{xcolor}
\usepackage{graphicx}
\usepackage{booktabs}
\usepackage{amsmath,amssymb,amsthm}

\newtheorem{proposition}{Proposition}

\usepackage{subcaption}
\usepackage{longtable}
\usepackage{amssymb}
\usepackage{tabularx}
\usepackage{capt-of}
\usepackage{tcolorbox}
\usepackage{xcolor}
\usepackage{color}
\usepackage{colortbl}
\tcbuselibrary{skins}
\usepackage{algorithm}
\usepackage{algpseudocode}
\newenvironment{qbox}
{\begin{tcolorbox}[enhanced jigsaw, drop shadow=black!50!white,colback=white, width=0.98\linewidth, center, left=2pt,right=2pt,top=1pt,bottom=1pt]}
{\end{tcolorbox}}

\usepackage{wrapfig}
\usepackage{placeins}

\title{See More from Less: Sample-Efficient Generative Feedback for Fine-Grained Visual Understanding}

\author{%
Jiaxuan Zhang$^{1}$, Qianqian Xu$^{2,3,}$\thanks{Corresponding authors.}\hspace{0.2em}, Peisong Wen$^{1}$, Boyu Han$^{1,2}$, \\
\bf Siran Dai$^{4,5}$, Yang Liu$^{1}$, Qingming Huang$^{1,2,*}$ \\[3pt]
\normalfont\small $^{1}$School of Computer Science and Technology, University of Chinese Academy of Sciences \\
\normalfont\small $^{2}$State Key Laboratory of AI Safety, Institute of Computing Technology, Chinese Academy of Sciences \\
\normalfont\small $^{3}$Beijing Academy of Artificial Intelligence \\
\normalfont\small $^{4}$Institute of Information Engineering, Chinese Academy of Sciences \\
\normalfont\small $^{5}$School of Cyber Security, University of Chinese Academy of Sciences \\[2pt]
\normalfont\small\texttt{\{zhangjiaxuan24,liuyang232\}@mails.ucas.edu.cn, daisiran@iie.ac.cn} \\
\normalfont\small\texttt{\{xuqianqian,hanboyu23z\}@ict.ac.cn, \{wenpeisong,qmhuang\}@ucas.ac.cn}
}

\iclrfinalcopy
\begin{document}

\maketitle

\begin{abstract}

Generative feedback can improve the fine-grained visual understanding of Contrastive Language-Image Pre-training (CLIP), but existing methods require substantial data and computation. We identify two sources of sample inefficiency: first, projected representations can collapse toward a shared constant, weakening gradient feedback to CLIP; second, hierarchical information is underutilized, as supervision from only one or a few levels limits feedback per sample, while directly combining multiple levels can introduce conflicting gradients. We propose \textbf{S}ample-efficient \textbf{G}enerative \textbf{F}eedback (\textsc{SGF}) to extract more useful supervision from each training sample. Margin regularization encourages matched conditions to yield lower reconstruction losses than mismatched ones by a positive margin, preserving image-specific information. Hierarchical boosting progressively integrates coarse-to-fine supervision while retaining earlier objectives, giving them time to stabilize before finer supervision is introduced, thereby reducing cross-level interference. Experiments across six CLIP backbones show that \textsc{SGF} achieves state-of-the-art fine-grained perception using only 84K training samples, at least 82\% fewer than prior methods, with a $5.8$--$9.1\times$ training speedup over the fastest competitor, demonstrating its improved sample efficiency. Code and model weights are publicly available at \url{https://github.com/jiaxuanzhang1/SGF}.

\end{abstract}

\section{Introduction}
\label{sec:introduction}

Contrastive Language-Image Pre-training (CLIP)~\citep{radford2021learning} underpins a wide range of visual and multimodal applications, including image classification~\citep{zhang2022tip,zhu2023not,sun2024alpha,hua2025openworldauc} and visual understanding in multimodal large language models (MLLMs)~\citep{liu2023visual,liu2024improved,sun2024emu}. However, its instance-level contrastive objective can favor global semantics over fine-grained visual details~\citep{zhou2022extract,zhong2022regionclip}, such as color and object count. These limitations can propagate to downstream MLLMs, constraining their vision-centric understanding capabilities~\citep{tong2024eyes}.

\begin{figure}[t]
    \centering
    \begin{subfigure}[t]{0.43\linewidth}
        \centering
        \includegraphics[width=\linewidth]{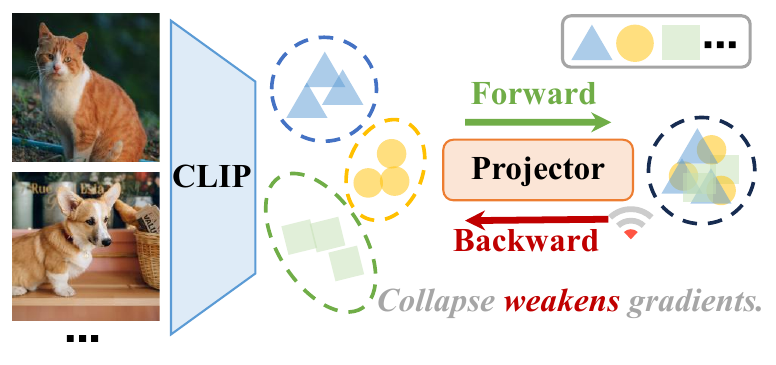}
        \caption{}
        \label{fig:intro_a}
        \vspace{-8pt}
    \end{subfigure}
    \hfill
    \begin{subfigure}[t]{0.25\linewidth}
        \centering
        \includegraphics[width=\linewidth]{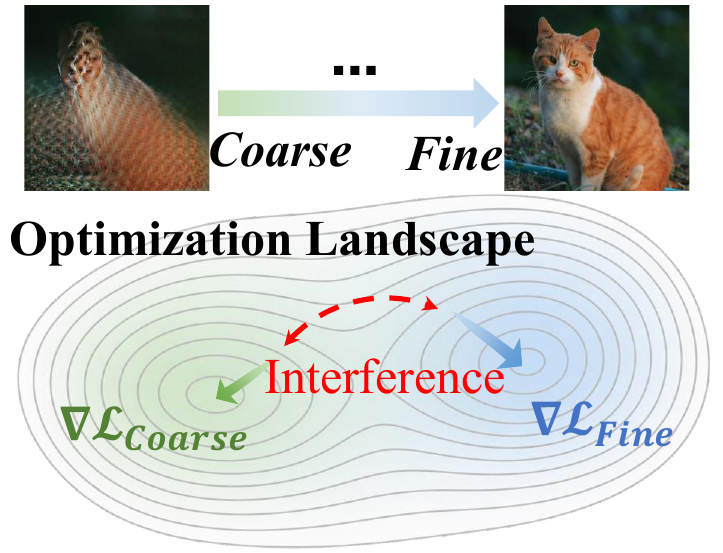}
        \caption{}
        \label{fig:intro_b}
        \vspace{-8pt}
    \end{subfigure}
    \hfill
    \begin{subfigure}[t]{0.27\linewidth}
        \centering
        \includegraphics[width=\linewidth]{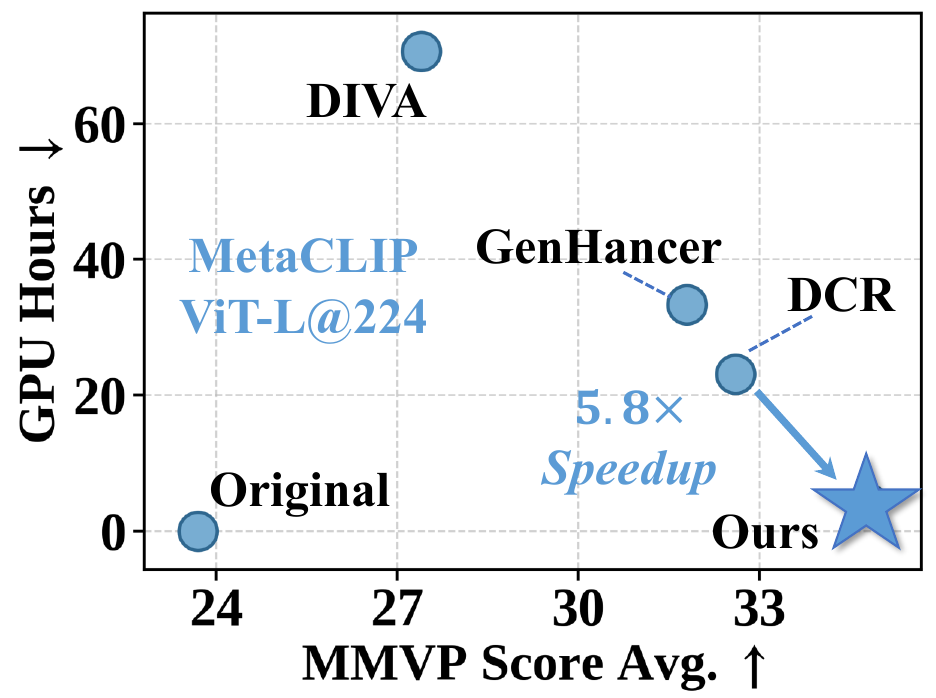}
        \caption{}
        \label{fig:intro_c}
        \vspace{-8pt}
    \end{subfigure}
    \caption{
        (a) Projector outputs collapse, weakening gradient feedback to CLIP.
        (b) Supervision from coarse and fine generation levels can induce conflicting gradients on CLIP.
        (c) \textsc{SGF} achieves state-of-the-art MMVP-VLM performance with substantially lower training cost than prior methods.
    }
    \label{fig:intro}
    \vspace{-8pt}
\end{figure}

Existing efforts improve CLIP's fine-grained perception through detailed vision-text supervision~\citep{zhong2022regionclip,li2022grounded,kim2023region,jing2024fineclip} or additional visual experts~\citep{wysoczanska2024clip,lan2024proxyclip}, which can incur substantial annotation costs or inference overhead. To avoid these costs, recent methods transfer fine-grained visual knowledge to CLIP through generative feedback~\citep{wang2024diva,ma2025genhancer,li2025un2clip,han2026dcr,han2026when}. Specifically, a learnable projector maps CLIP representations into a pretrained generator's conditioning space, and the generator reconstructs the image from projected conditions and intermediate visual inputs. The reconstruction loss is backpropagated through the projector to refine CLIP. Despite their performance gains, these methods require substantial data and computation, sometimes including additional generator training. This raises a question:
\begin{qbox}
\begin{center}
    \textit{Why do existing generative-feedback methods incur such high computational costs?}
\end{center}
\end{qbox}
To answer this question, we examine how generative supervision is delivered to CLIP and identify two sources of sample inefficiency that increase training costs.
\textbf{(1) The alignment projector is prone to representation collapse.} During projector training, only a few generation steps strongly rely on conditioning, while much of the image content can be reconstructed from the generator's learned prior and intermediate visual inputs. Plausible reconstruction is therefore possible with little image-specific conditioning, leaving little incentive to preserve inter-sample distinctions. This allows projected representations to collapse toward a shared constant, potentially weakening gradient feedback to CLIP (Fig.~\ref{fig:intro_a}) and increasing the samples needed for refinement.
\textbf{(2) Existing methods underutilize hierarchical generative information.}
Different generation levels provide complementary coarse-to-fine information, yet existing methods typically supervise each image at only one or a few levels per update, limiting the supervision extracted from each sample and resulting in substantial sample inefficiency. 
Integrating supervision across levels can yield richer feedback per sample; however, direct integration may induce conflicting gradients on CLIP (Fig.~\ref{fig:intro_b}), undermining the potential gains in sample efficiency.
Together, these limitations increase the number of training samples needed for effective CLIP refinement, thereby increasing computational costs.

We propose \textbf{S}ample-efficient \textbf{G}enerative \textbf{F}eedback (SGF), a framework that extracts more effective supervision from each training sample.
To address representation collapse in the projector, we introduce \textbf{Margin Regularization} during projector training, encouraging matched conditions to yield lower reconstruction losses than mismatched ones by a positive margin. 
This encourages image-specific conditioning, alleviating collapse and strengthening feedback from each sample.
To address the underutilization of hierarchical information, we propose \textbf{Hierarchical Boosting}. Instead of relying on only one or a few generation levels per image and update, it progressively incorporates feedback from coarse to fine while retaining previously activated objectives, giving earlier objectives time to stabilize before finer supervision is introduced. This allows each sample to contribute richer multi-level supervision while reducing cross-level interference, thereby improving sample efficiency.

We primarily implement \textsc{SGF} with a visual autoregressive (VAR) model for its high-quality generation and parallel coarse-to-fine supervision. Across six CLIP backbones, \textsc{SGF} achieves state-of-the-art fine-grained perception using only 84K training samples, at least 82\% fewer than prior methods, with a $5.8$--$9.1\times$ training speedup over the fastest competitor (see Fig.~\ref{fig:intro_c} for a representative comparison). These results indicate that \textsc{SGF} extracts more useful supervision from each training sample. We further analyze individual components and validate the framework's applicability to diffusion-based generation.

Our main contributions are summarized as follows:
\begingroup
\setlength{\topsep}{4pt}
\setlength{\partopsep}{0pt}
\setlength{\itemsep}{5pt}
\setlength{\parsep}{0pt}
\setlength{\parskip}{0pt}
\begin{itemize}
    \item We identify and analyze two sources of sample inefficiency in existing generative-feedback methods: representation collapse and underutilized hierarchical information.
    \item We propose \textsc{SGF}, combining margin regularization and hierarchical boosting to improve supervision from each training sample, with theoretical and empirical support.
    \item Across six CLIP backbones, \textsc{SGF} achieves state-of-the-art fine-grained perception using at least 82\% fewer training samples while substantially reducing training costs. Its effectiveness also extends to diffusion-based generation.
\end{itemize}
\endgroup

\section{Related Work}
\label{sec2}

\noindent\clubpenalty=0\relax\textbf{CLIP Models and MLLMs.}
CLIP~\citep{radford2021learning} has become a foundational vision-language model, inspiring numerous follow-up studies that improve its pre-training techniques and model architectures~\citep{fang2024data,sun2023eva,xu2024demystifying,zhai2023sigmoid}. Benefiting from its strong semantic alignment, CLIP has been widely used in various vision and vision-language tasks, such as object detection~\citep{subramanian2022reclip,mu2022slip,zhong2022regionclip,kim2023region}, image segmentation~\citep{zhou2022extract,xu2022simple,xie2022clims,liang2023open}, video understanding~\citep{xu2021videoclip,tang2021clip4caption,lin2022frozen,bose2023movieclip,liu2026from}, and text-to-image generation~\citep{rombach2022high, podell2023sdxl, esser2024scaling, zhang2024var, han2025lightfair}. Moreover, CLIP has promoted the development of MLLMs, where it is commonly adopted as the visual encoder to bridge visual inputs and language models~\citep{liu2023visual,liu2024improved,sun2024emu}. However, since CLIP is trained with image-level contrastive objectives, it tends to capture global semantics while overlooking visual details, resulting in limited fine-grained perception abilities~\citep{zhou2022extract,zhong2022regionclip}. Such limitations can be inherited by CLIP-based MLLMs and further affect their performance~\citep{tong2024eyes}. 
\par\clubpenalty=10000\relax

\noindent\textbf{Generative Models for Representation Learning.}
Beyond conventional self-supervised learning~\citep{dai2025exploring,dai2026improving,liu2025when,liu2026variation}, generative models have recently been explored to improve visual representation learning. One line of work uses generative models as data augmenters to synthesize additional training data~\citep{shipard2023diversity,li2024semantic,tian2023stablerep,lu2026higfa}. Another line leverages generative models for self-supervised reconstruction, encouraging visual encoders to capture fine-grained semantics through generative feedback~\citep{wei2023diffusion,hudson2024soda,chen2025deconstructing}. Since CLIP suffers from weak fine-grained visual perception, recent studies further introduce generative reconstruction to enhance CLIP representations~\citep{wang2024diva,ma2025genhancer,li2025un2clip,han2026dcr,han2026when}. Although these methods improve CLIP's fine-grained understanding, they require substantial data and computation.

\noindent\textbf{Visual Autoregressive Models.}
Visual autoregressive modeling (VAR)~\citep{tian2024visual} reformulates autoregressive image generation as coarse-to-fine next-scale prediction rather than next-token prediction. This paradigm has been adopted by conditional generators such as Infinity~\citep{han2025infinity} and VAR-CLIP~\citep{zhang2024var}. We choose a VAR generator for its high-quality generation and natural support for parallel supervision across coarse-to-fine scales during training.

\section{Preliminary}
\label{sec3}

We first introduce the generative feedback framework in Sec.~\ref{sec:generative_feedback}, then describe the conditional generator used in our main implementation in Sec.~\ref{sec:prelim_infinity}.

\subsection{Generative Feedback for CLIP Enhancement}
\label{sec:generative_feedback}

Given an image $\mathbf I$, the CLIP visual encoder $E_\phi$~\citep{radford2021learning} produces visual tokens $\mathbf v$, which a learnable projector $P_\omega$ maps into the conditioning space of a frozen generative model $G$:
\begin{equation}
    \mathbf v = E_\phi(\mathbf I)
    \in\mathbb{R}^{L_v\times d_v},
    \qquad
    \mathbf c = P_\omega(\mathbf v).
    \label{eq:projected_condition}
\end{equation}
Here, $\phi$ denotes the visual encoder parameters, while $L_v$ and $d_v$ denote the token count and embedding dimension, respectively.

\begin{figure*}[!t]
    \centering
    \includegraphics[width=1.0\textwidth]{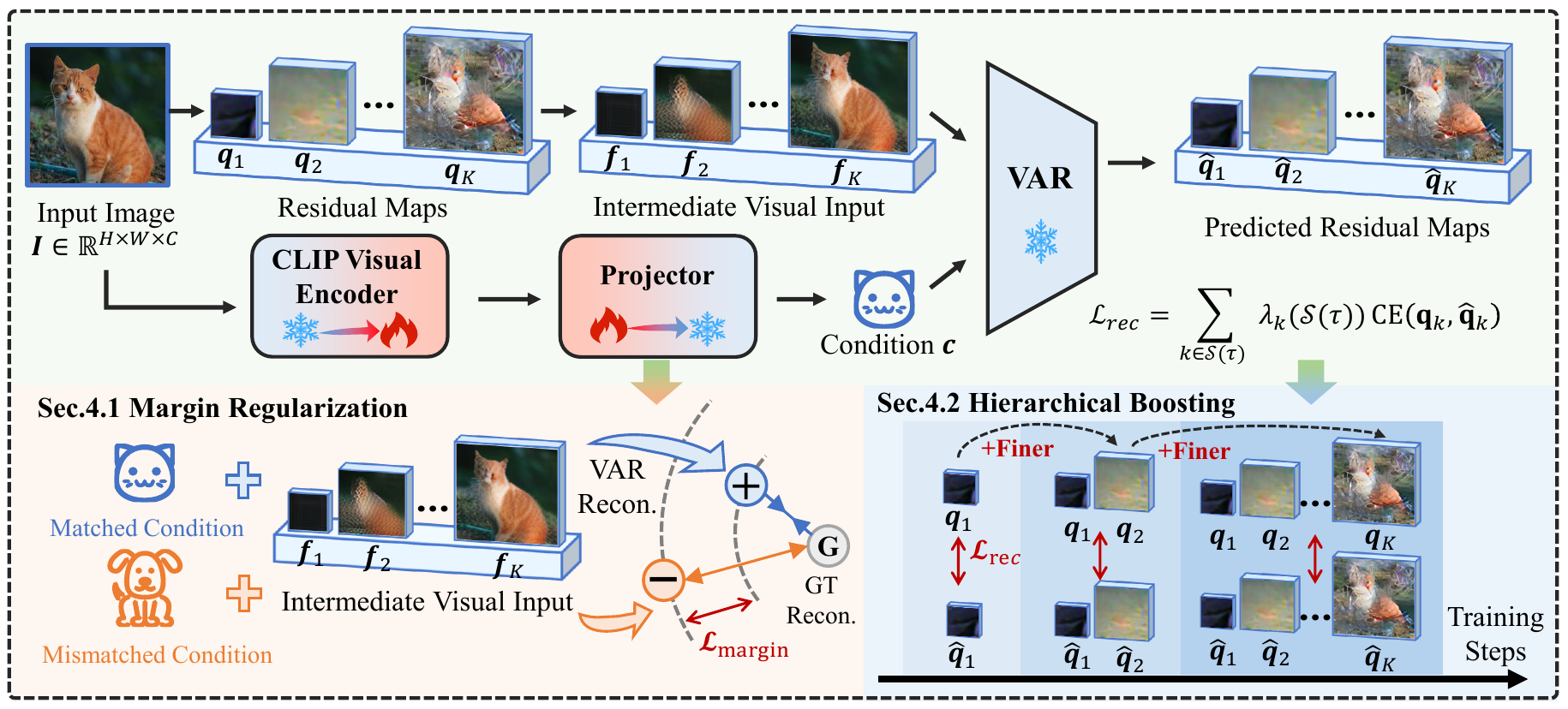}
    \caption{
    Overview of \textsc{SGF}.
    \textbf{Top:} A frozen VAR generator reconstructs images from projected CLIP features and intermediate visual inputs.
    \textbf{Bottom left:} Margin Regularization encourages matched conditions to yield lower reconstruction losses than mismatched ones by a positive margin.
    \textbf{Bottom right:} Hierarchical Boosting progressively introduces finer supervision. 
}
    \label{fig:pipeline}
\end{figure*}

The generator reconstructs the image from $\mathbf c$ and intermediate visual inputs, providing feedback at $K$ generation levels with different visual granularities. With $G$ fixed, let $\ell_k(\mathbf I,\mathbf c)$ denote the reconstruction loss at level $k$, comparing the generator's prediction with the target derived from $\mathbf I$. 
For a mini-batch of $B$ images, let
$\mathbf c_b=P_\omega(E_\phi(\mathbf I_b))$,
and let the nonempty set
$\mathcal S_b\subseteq\{1,\ldots,K\}$
contain the levels selected for image $\mathbf I_b$ in the current update. The reconstruction objective is
\begin{equation}
    \mathcal{L}_{\mathrm{rec}}
    =
    \frac{1}{B}\sum_{b=1}^{B}
    \sum_{k\in\mathcal{S}_b}
    \lambda_k(\mathcal{S}_b)\,
    \ell_k(\mathbf I_b,\mathbf c_b),
    \qquad
    \sum_{k\in\mathcal{S}_b}
    \lambda_k(\mathcal{S}_b)=1,
    \label{eq:general_reconstruction}
\end{equation}
where the weights are nonnegative. This formulation accommodates both single-level and multi-level supervision per image and update.

Following GenHancer~\citep{ma2025genhancer}, we adopt a two-stage training procedure, with the generator frozen throughout.

\noindent\textbf{Stage~1: Projector training.}
We freeze CLIP and train $P_\omega$ with reconstruction feedback to align CLIP features with the generator's conditioning space.

\noindent\textbf{Stage~2: CLIP refinement.}
We freeze the projector and fine-tune $E_\phi$ through LoRA, using reconstruction gradients propagated through the frozen generator and projector.

\subsection{VAR Conditional Generator}
\label{sec:prelim_infinity}

We primarily instantiate the above feedback framework with Infinity~\citep{han2025infinity}, a visual autoregressive (VAR)~\citep{tian2024visual} text-to-image model, for its high-quality generation and parallel coarse-to-fine supervision.
The model uses a T5-encoded text condition $\mathbf c_{\mathrm{T5}}$. Its visual tokenizer encodes an image $\mathbf I$ into $K$ residual maps
$(\mathbf r_1,\ldots,\mathbf r_K)=\mathcal Q(\mathbf I)$
with progressively increasing resolutions $(h_k,w_k)$. At scale $k$, the corresponding discrete labels $\mathbf q_k(\mathbf I)$ serve as prediction targets.

Under teacher forcing, the scale inputs are
\begin{equation}
    \mathbf f_1
    =
    P_{\mathrm{sos}}(\mathbf c_{\mathrm{T5}}),
    \qquad
    \mathbf f_k
    =
    \sum_{i=1}^{k-1}
    \operatorname{resize}
    \bigl(\mathbf r_i,(h_k,w_k)\bigr),
    \quad k>1,
    \label{eq:infinity_scale_input}
\end{equation}
where $P_{\mathrm{sos}}$ maps $\mathbf c_{\mathrm{T5}}$ to the initial feature of the sequence. The condition $\mathbf c_{\mathrm{T5}}$ also provides the keys and values for cross-attention. The VAR predicts the label distributions as
\begin{equation}
    (\widehat{\mathbf q}_1,\ldots,
     \widehat{\mathbf q}_K)
    =
    G(\mathbf f_1,\ldots,\mathbf f_K;
      \mathbf c_{\mathrm{T5}}).
    \label{eq:infinity_forward}
\end{equation}
A block-wise causal mask permits attention only within the current scale and to preceding scales, enabling parallel prediction across all scales in a single teacher-forced forward pass.

To provide reconstruction feedback to CLIP, we replace $\mathbf c_{\mathrm{T5}}$ with the projected condition $\mathbf c$ throughout the generator, including the start-of-sequence feature and cross-attention. Denoting the resulting predictions by
$\widehat{\mathbf q}_k(\mathbf I,\mathbf c)$,
the per-scale loss and the weights in Eq.(\ref{eq:general_reconstruction}) are
\begin{equation}
    \ell_k(\mathbf I,\mathbf c)
    =
    \operatorname{CE}
    \bigl(
        \mathbf q_k(\mathbf I),
        \widehat{\mathbf q}_k(\mathbf I,\mathbf c)
    \bigr),
    \qquad
    \lambda_k(\mathcal S_b)
    =
    \frac{h_kw_k}
         {\sum_{j\in\mathcal S_b}h_jw_j},
    \label{eq:infinity_reconstruction_loss}
\end{equation}
where $\operatorname{CE}$ denotes the mean cross-entropy at each scale, and the weights yield a token-averaged loss over the selected scales.

\begingroup
\setlength{\parskip}{2.5pt plus 1pt minus 0.5pt}
\setlength{\abovedisplayskip}{5pt plus 2pt minus 2pt}
\setlength{\belowdisplayskip}{5pt plus 2pt minus 2pt}
\setlength{\floatsep}{8pt plus 2pt minus 2pt}
\setlength{\intextsep}{8pt plus 2pt minus 2pt}
\section{Method}
\label{sec4}

We propose \textbf{S}ample-efficient \textbf{G}enerative \textbf{F}eedback (\textsc{SGF}) to enhance CLIP's fine-grained visual understanding with greater sample efficiency. Building on the framework in Sec.~\ref{sec:generative_feedback}, we introduce margin regularization to counter representation collapse (Sec.~\ref{sec:margin_regularization}), and hierarchical boosting to integrate complementary supervision with reduced cross-level interference (Sec.~\ref{sec:hierarchical_boosting}).

\subsection{Representation Collapse and Margin Regularization}
\label{sec:margin_regularization}

\noindent\textbf{Representation Collapse.}
During projector training, only a few generation steps strongly rely on conditioning, while much of the image content can be reconstructed from the generator's learned prior and intermediate visual inputs. Plausible reconstruction is therefore possible even when projected conditions carry little image-specific information, leaving little incentive to preserve distinctions across samples. This allows the projected conditions $\mathbf c$ to collapse toward a shared constant.

When the projector is trained using only $\mathcal L_{\mathrm{rec}}$, swapping conditions between images leaves reconstructions nearly unchanged (Fig.~\ref{fig:reg_a}), indicating weak reliance on image-specific conditioning. The projected conditions also exhibit a small radius (Fig.~\ref{fig:reg_b}), revealing limited variation across images and supporting the presence of representation collapse. We observe similar collapse and weak sensitivity to shuffled conditions in DIVA, GenHancer, and DCR (Appendix~\ref{app:ext_cross_method_diagnostics}).

\begin{figure}[t]
    \centering

    \begin{subfigure}[t]{0.58\linewidth}
        \centering
        \includegraphics[width=\linewidth]{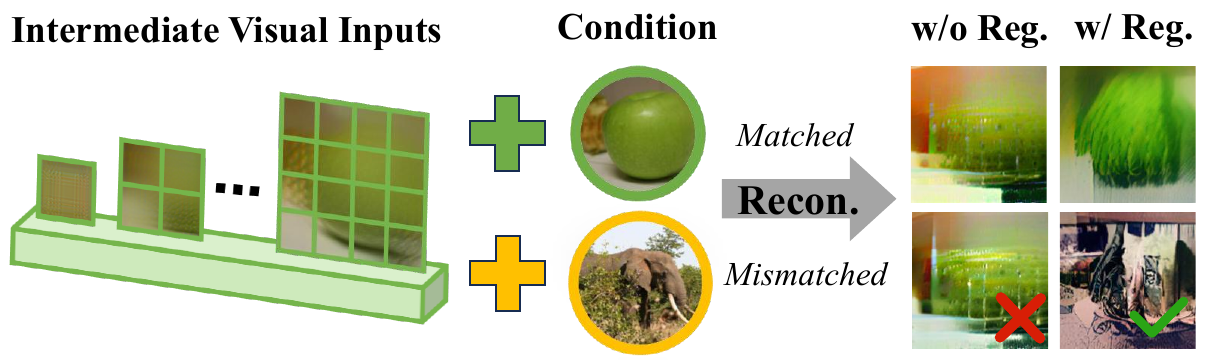}
        \caption{Visualization of reconstruction}
        \label{fig:reg_a}
    \end{subfigure}
    \hfill
    \begin{subfigure}[t]{0.2\linewidth}
        \centering
        \includegraphics[width=\linewidth]{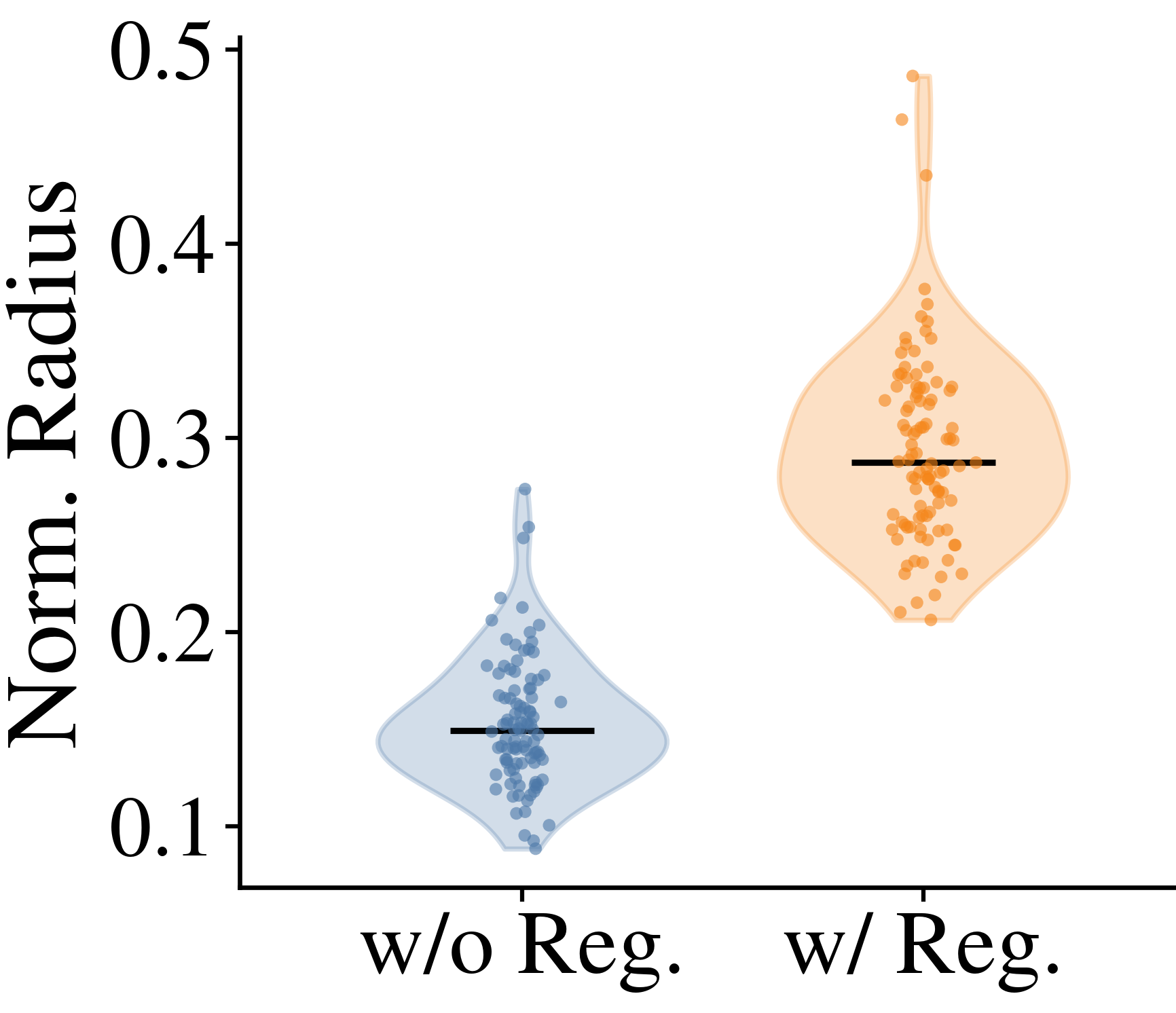}
        \caption{Norm. Radius}
        \label{fig:reg_b} 
    \end{subfigure}
    \hfill
    \begin{subfigure}[t]{0.2\linewidth}
        \centering
        \includegraphics[width=\linewidth]{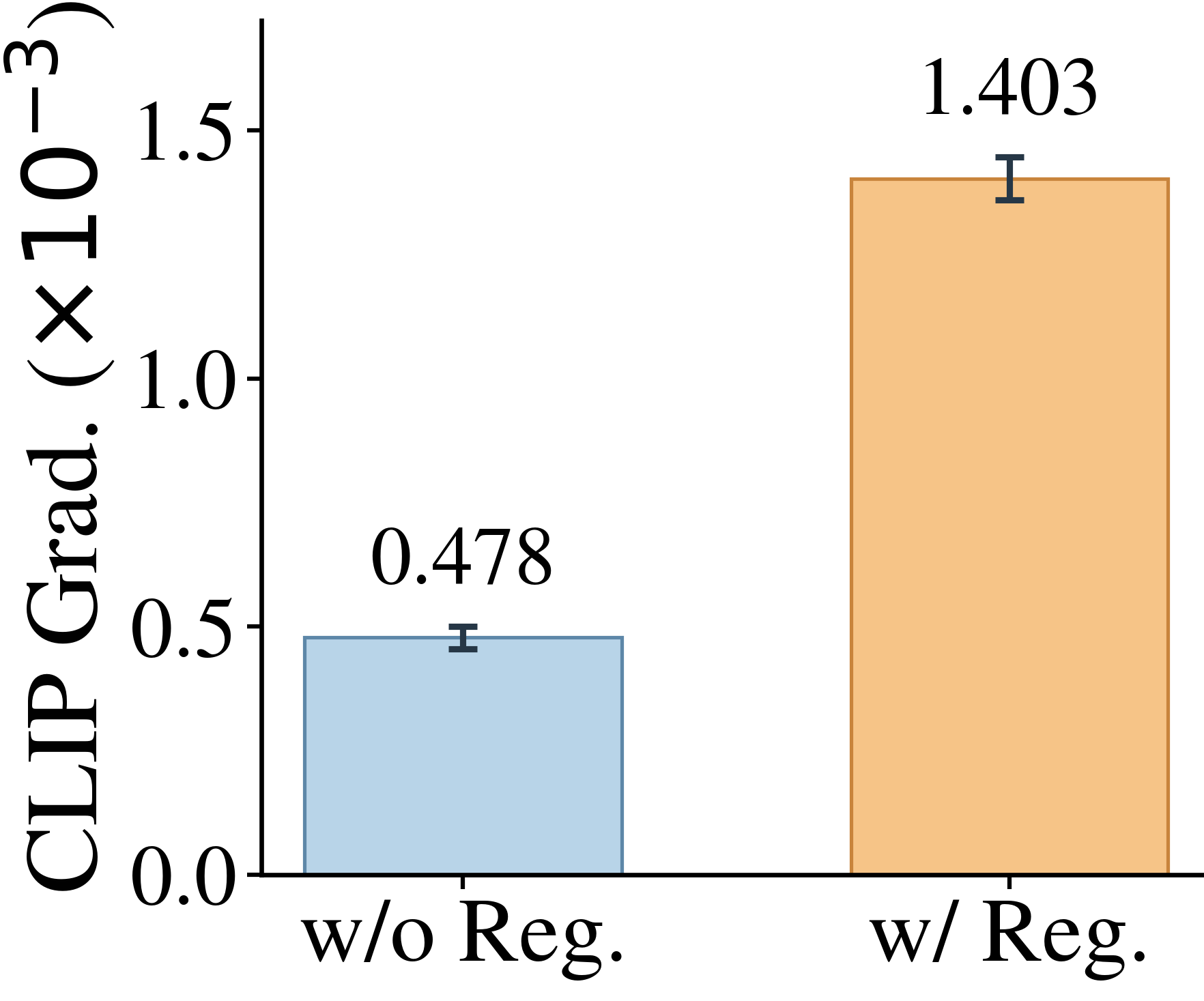}
        \caption{Gradient Strength}
        \label{fig:reg_c}
    \end{subfigure}

    \caption{Effect of margin regularization. (a) It improves reconstruction quality and increases sensitivity to conditions. (b) It enlarges the normalized RMS radius of projected conditions, alleviating representation collapse. (c) It increases the gradient magnitude at CLIP visual features.}
    \label{fig:method_visualization}
\end{figure}

\noindent\textbf{Margin Regularization.}
To preserve image-specific information for effective feedback, we introduce margin regularization in Stage~1. The design principle is that reconstruction should benefit from the correct image condition: matched conditions should yield lower reconstruction losses than mismatched ones by a positive margin.

We shuffle conditions within each batch,
$\mathbf c_b^{\mathrm{shuf}}=\mathbf c_{\pi(b)}$,
where $\pi$ is a random permutation. Each shuffled condition replaces the matched condition in all conditioning pathways, while condition-independent visual inputs and reconstruction targets remain fixed. Using the same selected levels and weights as in Eq.(\ref{eq:general_reconstruction}), we obtain
\begin{equation}
    \mathcal L_{\mathrm{shuf}}
    =
    \frac{1}{B}\sum_{b=1}^{B}
    \sum_{k\in\mathcal S_b}
    \lambda_k(\mathcal S_b)\,
    \ell_k(\mathbf I_b,\mathbf c_{\pi(b)}).
    \label{eq:shuffle_rec_loss}
\end{equation}
We define the reconstruction loss gap as
$\delta=\mathcal L_{\mathrm{shuf}}-\mathcal L_{\mathrm{rec}}$
and encourage a batch-averaged gap of at least $m>0$:
\begin{equation}
    \mathcal L_{\mathrm{margin}}
    =
    [m-\delta]_+,
    \label{eq:shuffle_margin_loss}
\end{equation}
where $[x]_+=\max(x,0)$.
The Stage~1 objective is
\begin{equation}
    \mathcal L_{\mathrm{stage1}}
    =
    \mathcal L_{\mathrm{rec}}
    +
    \lambda_{\mathrm{margin}}\mathcal L_{\mathrm{margin}},
    \label{eq:final_stage1_loss}
\end{equation}
where $\lambda_{\mathrm{margin}}$ controls the regularization strength. More details are in Appendix~\ref{app:sgf_margin_details}.

Proposition~\ref{thm:collapse_gradient} links collapse to gradient feedback and explains the role of margin regularization.

\begin{proposition}[Informal]
\label{thm:collapse_gradient}
Let $\varepsilon$ be the condition radius around its batch mean, $G_c$ the condition-gradient magnitude, and $G_{\mathrm{eff}}$ the covariance-weighted feature-gradient magnitude. For a differentiable projector with linearization error $\eta_P$, assume that linear interpolation from matched to shuffled CLIP features amplifies the effective gradient by at most a factor of $C_{\mathrm{amp}}$. Then,
\begin{equation}
        \frac{[\delta]_+}{C_{\mathrm{amp}}\sqrt{2B}}
    \leq G_{\mathrm{eff}}
    \leq (\varepsilon+\eta_P)G_c.
    \label{eq:collapse_gradient_bound}
\end{equation}
If $L_c>0$ bounds the sensitivity of each image's weighted
reconstruction loss to changes in its condition, then
\begin{equation}
    \varepsilon^2
    \geq
    \frac{[\delta]_+^2}{4L_c^2}.
    \label{eq:condition_variance_bound}
\end{equation}
\end{proposition}

The upper bound explains how collapse can weaken feedback and hinder CLIP refinement. To counter this effect, margin regularization can raise the upper bound on gradient feedback while also increasing its lower bound under the stated assumption. Empirically, it reduces collapse and strengthens feedback (Figs.~\ref{fig:reg_b} and~\ref{fig:reg_c}), while raising the estimated lower bound to about $2.2\times$ its original value (Appendix~\ref{app:sgf_proof_one}), supporting improved sample efficiency.

\subsection{Underutilized Hierarchical Information and Hierarchical Boosting}
\label{sec:hierarchical_boosting}

\begin{wrapfigure}{r}{0.45\textwidth}
    \centering
    \vspace{-8pt}
    \begin{subfigure}[t]{\linewidth}
        \centering
        \includegraphics[width=0.96\linewidth]{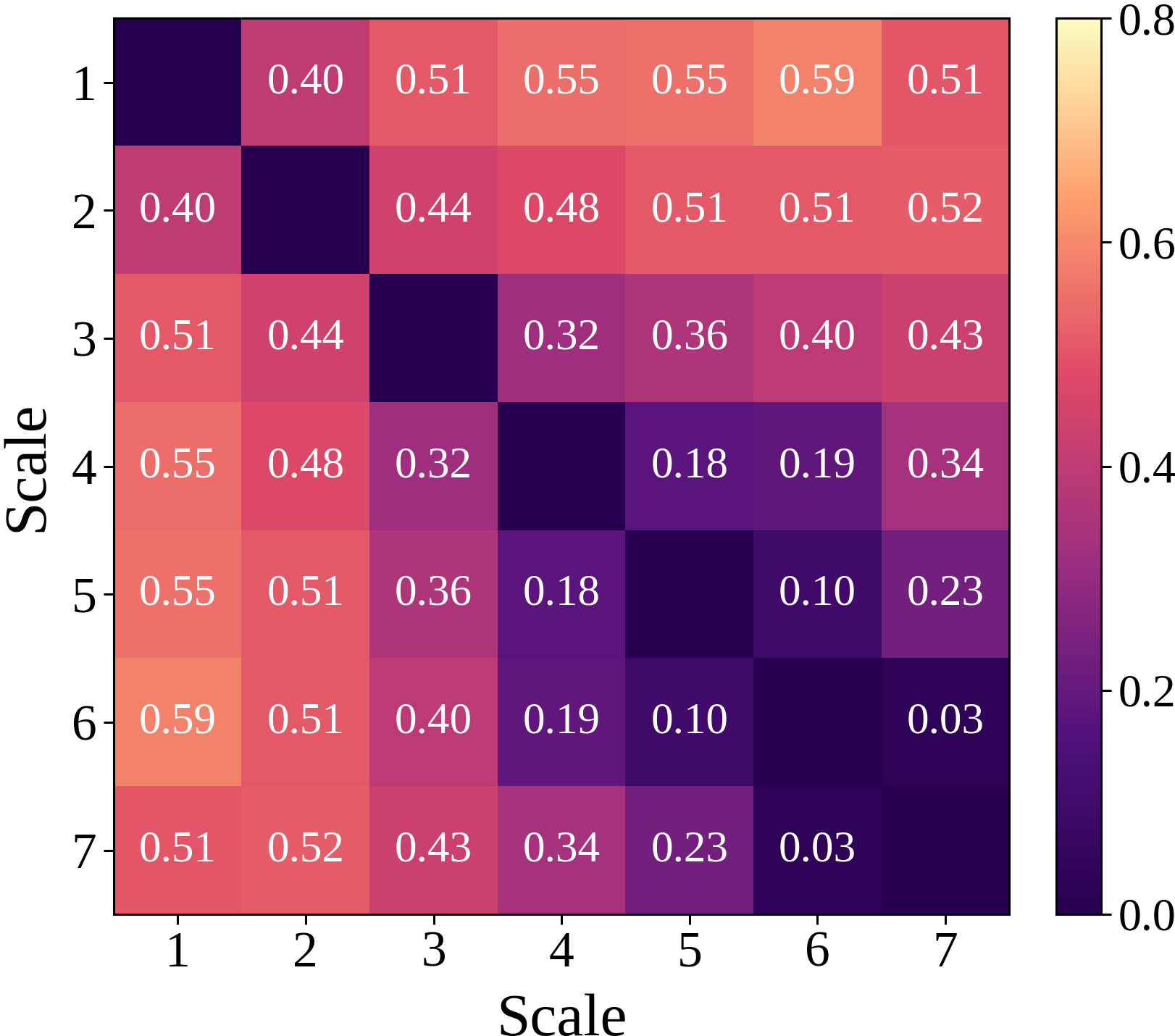}
        \caption{Gradient conflict frequency.}
        \label{fig:grad_conflict}
    \end{subfigure}

    \vspace{3pt}
    \begin{subfigure}[t]{\linewidth}
        \centering
        \includegraphics[width=0.96\linewidth]{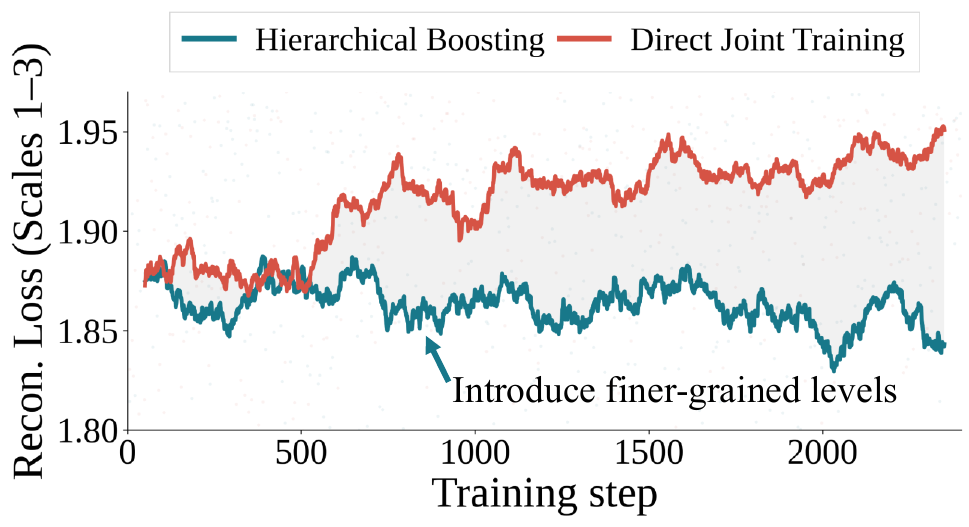}
        \caption{Reconstruction loss at scales 1-3.}
        \label{fig:recon_loss}
    \end{subfigure}
    \caption{
        (a) Frequency of gradient conflicts between generation levels. Higher values indicate more frequent conflicts.
        (b) With Hierarchical Boosting, reconstruction loss at scales 1--3 remains consistently lower.
        }
    \label{fig:scale_boosting}
\end{wrapfigure}

\textbf{Underutilized Hierarchical Information.}
Different generation levels provide complementary information, from coarse structures to fine details. Prior methods often supervise each image at only one or a few levels per update; single-level supervision corresponds to $\mathcal S_b=\{k_b\}$ in Eq.(\ref{eq:general_reconstruction}). This uses only part of the supervision each sample can provide, motivating the integration of multiple levels to improve sample efficiency.

Directly combining these signals, however, can introduce conflicting update directions. Let
$\mathcal L_k(\phi)
=\frac{1}{B}\sum_{b=1}^{B}
\ell_k(\mathbf I_b,\mathbf c_b)$
and
$\mathbf g_k=\nabla_\phi\mathcal L_k(\phi)$
denote the batch-averaged loss at level $k$ and its gradient, where
$\mathbf c_b=P_\omega(E_\phi(\mathbf I_b))$
as defined in Sec.~\ref{sec:generative_feedback}.
Gradients and updates are taken in the vectorized trainable parameter space of the encoder.
For nonzero gradients, we measure their interaction by
\begin{equation}
    S_{i,j}
    =
    \frac{\mathbf g_i^\top\mathbf g_j}
         {\|\mathbf g_i\|_2\|\mathbf g_j\|_2}.
    \label{eq:gradient_similarity}
\end{equation}
We consider the gradients to conflict when $S_{i,j}<0$, indicating competing update directions. Fig.~\ref{fig:grad_conflict} reports the frequency of these conflicts. Similar conflicts also arise across denoising timesteps in existing feedback methods (Appendix~\ref{app:ext_cross_method_diagnostics}). Realizing the benefit of richer supervision therefore also requires limiting interference between levels.

\noindent\textbf{Hierarchical Boosting.}
To obtain richer feedback from each sample while limiting cross-level interference, we progressively expand the set of supervised levels. This schedule exploits the generator's forward dependency: finer predictions are conditioned on earlier coarse structure. We therefore begin with coarse supervision and gradually add finer objectives while retaining the earlier ones. Indexing the levels from coarse to fine, every image at training step $\tau$ uses
\begin{equation}
    \mathcal S_b=\mathcal S(\tau)
    =
    \{1,\ldots,\kappa(\tau)\},
    \label{eq:active_scale_set}
\end{equation}
where $\kappa(\tau)$ is nondecreasing. Substituting this shared active set into Eq.(\ref{eq:general_reconstruction}) gives the reconstruction objective:
\begin{equation}
    \mathcal L_{\mathrm{rec}}(\phi;\tau)
    =
    \sum_{k\in\mathcal S(\tau)}
    \lambda_k(\mathcal S(\tau))\,\mathcal L_k(\phi).
    \label{eq:hierarchical_boosting}
\end{equation}
The weights are normalized over $\mathcal S(\tau)$ and, for Infinity, are given by Eq.(\ref{eq:infinity_reconstruction_loss}).

To determine when to introduce finer supervision, we use each level's information gain as a reference. We estimate this gain from the reduction in cosine distance between intermediate reconstructions and the original image, using frozen CLIP embeddings. More details are provided in Appendix~\ref{app:sgf_hb_details}.

Empirically, Hierarchical Boosting maintains lower coarse-scale losses than direct joint training, and these losses remain stable after finer supervision is introduced (Fig.~\ref{fig:recon_loss}), suggesting reduced interference with earlier objectives. Proposition~\ref{thm:interference_suppression} provides theoretical support for this interpretation: when the accumulated objective for earlier levels has nearly stabilized, its small gradient limits the effect of a new level's update; before stabilization, the new update may cause stronger interference.

\begin{proposition}
\label{thm:interference_suppression}
Let $\phi$ denote the current parameters of the CLIP visual encoder.
At the activation of level $s$, let
$A_{s-1}(\phi)
=\sum_{k=1}^{s-1}\lambda_k\mathcal L_k(\phi)$
and
$B_s(\phi)=\lambda_s\mathcal L_s(\phi)$
denote the weighted losses of the previous levels and the new
level, respectively, with weights fixed at their values after activation.
Define
$\mathbf a=\nabla_\phi A_{s-1}(\phi)$ and
$\mathbf b=\nabla_\phi B_s(\phi)$.
Suppose $A_{s-1}$ is $\beta_A$-smooth and
$\|\mathbf a\|_2,\|\mathbf b\|_2\leq M$.
For fixed $\rho>0$ and $0<\eta\leq 1$,
the marginal interference
\begin{equation}
    \mathcal I_s
    =
    A_{s-1}\bigl(\phi-\eta(\mathbf a+\mathbf b)\bigr)
    -
    A_{s-1}\bigl(\phi-\eta\mathbf a\bigr)
    \label{eq:marginal_interference}
\end{equation}
satisfies
\begin{equation}
    |\mathcal I_s|
    \leq
    \begin{cases}
        C_2\eta^2,
        & \|\mathbf a\|_2\leq\rho\eta
          \quad \text{(second-order bound)}, \\[3pt]
        C_1\eta,
        & \|\mathbf a\|_2>\rho\eta
          \quad \text{(first-order bound)},
    \end{cases}
    \label{eq:interference_cases}
\end{equation}
where $C_1$ and $C_2$ are independent of $\eta$ and depend only
on the fixed $\beta_A$, $M$, and $\rho$.
Thus, when the accumulated objective for earlier levels is
sufficiently close to stationarity, adding a new level has at most
an $O(\eta^2)$ effect in the step size; away from this regime,
$O(\eta)$ interference may remain.
\end{proposition}

\setlength{\textfloatsep}{9pt plus 2pt minus 2pt}
\begin{table}[t]
    \centering
    \caption{Training efficiency across six CLIP backbone configurations.
    We report training sample counts (K), peak GPU memory (GB),
    and GPU hours (h) for each stage and overall.
    Our method consistently requires fewer training samples and
    substantially less training time.}
    \label{tab:efficiency}

       \newcommand{\effcell}[1]{%
        \cellcolor[rgb]{.851,.882,.949}#1%
    }

    \resizebox{0.95\linewidth}{!}{%
    \begin{tabular}{@{}ccl|ccc|ccc|ccc@{}}
        \toprule
        \multirow{2}{*}{CLIP Backbone}
        & \multirow{2}{*}{\#Params}
        & \multirow{2}{*}{Method}
        & \multicolumn{3}{c|}{Stage 1}
        & \multicolumn{3}{c|}{Stage 2}
        & \multicolumn{3}{c}{Overall} \\
        & &
        & Data Num. & GPU Mem. & Time
        & Data Num. & GPU Mem. & Time
        & Data Num. & GPU Mem. & Time \\
        \midrule

        \multirow{5}{*}{\shortstack{OpenAI\\ViT-L/14\\@224}}
        & \multirow{5}{*}{427.6M}
        & DIVA
        & - & - & -
        & - & - & -
        & 2944K & 35.7GB & 67.0h \\
        & & GenHancer
        & 2560K & 35.2GB & 26.6h
        & 1280K & 13.3GB & 6.4h
        & 3840K & 35.2GB & 33.0h \\
        & & un2clip
        & - & - & -
        & - & - & -
        & 2944K & 54.3GB & 156.0h \\
        & & DCR
        & 320K & 42.4GB & 15.6h
        & 147K & 56.6GB & 8.2h
        & 467K & 56.6GB & 23.8h \\
        & & \effcell{SGF}
        & \effcell{60K} & \effcell{20.0GB} & \effcell{2.7h}
        & \effcell{24K} & \effcell{20.0GB} & \effcell{1.2h}
        & \effcell{\textbf{84K}}
        & \effcell{\textbf{20.0GB}}
        & \effcell{\textbf{3.9h}} \\
        \midrule

        \multirow{5}{*}{\shortstack{OpenAI\\ViT-L/14\\@336}}
        & \multirow{5}{*}{427.9M}
        & DIVA
        & - & - & -
        & - & - & -
        & 2944K & 51.5GB & 84.0h \\
        & & GenHancer
        & 2560K & 37.1GB & 41.0h
        & 1280K & 22.6GB & 14.9h
        & 3840K & 37.1GB & 55.8h \\
        & & un2clip
        & - & - & -
        & - & - & -
        & 2944K & 55.3GB & 180.6h \\
        & & DCR
        & 320K & 42.4GB & 16.3h
        & 147K & 71.1GB & 11.8h
        & 467K & 71.1GB & 28.1h \\
        & & \effcell{SGF}
        & \effcell{60K} & \effcell{20.0GB} & \effcell{2.9h}
        & \effcell{24K} & \effcell{20.2GB} & \effcell{1.2h}
        & \effcell{\textbf{84K}}
        & \effcell{\textbf{20.2GB}}
        & \effcell{\textbf{4.1h}} \\
        \midrule

        \multirow{5}{*}{\shortstack{MetaCLIP\\ViT-L/14\\@224}}
        & \multirow{5}{*}{427.6M}
        & DIVA
        & - & - & -
        & - & - & -
        & 2944K & 35.9GB & 70.6h \\
        & & GenHancer
        & 2560K & 35.2GB & 26.9h
        & 1280K & 13.3GB & 6.4h
        & 3840K & 35.2GB & 33.3h \\
        & & un2clip
        & - & - & -
        & - & - & -
        & - & - & - \\
        & & DCR
        & 320K & 42.4GB & 14.9h
        & 147K & 56.6GB & 8.2h
        & 467K & 56.6GB & 23.1h \\
        & & \effcell{SGF}
        & \effcell{60K} & \effcell{20.0GB} & \effcell{2.8h}
        & \effcell{24K} & \effcell{19.5GB} & \effcell{1.2h}
        & \effcell{\textbf{84K}}
        & \effcell{\textbf{20.0GB}}
        & \effcell{\textbf{4.0h}} \\
        \midrule

        \multirow{5}{*}{\shortstack{MetaCLIP\\ViT-H/14\\@224}}
        & \multirow{5}{*}{986.1M}
        & DIVA
        & - & - & -
        & - & - & -
        & 2944K & 63.3GB & 89.6h \\
        & & GenHancer
        & 2560K & 37.5GB & 28.4h
        & 1280K & 18.4GB & 8.2h
        & 3840K & 37.5GB & 36.6h \\
        & & un2clip
        & - & - & -
        & - & - & -
        & - & - & - \\
        & & DCR
        & 320K & 44.5GB & 19.2h
        & 147K & 68.0GB & 10.4h
        & 467K & 68.0GB & 29.6h \\
        & & \effcell{SGF}
        & \effcell{60K} & \effcell{22.1GB} & \effcell{3.1h}
        & \effcell{24K} & \effcell{22.7GB} & \effcell{1.4h}
        & \effcell{\textbf{84K}}
        & \effcell{\textbf{22.7GB}}
        & \effcell{\textbf{4.5h}} \\
        \midrule

        \multirow{5}{*}{\shortstack{SigLIP\\ViT-SO/14\\@224}}
        & \multirow{5}{*}{877.4M}
        & DIVA
        & - & - & -
        & - & - & -
        & 2944K & 52.5GB & 93.6h \\
        & & GenHancer
        & 2560K & 37.6GB & 27.7h
        & 1280K & 14.7GB & 6.9h
        & 3840K & 37.6GB & 34.6h \\
        & & un2clip
        & - & - & -
        & - & - & -
        & - & - & - \\
        & & DCR
        & 320K & 44.0GB & 18.9h
        & 147K & 60.0GB & 8.7h
        & 467K & 60.0GB & 27.6h \\
        & & \effcell{SGF}
        & \effcell{60K} & \effcell{21.8GB} & \effcell{2.8h}
        & \effcell{24K} & \effcell{21.5GB} & \effcell{1.2h}
        & \effcell{\textbf{84K}}
        & \effcell{\textbf{21.8GB}}
        & \effcell{\textbf{4.0h}} \\
        \midrule

        \multirow{5}{*}{\shortstack{SigLIP\\ViT-SO/14\\@384}}
        & \multirow{5}{*}{878.0M}
        & DIVA
        & - & - & -
        & - & - & -
        & 2944K & 60.3GB & 97.4h \\
        & & GenHancer
        & 2560K & 37.6GB & 50.5h
        & 1280K & 31.3GB & 20.4h
        & 3840K & 37.6GB & 70.9h \\
        & & un2clip
        & - & - & -
        & - & - & -
        & 2944K & 59.6GB & 73.9h \\
        & & DCR
        & 320K & 44.1GB & 20.5h
        & 147K & 82.6GB & 15.8h
        & 467K & 82.6GB & 36.3h \\
        & & \effcell{SGF}
        & \effcell{60K} & \effcell{21.8GB} & \effcell{2.8h}
        & \effcell{24K} & \effcell{22.6GB} & \effcell{1.2h}
        & \effcell{\textbf{84K}}
        & \effcell{\textbf{22.6GB}}
        & \effcell{\textbf{4.0h}} \\
        \bottomrule
    \end{tabular}%
    }

\end{table}

\section{Experiments}
\label{sec:experiments}

Our evaluation of \textsc{SGF} centers on three questions.
\textbf{Q1: Efficiency and Effectiveness.} Does \textsc{SGF} make more efficient use of generative feedback to improve CLIP's fine-grained visual understanding?
\textbf{Q2: Ablation.} Do the components of \textsc{SGF} work as intended?
\textbf{Q3: Scalability.} Can \textsc{SGF} be extended to other conditional generative models?
We answer them in Sec.\ref{sec:exp_performance}, Sec.\ref{sec:exp_ablation}, and Sec.\ref{sec:exp_scalability}.

\begin{table}[t]
  \centering
  \renewcommand\arraystretch{0.85}
  \caption{Performance on the MMVP-VLM benchmark. SGF matches or exceeds the best average MMVP-VLM score among the compared methods across all six backbone configurations. The visual patterns are symbolized as: \textbf{\faCompass}: Orientation and Direction, \textbf{\faSearch}: Presence of Specific Features, \textbf{\faSync}: State and Condition, \textbf{\faSortNumericUp}: Quantity and Count, \textbf{\faMapPin}: Positional and Relational Context, \textbf{\faPalette}: Color and Appearance, \textbf{\faCogs}: Structural and Physical Characteristics, \textbf{\faFont}: Texts, \textbf{\faCamera}: Viewpoint and Perspective.}
      
  \resizebox{0.95\linewidth}{!}{
    \begin{tabular}{cccc|ccccccccc|c}
    \toprule
    \textbf{CLIP Backbone} & \textbf{Resol.} & \textbf{\#Params} & \textbf{Method} & \textbf{\faCompass} & \textbf{\faSearch} & \textbf{\faSync} & \textbf{\faSortNumericUp} & \textbf{\faMapPin} & \textbf{\faPalette} & \textbf{\faCogs} & \textbf{\faFont} & \textbf{\faCamera} & \textbf{Avg} \\
    \midrule
    \multirow{6}[1]{*}{OpenAI ViT-L-14} & \multirow{6}[1]{*}{224} & \multirow{6}[1]{*}{427.6M} & Original & 13.3  & 13.3  & 20.0  & 20.0  & 13.3  & 53.3  & 20.0  & 6.7   & 13.3  & 19.2  \\
          &       &       & DIVA  & 13.3  & 20.0  & 40.0  & 6.7   & 20.0  & 53.3  & 46.7  & 20.0  & 13.3  & 25.9  \\
          &       &       & GenHancer & 13.3  & 33.3  & 33.3  & 20.0  & 6.7   & 73.3  & 46.7  & 20.0  & 40.0  & 31.8  \\
          &       &       & un$^2$CLIP & 0.0   & 33.3  & 46.7  & 26.7  & 13.3  & 80.0  & 40.0  & 20.0  & 33.3  & 32.6  \\
          &       &       & DCR & 13.3  & 33.3  & 33.3  & 26.7  & 6.7  & 73.3  & 46.7  & 20.0  & 46.7  & \textbf{33.3}  \\
          &       &       & \cellcolor[rgb]{ .851,  .882,  .957}Ours & \cellcolor[rgb]{ .851,  .882,  .957}13.3  & \cellcolor[rgb]{ .851,  .882,  .957}33.3  & \cellcolor[rgb]{ .851,  .882,  .957}53.3  & \cellcolor[rgb]{ .851,  .882,  .957}26.7  & \cellcolor[rgb]{ .851,  .882,  .957}20.0  & \cellcolor[rgb]{ .851,  .882,  .957}66.7  & \cellcolor[rgb]{ .851,  .882,  .957}40.0  & \cellcolor[rgb]{ .851,  .882,  .957}13.3  & \cellcolor[rgb]{ .851,  .882,  .957}33.3  & \cellcolor[rgb]{ .851,  .882,  .957}\textbf{33.3}  \\
    \midrule
    \multirow{6}[1]{*}{OpenAI ViT-L-14} & \multirow{6}[1]{*}{336} & \multirow{6}[1]{*}{427.9M} & Original & 0.0   & 20.0  & 40.0  & 20.0  & 6.7   & 20.0  & 33.3  & 6.7   & 33.3  & 20.0  \\
          &       &       & DIVA  & 26.7  & 20.0  & 33.3  & 13.3  & 13.3  & 46.7  & 26.7  & 6.7   & 40.0  & 25.2  \\
          &       &       & GenHancer & 6.7   & 20.0  & 33.3  & 20.0  & 6.7   & 73.3  & 53.3  & 26.7  & 26.7  & 29.6  \\
          &       &       & un$^2$CLIP & 6.7   & 33.3  & 46.7  & 13.3  & 13.3  & 80.0  & 40.0  & 20.0  & 20.0  & 30.4  \\
          &       &       & DCR & 13.3  & 26.7  & 33.3  & 20.0  & 6.7  & 73.3  & 46.7  & 33.3  & 26.7  & 31.1  \\
          &       &       & \cellcolor[rgb]{ .851,  .882,  .957}Ours & \cellcolor[rgb]{ .851,  .882,  .957} 6.7 & \cellcolor[rgb]{ .851,  .882,  .957} 33.3 & \cellcolor[rgb]{ .851,  .882,  .957} 40.0 & \cellcolor[rgb]{ .851,  .882,  .957} 20.0 & \cellcolor[rgb]{ .851,  .882,  .957} 13.3 & \cellcolor[rgb]{ .851,  .882,  .957} 66.7 & \cellcolor[rgb]{ .851,  .882,  .957} 53.3 & \cellcolor[rgb]{ .851,  .882,  .957} 13.3 & \cellcolor[rgb]{ .851,  .882,  .957} 40.0 & \cellcolor[rgb]{ .851,  .882,  .957}\textbf{31.9}  \\
    \midrule
    \midrule
    \multirow{6}[1]{*}{MetaCLIP ViT-L-14} & \multirow{6}[1]{*}{224} & \multirow{6}[1]{*}{427.6M} & Original & 13.3  & 6.7   & 66.7  & 6.7   & 33.3  & 46.7  & 20.0  & 6.7   & 13.3  & 23.7  \\
          &       &       & DIVA  & 6.7   & 6.7   & 60.0  & 0.0   & 26.7  & 66.7  & 20.0  & 20.0  & 40.0  & 27.4  \\
          &       &       & GenHancer & 13.3  & 20.0  & 53.3  & 13.3  & 26.7  & 80.0  & 33.3  & 13.3  & 33.3  & 31.8  \\
          &       &       & un$^2$CLIP & -     & -     & -     & -     & -     & -     & -     & -     & -     & - \\
          &       &       & DCR & 20.0 & 20.0 & 53.3 & 13.3 & 26.7 & 80.0 & 33.3 & 13.3 & 33.3 & 32.6 \\
          &       &       & \cellcolor[rgb]{ .851,  .882,  .957}Ours & \cellcolor[rgb]{ .851,  .882,  .957}20.0 & \cellcolor[rgb]{ .851,  .882,  .957}33.3 & \cellcolor[rgb]{ .851,  .882,  .957}73.3 & \cellcolor[rgb]{ .851,  .882,  .957}20.0 & \cellcolor[rgb]{ .851,  .882,  .957}33.3 & \cellcolor[rgb]{ .851,  .882,  .957}46.7 & \cellcolor[rgb]{ .851,  .882,  .957}40.0 & \cellcolor[rgb]{ .851,  .882,  .957}20.0 & \cellcolor[rgb]{ .851,  .882,  .957}26.7 & \cellcolor[rgb]{ .851,  .882,  .957}\textbf{34.8} \\
    \midrule
    \multirow{6}[1]{*}{MetaCLIP ViT-H-14} & \multirow{6}[1]{*}{224} & \multirow{6}[1]{*}{986.1M} & Original & 6.7   & 13.3  & 60.0  & 13.3  & 6.7   & 53.3  & 26.7  & 13.3  & 33.3  & 25.2  \\
          &       &       & DIVA  & 13.3  & 20.0  & 53.3  & 33.3  & 13.3  & 66.7  & 33.3  & 13.3  & 40.0  & 31.8  \\
          &       &       & GenHancer & 20.0  & 20.0  & 66.7  & 26.7  & 26.7  & 66.7  & 33.3  & 20.0  & 53.3  & 37.0  \\
          &       &       & un$^2$CLIP & -     & -     & -     & -     & -     & -     & -     & -     & -     & - \\
          &       &       & DCR & 20.0 & 20.0 & 66.7 & 26.7 & 26.7 & 66.7 & 33.3 & 26.7 & 53.3 & \textbf{37.8} \\
          &       &       & \cellcolor[rgb]{ .851,  .882,  .957}Ours & \cellcolor[rgb]{ .851,  .882,  .957} 13.3 & \cellcolor[rgb]{ .851,  .882,  .957} 33.3 & \cellcolor[rgb]{ .851,  .882,  .957} 60.0 & \cellcolor[rgb]{ .851,  .882,  .957} 26.7 & \cellcolor[rgb]{ .851,  .882,  .957} 26.7 & \cellcolor[rgb]{ .851,  .882,  .957} 80.0 & \cellcolor[rgb]{ .851,  .882,  .957}33.3 & \cellcolor[rgb]{ .851,  .882,  .957} 13.3& \cellcolor[rgb]{ .851,  .882,  .957}53.3 & \cellcolor[rgb]{ .851,  .882,  .957}\textbf{37.8} \\
    \midrule
    \midrule
    \multirow{6}[1]{*}{SigLIP ViT-SO-14} & \multirow{6}[1]{*}{224} & \multirow{6}[1]{*}{877.4M} & Original & 26.7  & 20.0  & 53.3  & 40.0  & 20.0  & 66.7  & 40.0  & 20.0  & 53.3  & 37.8  \\
          &       &       & DIVA  & 13.3  & 26.7  & 60.0  & 46.7  & 13.3  & 73.3  & 53.3  & 26.7  & 53.3  & 40.7  \\
          &       &       & GenHancer & 20.0  & 20.0  & 66.7  & 60.0  & 20.0  & 86.7  & 40.0  & 13.0  & 53.3  & 42.2  \\
          &       &       & un$^2$CLIP & -     & -     & -     & -     & -     & -     & -     & -     & -     & - \\
          &       &       & DCR & 13.3 & 26.7 & 73.3 & 60.0 & 20.0 & 80.0 & 40.0 & 20.0 & 53.3 & 43.0 \\
          &       &       & \cellcolor[rgb]{ .851,  .882,  .957}Ours & \cellcolor[rgb]{ .851,  .882,  .957} 26.7 & \cellcolor[rgb]{ .851,  .882,  .957} 20.0
          & \cellcolor[rgb]{ .851,  .882,  .957} 66.7 & \cellcolor[rgb]{ .851,  .882,  .957} 53.3 & \cellcolor[rgb]{ .851,  .882,  .957} 26.7 & \cellcolor[rgb]{ .851,  .882,  .957} 73.3 & \cellcolor[rgb]{ .851,  .882,  .957} 46.7 & \cellcolor[rgb]{ .851,  .882,  .957} 13.3 & \cellcolor[rgb]{ .851,  .882,  .957} 66.7 & \cellcolor[rgb]{ .851,  .882,  .957}\textbf{43.7} \\
    \midrule
    \multirow{6}[1]{*}{SigLIP ViT-SO-14} & \multirow{6}[1]{*}{384} & \multirow{6}[1]{*}{878.0M} & Original & 20.0  & 26.7  & 60.0  & 33.3  & 13.3  & 66.7  & 33.3  & 26.7  & 53.3  & 37.0  \\
          &       &       & DIVA  & 26.7  & 33.3  & 53.3  & 26.7  & 13.3  & 80.0  & 40.0  & 26.7  & 46.7  & 38.5  \\
          &       &       & GenHancer & 26.7  & 20.0  & 66.7  & 33.3  & 13.3  & 86.7  & 40.0  & 26.7  & 46.7  & 40.0  \\
          &       &       & un$^2$CLIP & 20.0  & 20.0  & 60.0  & 46.7  & 26.7  & 73.3  & 40.0  & 26.7  & 60.0  & 41.5  \\
          &       &       & DCR & 26.7 & 33.3 & 60.0 & 33.3 & 26.7 & 80.0 & 40.0 & 33.3 & 46.7 & 42.2 \\
          &       &       & \cellcolor[rgb]{ .851,  .882,  .957}Ours & \cellcolor[rgb]{ .851,  .882,  .957}26.7 & \cellcolor[rgb]{ .851,  .882,  .957}26.7 & \cellcolor[rgb]{ .851,  .882,  .957}73.3 & \cellcolor[rgb]{ .851,  .882,  .957}40.0 & \cellcolor[rgb]{ .851,  .882,  .957}20.0 & \cellcolor[rgb]{ .851,  .882,  .957}73.3 & \cellcolor[rgb]{ .851,  .882,  .957}33.3 & \cellcolor[rgb]{ .851,  .882,  .957}33.3 & \cellcolor[rgb]{ .851,  .882,  .957}60.0 & \cellcolor[rgb]{ .851,  .882,  .957}\textbf{43.0} \\
    \bottomrule
    \end{tabular}%
    }
\label{tab: mmvp_results}
\end{table}

\noindent\textbf{Implementation details.}
We use pretrained Infinity-2B~\citep{han2025infinity} as the default generative model, keeping its parameters frozen throughout training. Following prior work~\citep{wang2024diva,ma2025genhancer,li2025un2clip,han2026dcr}, we train \textsc{SGF} on CC3M~\citep{sharma2018conceptual}, using 60K samples in Stage~1 and 24K in Stage~2. The main experiments use a single NVIDIA RTX 4090.

\begin{wrapfigure}{r}{0.6\textwidth}
    \centering
    \vspace{-8pt}

    \begin{subfigure}[t]{0.495\linewidth}
        \centering
        \includegraphics[width=\linewidth]{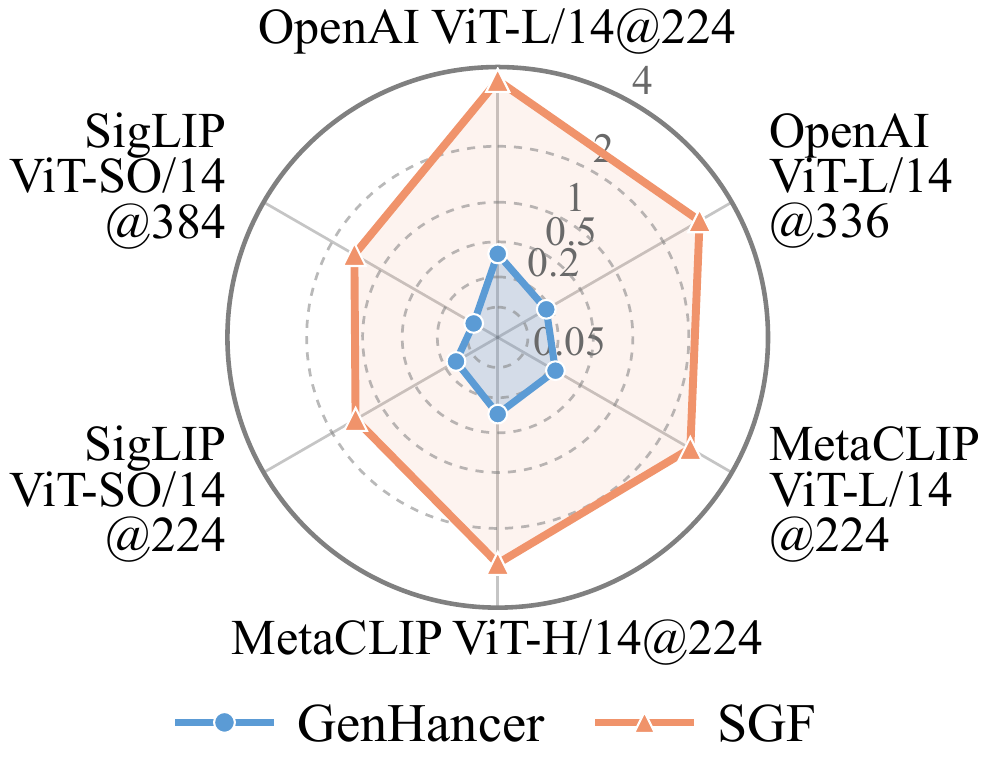}
        \label{fig:radar_genhancer}
    \end{subfigure}\hfill%
    \begin{subfigure}[t]{0.495\linewidth}
        \centering
        \includegraphics[width=\linewidth]{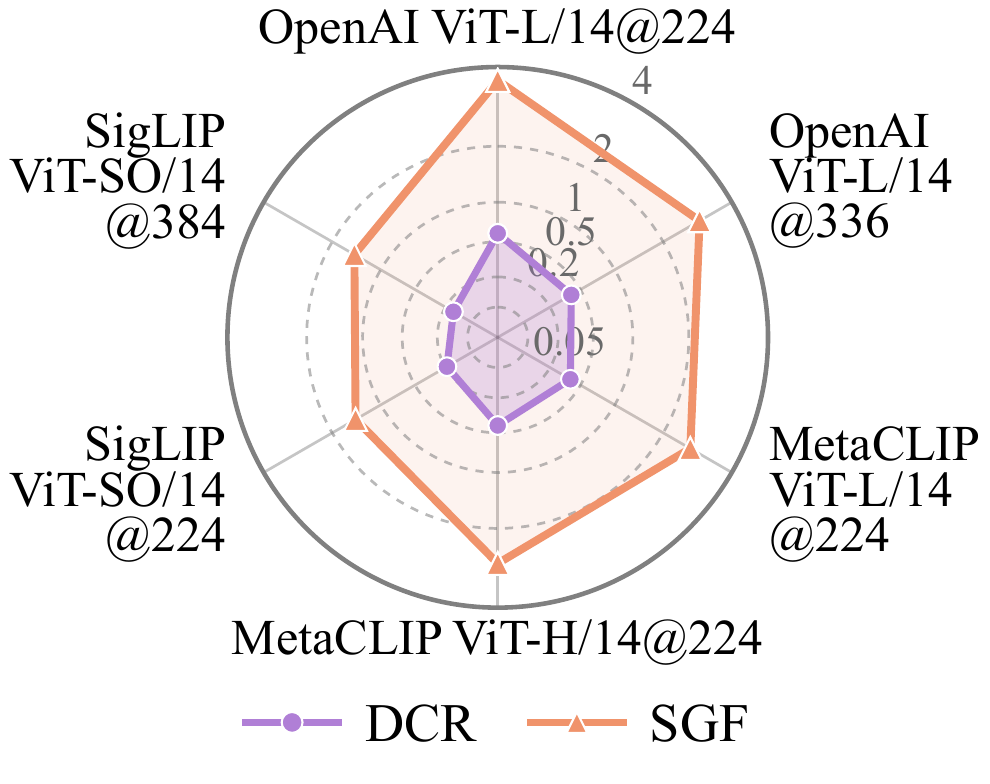}
        \label{fig:radar_dcr}
    \end{subfigure}
    \vspace{-12pt}
    \caption{
        Compute-normalized performance gains across 6 backbones.
        Each axis reports the MMVP score improvement over the original
        backbone divided by GPU hours.
    }
    \vspace{-12pt}
    \label{fig:overall_performance}
\end{wrapfigure}

\noindent\textbf{Competitors.}
We compare \textsc{SGF} with the original CLIP models and four recent generative-feedback methods: DIVA~\citep{wang2024diva}, GenHancer~\citep{ma2025genhancer}, un$^2$CLIP~\citep{li2025un2clip}, and DCR~\citep{han2026dcr}. DIVA and un$^2$CLIP adopt end-to-end training, whereas others follow a two-stage framework, as does \textsc{SGF}.

\noindent\textbf{Evaluation protocol.}
Following prior work~\citep{wang2024diva,ma2025genhancer,han2026dcr}, we evaluate six CLIP backbones: OpenAI CLIP ViT-L/14@224/@336~\citep{radford2021learning}, MetaCLIP ViT-L/14@224 and ViT-H/14@224~\citep{xu2024demystifying}, and SigLIP ViT-SO/14@224/@384~\citep{zhai2023sigmoid}. We measure training efficiency directly on multiple NVIDIA RTX 4090 GPUs, with details in Appendix~\ref{app:sgf_efficiency}. We assess fine-grained visual perception on MMVP-VLM~\citep{tong2024eyes}. We also evaluate CLIP's original capabilities using zero-shot classification accuracy on CIFAR10 and CIFAR100~\citep{krizhevsky2009learning}, ImageNet1k~\citep{deng2009imagenet}, Caltech101~\citep{fei2004learning}, and FGVC-Aircraft~\citep{maji2013fine}, and Recall@5 for image-to-text and text-to-image retrieval on Flickr30k~\citep{young2014image} and COCO~\citep{lin2014microsoft}. To evaluate downstream transfer, we train MLLMs using Vicuna-7B~\citep{zheng2023judging} and the enhanced OpenAI CLIP ViT-L/14@336~\citep{radford2021learning} under the same training configuration as the compared methods, and evaluate them on the benchmarks~\citep{guan2024hallusionbench,li2024naturalbench,li2023evaluating}.

\subsection{Efficiency and Effectiveness}
\label{sec:exp_performance}

\begin{table}[!t]
    \centering
    \caption{Evaluation of CLIP's original capabilities on zero-shot classification and image--text retrieval. Among methods with comparable fine-grained performance, SGF largely retains the pretrained encoders' original capabilities. The champion and runner-up results are highlighted in \textbf{bold} and \underline{underline}, respectively.}
    \label{tab:clip_generalization}
    \newcommand{\capcell}[1]{\cellcolor[rgb]{.851,.882,.957}#1}
    \newcommand{\caporiginal}[1]{\textcolor{gray}{#1}}
    \newcommand{\capgroup}[1]{\begin{tabular}[c]{@{}c@{}}#1\end{tabular}}
    \newcommand{\capdataset}[1]{\rotatebox[origin=c]{60}{\textbf{#1}}}
    \setlength{\tabcolsep}{5pt}
    \renewcommand{\arraystretch}{0.89}
    \resizebox{0.91\linewidth}{!}{%
    \begin{tabular}{@{}cl|c|c|ccccc|cc|cc@{}}
        \toprule
        & & & & \multicolumn{5}{c|}{\capgroup{\textbf{Zero-shot Classification}}}
        & \multicolumn{2}{c|}{\capgroup{\textbf{Image2Text R@5}}}
        & \multicolumn{2}{c}{\capgroup{\textbf{Text2Image R@5}}} \\
        \capgroup{\textbf{CLIP Backbone}} & \capgroup{\textbf{Method}}
        & \capgroup{\textbf{MMVP}\\\textbf{Avg.}}
        & \capgroup{\textbf{Original}\\\textbf{Capabilities}\\\textbf{Avg.}}
        & \capdataset{CIFAR10} & \capdataset{CIFAR100} & \capdataset{ImageNet1k}
        & \capdataset{Caltech101} & \capdataset{Aircraft}
        & \capdataset{Flickr30k} & \capdataset{COCO}
        & \capdataset{Flickr30k} & \capdataset{COCO} \\
        \midrule
        \multirow{6}{*}{\shortstack{OpenAI\\ViT-L/14\\@224}} & \caporiginal{Original} & \caporiginal{19.2} & \caporiginal{76.7} & \caporiginal{95.6} & \caporiginal{75.8} & \caporiginal{75.6} & \caporiginal{86.7} & \caporiginal{31.9} & \caporiginal{97.3} & \caporiginal{79.4} & \caporiginal{87.1} & \caporiginal{61.1} \\
         & DIVA & 25.9 & \textbf{76.7} & 95.5 & 76.3 & 75.5 & 86.8 & 31.7 & 97.2 & 79.7 & 87.0 & 61.0 \\
         & GenHancer & 31.8 & 58.9 & 77.5 & 44.2 & 40.2 & 78.9 & 7.1 & 87.6 & 61.6 & 81.6 & 51.0 \\
         & un$^2$CLIP & \underline{32.6} & 72.8 & 89.0 & 65.6 & 62.4 & 86.8 & 21.9 & 96.7 & 77.5 & 90.2 & 65.5 \\
         & DCR & \textbf{33.3} & 59.9 & 78.7 & 45.3 & 41.4 & 79.5 & 7.4 & 88.9 & 63.5 & 82.2 & 52.1 \\
         & \capcell{Ours} & \capcell{\textbf{33.3}} & \capcell{\underline{75.2}} & \capcell{94.4} & \capcell{75.1} & \capcell{69.8} & \capcell{80.8} & \capcell{30.1} & \capcell{97.1} & \capcell{75.4} & \capcell{89.6} & \capcell{64.7} \\
        \midrule
        \multirow{5}{*}{\shortstack{MetaCLIP\\ViT-L/14\\@224}} & \caporiginal{Original} & \caporiginal{23.7} & \caporiginal{82.7} & \caporiginal{97.6} & \caporiginal{84.1} & \caporiginal{79.2} & \caporiginal{89.9} & \caporiginal{45.2} & \caporiginal{98.7} & \caporiginal{85.0} & \caporiginal{93.6} & \caporiginal{71.4} \\
         & DIVA & 27.4 & \textbf{82.7} & 97.5 & 83.9 & 79.0 & 89.8 & 45.2 & 98.6 & 85.1 & 93.7 & 71.4 \\
         & GenHancer & 31.8 & 63.4 & 86.5 & 60.6 & 42.9 & 81.2 & 11.0 & 86.1 & 64.2 & 82.8 & 55.5 \\
         & DCR & \underline{32.6} & 63.4 & 86.5 & 60.8 & 42.9 & 81.3 & 11.0 & 86.2 & 64.1 & 82.7 & 55.4 \\
         & \capcell{Ours} & \capcell{\textbf{34.8}} & \capcell{\underline{81.7}} & \capcell{97.5} & \capcell{83.8} & \capcell{77.6} & \capcell{90.3} & \capcell{44.8} & \capcell{97.8} & \capcell{81.3} & \capcell{92.7} & \capcell{69.7} \\
        \midrule
        \multirow{6}{*}{\shortstack{SigLIP\\ViT-SO/14\\@384}} & \caporiginal{Original} & \caporiginal{37.0} & \caporiginal{86.1} & \caporiginal{96.7} & \caporiginal{83.4} & \caporiginal{83.1} & \caporiginal{88.8} & \caporiginal{60.6} & \caporiginal{99.7} & \caporiginal{89.9} & \caporiginal{96.1} & \caporiginal{76.9} \\
         & DIVA & 38.5 & \textbf{86.1} & 96.8 & 83.0 & 83.1 & 88.9 & 60.4 & 99.7 & 90.0 & 96.2 & 76.8 \\
         & GenHancer & 40.0 & 84.9 & 93.6 & 75.8 & 80.8 & 89.2 & 58.5 & 99.7 & 90.5 & 96.8 & 78.8 \\
         & un$^2$CLIP & 41.5 & \underline{85.5} & 95.6 & 79.0 & 81.1 & 89.3 & 59.3 & 99.9 & 90.4 & 96.5 & 78.7 \\
         & DCR & \underline{42.2} & 84.9 & 93.6 & 75.8 & 80.9 & 89.2 & 58.9 & 99.7 & 90.6 & 96.8 & 78.8 \\
         & \capcell{Ours} & \capcell{\textbf{43.0}} & \capcell{\textbf{86.1}} & \capcell{96.5} & \capcell{82.9} & \capcell{82.9} & \capcell{88.9} & \capcell{60.6} & \capcell{99.7} & \capcell{90.1} & \capcell{96.3} & \capcell{77.3} \\
        \bottomrule
    \end{tabular}%
    }
\end{table}

\begin{table}[t]
    \centering

    \begin{minipage}[c]{0.45\linewidth}
        \centering
        \includegraphics[width=\linewidth]{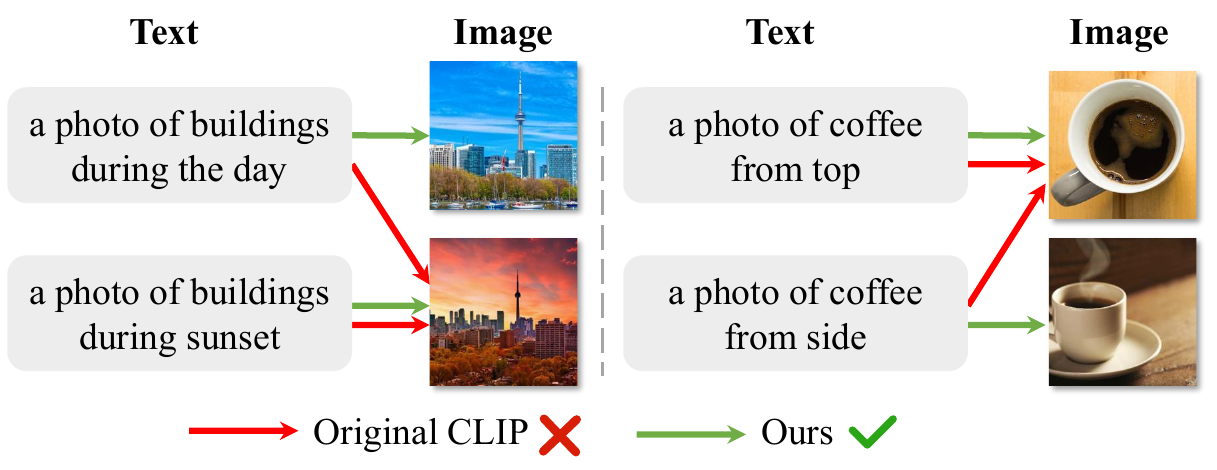}
        \captionof{figure}{Qualitative results on the MMVP-VLM Benchmark.}
        \label{fig:visual}
    \end{minipage}
    \hfill
    \begin{minipage}[c]{0.54\linewidth}
        \centering
        \renewcommand{\arraystretch}{0.9}
        \caption{Performance of MLLMs on various benchmarks.
        The champion and runner-up results are highlighted in
        \textbf{bold} and \underline{underline}, respectively.}
        \label{tab: mllm results}
        \resizebox{0.95\linewidth}{!}{%
        \begin{tabular}{@{}l*{8}{c}@{}}
            \toprule
            \multirow{2}{*}{CLIP}
            & \multicolumn{4}{c}{NaturalBench}
            & \multicolumn{3}{c}{POPE}
            & \multirow{2}{*}{%
                \begin{tabular}{@{}c@{}}
                    Hallusion\\Avg.
                \end{tabular}} \\
            \cmidrule(lr){2-5}
            \cmidrule(lr){6-8}
        
            & Acc & Q-Acc & I-Acc & G-Acc
            & rand & pop & adv & \\
            \midrule
        
            Original
            & 59.6 & 33.0 & 36.1 & 10.9
            & 88.5 & 86.8 & 84.3
            & 21.3 \\
        
            DIVA
            & \underline{65.5} & \underline{36.4}
            & \textbf{41.0} & 11.7
            & \textbf{91.0} & \underline{88.4} & \textbf{84.8}
            & 23.6 \\
        
            GenHancer
            & 63.0 & 28.5 & 31.8 & 8.6
            & 90.5 & 88.2 & \underline{84.6}
            & \underline{24.8} \\
        
            DCR
            & 65.4 & \underline{36.4} & 40.2 & \underline{11.8}
            & \underline{90.6} & 88.1 & 84.2
            & 24.0 \\
        
            \rowcolor[rgb]{.851,.882,.957}
            Ours
            & \textbf{65.6} & \textbf{36.6}
            & \underline{40.6} & \textbf{11.9}
            & \underline{90.6} & \textbf{88.5} & 84.5
            & \textbf{24.9} \\
        
            \bottomrule
        \end{tabular}%
        }
    \end{minipage}
\end{table}

\begin{table}[t]
    \centering
    \vspace{-4pt}
    \begin{minipage}[c]{0.48\linewidth}
        \centering
        \renewcommand{\arraystretch}{0.9}
        \caption{Ablation of Margin Regularization (MR), joint multi-scale supervision (MS), and Hierarchical Boosting (HB).}
        \label{tab:component_ablation}
        \resizebox{0.95\linewidth}{!}{%

        \begin{tabular}{ccc|c|cc}
            \toprule
            \multirow{2}{*}{MR}
            & \multirow{2}{*}{MS}
            & \multirow{2}{*}{HB}
            & Performance
            & \multicolumn{2}{c}{Efficiency} \\
            & & & MMVP Score
            & GPU Mem.
            & GPU Hours \\
            \midrule
        
            -- & -- & --
            & 22.2 & 18.5 GB & 3.3 h \\
        
            $\checkmark$ & -- & --
            & 25.2 & 20.0 GB& 4.7 h \\
        
            -- & $\checkmark$ & --
            & 24.4 & 20.1 GB & 4.6 h \\

            $\checkmark$ & $\checkmark$ & --
            & 26.7 & 20.1 GB & 6.7 h \\

            -- & -- & $\checkmark$
            & 28.1 & 20.1 GB& 3.4 h\\
        
            \rowcolor[rgb]{0.851,0.882,0.949}
            $\checkmark$ & -- & $\checkmark$
            & \textbf{31.9} & 20.2 GB & 4.1 h\\
        
            \bottomrule
        \end{tabular}
        }
    \end{minipage}
    \hfill
    \begin{minipage}[c]{0.48\linewidth}
        \centering
        \includegraphics[width=\linewidth]{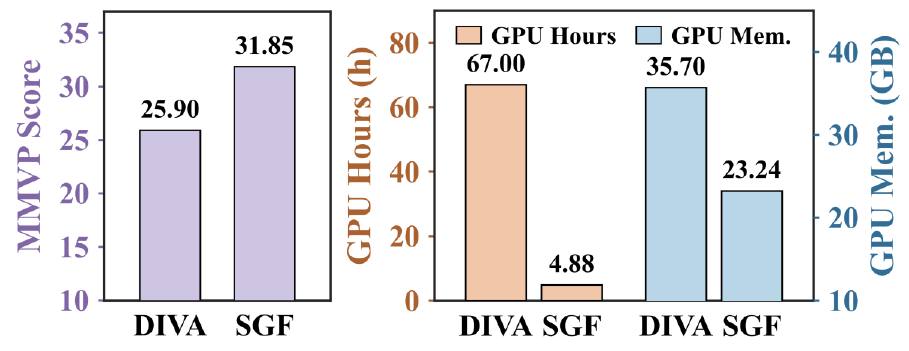}
        \captionof{figure}{Application of SGF in Diffusion. SGF is also effective with a diffusion generator.}
        \label{fig:scalability}
    \end{minipage}
    \vspace{-4pt}
\end{table}

We jointly assess training cost and fine-grained perception to evaluate how efficiently \textsc{SGF} uses generative feedback. Fig.~\ref{fig:overall_performance} reports MMVP-VLM score gains over the original backbones per GPU hour of training. Across all six backbones, \textsc{SGF} achieves greater gains per GPU hour than the compared methods. We first examine its training efficiency, then evaluate the performance achieved with this reduced training budget. We also examine how enhancement affects the encoders' zero-shot classification and image--text retrieval performance.

\noindent\textbf{Efficiency.}
Tab.~\ref{tab:efficiency} shows that \textsc{SGF} substantially reduces training costs and sample requirements. Across the six backbone configurations, the full two-stage pipeline requires only 3.9-4.5 GPU hours, achieving a $5.8$--$9.1\times$ training speedup over the fastest prior method for each configuration. \textsc{SGF} uses a total training budget of 84K samples, compared with 467K-3.84M for prior methods, a reduction of at least 82\%. Further controlled comparisons show that \textsc{SGF} achieves higher MMVP-VLM scores with matched training-sample budgets, including when the methods use the same generator (Appendix~\ref{app:ext_budget}).

\noindent\textbf{Fine-grained perception.}
With this substantially reduced training budget, \textsc{SGF} achieves state-of-the-art performance on MMVP-VLM across all six CLIP backbones (Tab.~\ref{tab: mmvp_results}). 
Specifically, on MetaCLIP ViT-L/14@224, SGF improves the MMVP-VLM score from 23.7 to 34.8.
Qualitative comparisons in Fig.~\ref{fig:visual} further illustrate improved sensitivity to visual details.
The MLLM results in Tab.~\ref{tab: mllm results} show competitive performance relative to other generative-feedback methods. 

\noindent\textbf{Original CLIP capabilities.}
Tab.~\ref{tab:clip_generalization} reports zero-shot classification and retrieval performance across three backbones. Among methods with similar fine-grained accuracy, \textsc{SGF} preserves much of the pretrained encoders' original capabilities. For example, on OpenAI ViT-L/14@224, \textsc{SGF} matches DCR's MMVP-VLM score of 33.3 while retaining a classification and retrieval average of 75.2, close to the original encoder's 76.7 and substantially above DCR's 59.9.

\subsection{Ablation Study}
\label{sec:exp_ablation}

We conduct all ablations on OpenAI CLIP ViT-L/14@336~\citep{radford2021learning}. We ablate margin regularization and Hierarchical Boosting to assess their individual and combined contributions. The naive baseline omits both components and supervises a single generation level per image. To isolate the benefit of progressive scheduling, we also compare against direct multi-scale supervision, which jointly supervises all selected scales from the start.

\noindent\textbf{Effect of Margin Regularization.}
To verify the effect of margin regularization, we compare the normalized RMS radius and gradient magnitude propagated to CLIP features with and without it. These quantities increase to $2\times$ (Fig.~\ref{fig:reg_b}) and $3\times$ (Fig.~\ref{fig:reg_c}) their unregularized values, respectively, indicating reduced collapse and stronger feedback. Moreover, margin regularization raises the estimated lower bound in Proposition~\ref{thm:collapse_gradient} to approximately $2.2\times$ its unregularized value (Appendix~\ref{app:sgf_proof_one}). This improved feedback translates into better fine-grained perception: Tab.~\ref{tab:component_ablation} shows that regularization raises the MMVP-VLM score from 22.2 to 25.2, with a modest increase in training cost.

\noindent\textbf{Effect of Hierarchical Boosting.}
We evaluate whether Hierarchical Boosting reduces cross-level interference and improves sample efficiency. Fig.~\ref{fig:recon_loss} shows that it maintains lower coarse-scale losses than direct joint supervision across levels, even after finer supervision is introduced, suggesting reduced interference with earlier objectives. These benefits translate into a 5.9-point improvement in MMVP-VLM score over the naive baseline (Tab.~\ref{tab:component_ablation}). Hierarchical Boosting also outperforms direct joint multi-scale supervision with and without margin regularization, showing that progressive scheduling yields gains beyond those from multi-scale supervision alone.

\subsection{Scalability}
\label{sec:exp_scalability}

To evaluate its applicability beyond VAR, we implement \textsc{SGF} with Hyper-SD~\citep{ren2024hyper} to enhance OpenAI CLIP ViT-L/14@224~\citep{radford2021learning}. Using the same 84K-sample budget as in our main experiments, \textsc{SGF} requires 97.1\% fewer training samples than DIVA's 2.944M, while achieving a $13.7\times$ training speedup and lower GPU memory usage (Fig.~\ref{fig:scalability}). Despite this substantially smaller training budget, it outperforms DIVA on MMVP-VLM. These results demonstrate that \textsc{SGF}'s sample efficiency and performance benefits extend to diffusion-based generative feedback. Beyond this implementation, incorporating \textsc{SGF} into DIVA, GenHancer, un$^2$CLIP, and DCR improves each framework's MMVP-VLM score under the same 84K-sample budget (Appendix~\ref{app:ext_transfer}).

\section{Conclusion}

We presented \textsc{SGF} to improve CLIP's fine-grained visual understanding through more effective supervision from each sample. Margin regularization alleviates representation collapse, while hierarchical boosting integrates complementary supervision with reduced interference. Our theoretical analysis and ablations support the importance of preserving image-specific feedback and progressively introducing finer supervision. Experiments across six CLIP backbones demonstrate state-of-the-art performance with substantially fewer training samples and lower computational cost. Evaluations of zero-shot classification and retrieval further show that \textsc{SGF} largely preserves the encoders' original capabilities. Its efficiency and fine-grained performance gains also extend to diffusion-based feedback.

\clearpage
\endgroup

\bibliography{references}
\bibliographystyle{references}

\newpage
\appendix
\clearpage
\onecolumn
\appendix

\definecolor{sgfstageone}{RGB}{35,86,142}
\definecolor{sgfstagetwo}{RGB}{152,80,25}
\newtheoremstyle{sgfrestatement}{6pt}{6pt}{\itshape}{}{\bfseries}{.}{.5em}%
  {\thmname{#1}\thmnote{ #3}}
\theoremstyle{sgfrestatement}
\newtheorem*{sgfrestatedproposition}{Proposition}
\theoremstyle{plain}

\providecommand{\sgftocline}[2]{%
  \noindent\hyperref[#1]{#2}\nobreak\dotfill
  \hyperref[#1]{\pageref*{#1}}\par}

\begin{center}
    {\Large\bfseries Appendix}
\end{center}

\section*{Contents}
\begingroup
\setlength{\parskip}{5pt}

\sgftocline{app:sgf_symbols}{\textbf{\ref*{app:sgf_symbols}\quad Symbol Definitions}}

\sgftocline{app:sgf_algorithm}{\textbf{\ref*{app:sgf_algorithm}\quad Algorithm of SGF}}

\sgftocline{app:sgf_proofs}{\textbf{\ref*{app:sgf_proofs}\quad Proofs of the Propositions}}
\sgftocline{app:sgf_proof_one}{\hspace*{1em}\ref*{app:sgf_proof_one}\quad Proof of Proposition~\ref*{thm:collapse_gradient}}
\sgftocline{app:sgf_proof_two}{\hspace*{1em}\ref*{app:sgf_proof_two}\quad Proof of Proposition~\ref*{thm:interference_suppression}}

\sgftocline{app:sgf_implementation}{\textbf{\ref*{app:sgf_implementation}\quad Additional Implementation Details}}
\sgftocline{app:sgf_training}{\hspace*{1em}\ref*{app:sgf_training}\quad Generator Configuration and Two-Stage Training}
\sgftocline{app:sgf_margin_details}{\hspace*{1em}\ref*{app:sgf_margin_details}\quad Margin Regularization}
\sgftocline{app:sgf_hb_details}{\hspace*{1em}\ref*{app:sgf_hb_details}\quad Hierarchical Boosting}
\sgftocline{app:sgf_diffusion}{\hspace*{1em}\ref*{app:sgf_diffusion}\quad Extension to Diffusion}
\sgftocline{app:sgf_diffusion_symbols}{\hspace*{2em}\ref*{app:sgf_diffusion_symbols}\quad Symbol Definitions for SGF with Diffusion}
\sgftocline{app:sgf_diffusion_implementation}{\hspace*{2em}\ref*{app:sgf_diffusion_implementation}\quad Training Implementation}
\sgftocline{app:sgf_diffusion_algorithm}{\hspace*{2em}\ref*{app:sgf_diffusion_algorithm}\quad Training Algorithm}

\sgftocline{app:sgf_settings}{\textbf{\ref*{app:sgf_settings}\quad Additional Experimental Settings}}
\sgftocline{app:sgf_backbones}{\hspace*{1em}\ref*{app:sgf_backbones}\quad CLIP Backbones}
\sgftocline{app:sgf_competitors}{\hspace*{1em}\ref*{app:sgf_competitors}\quad Competitors}
\sgftocline{app:sgf_efficiency}{\hspace*{1em}\ref*{app:sgf_efficiency}\quad Evaluation of Efficiency}
\sgftocline{app:sgf_mmvp}{\hspace*{1em}\ref*{app:sgf_mmvp}\quad Evaluation of Fine-Grained Perception}

\sgftocline{app:sgf_additional_results}{\textbf{\ref*{app:sgf_additional_results}\quad Additional Experimental Results}}
\sgftocline{app:sgf_quantitative_results}{\hspace*{1em}\ref*{app:sgf_quantitative_results}\quad Additional Quantitative Results}
\sgftocline{app:ext_budget}{\hspace*{1em}\ref*{app:ext_budget}\quad Controlled Comparisons of Training Budget and Generator}
\sgftocline{app:ext_transfer}{\hspace*{1em}\ref*{app:ext_transfer}\quad Applying SGF to Existing Feedback Frameworks}
\sgftocline{app:ext_cross_method_diagnostics}{\hspace*{1em}\ref*{app:ext_cross_method_diagnostics}\quad Representation Collapse and Gradient Conflicts in Existing Methods}
\sgftocline{app:ext_seeds}{\hspace*{1em}\ref*{app:ext_seeds}\quad Variation across Training Seeds}
\sgftocline{app:ext_component_analyses}{\hspace*{1em}\ref*{app:ext_component_analyses}\quad Additional Component Analyses}
\sgftocline{app:sgf_qualitative_results}{\hspace*{1em}\ref*{app:sgf_qualitative_results}\quad Additional Qualitative Results}

\sgftocline{app:sgf_future_work}{\textbf{\ref*{app:sgf_future_work}\quad Future Work}}

\endgroup

\clearpage
\section{Symbol Definitions}
\label{app:sgf_symbols}

Tab.~\ref{tab:sgf_symbols} summarizes the main notation used throughout this work.

\begingroup
\renewcommand{\arraystretch}{1.12}
\setlength{\LTleft}{0pt}
\setlength{\LTright}{0pt}
\begin{longtable}{@{}p{0.30\linewidth}p{0.66\linewidth}@{}}
    \caption{Main notation used throughout this work.}
    \label{tab:sgf_symbols}\\
    \toprule
    Symbol & Meaning \\
    \midrule
    \endfirsthead
    \multicolumn{2}{l}{\small Tab.~\thetable\ (continued)}\\
    \toprule
    Symbol & Meaning \\
    \midrule
    \endhead
    \midrule
    \multicolumn{2}{r}{\small Continued on the next page}\\
    \endfoot
    \bottomrule
    \endlastfoot

    $\mathbf I$ & Input image. \\
    $B$ & Batch size. \\
    $E_\phi$ & CLIP visual encoder with parameters $\phi$. \\
    $P_\omega$ & Alignment projector with parameters $\omega$. \\
    $\mathbf v$ & CLIP visual tokens $E_\phi(\mathbf I)$. \\
    $\mathbf c$ & Projected condition $P_\omega(\mathbf v)$. \\
    $\mathbf c_{\mathrm{T5}}$ & Text condition encoded by T5. \\
    $G$ & Frozen conditional generator. \\
    $\mathcal Q$ & Frozen visual multi-scale tokenizer. \\
    $P_{\mathrm{sos}}$ & Mapping from a condition to the initial sequence feature. \\
    $K$ & Number of generation levels. \\
    $(h_k,w_k)$ & Spatial resolution of scale $k$. \\
    $\mathbf r_1,\ldots,\mathbf r_K$ & Residual maps produced by $\mathcal Q(\mathbf I)$. \\
    $\mathbf f_1,\ldots,\mathbf f_K$ & Inputs to the VAR generator under teacher forcing. \\
    $\mathbf q_k(\mathbf I)$ & Discrete prediction targets at scale $k$. \\
    $\widehat{\mathbf q}_k(\mathbf I,\mathbf c)$ & Predicted label distributions at scale $k$. \\
    $\mathcal S(\tau)$ & Shared active levels at training step $\tau$. \\
    $\lambda_k(\mathcal S)$ & Normalized supervision weight of level $k$ within $\mathcal S$. \\
    $\mathbf g_k$ & Gradient of the level-$k$ objective with respect to $\phi$. \\
    $S_{i,j}$ & Cosine similarity between gradients $\mathbf g_i$ and $\mathbf g_j$. \\
    $\pi$ & Permutation of image indices within a batch. \\
    $m$ & Required positive margin between matched and mismatched reconstruction losses. \\
    $\lambda_{\mathrm{margin}}$ & Weight of margin regularization. \\
    $\tau$ & Training step within a stage. \\
    $\kappa(\tau)$ & Finest active level at step $\tau$ in Hierarchical Boosting. \\

\end{longtable}
\endgroup

\clearpage
\section{Algorithm of SGF}
\label{app:sgf_algorithm}

Algorithm~\ref{alg:sgf_training} presents the training procedure for the VAR implementation of \textsc{SGF}, with notation summarized in Appendix~\ref{app:sgf_symbols}.

\begingroup
\providecolor{sgfstageone}{RGB}{35,86,142}
\providecolor{sgfstagetwo}{RGB}{152,80,25}
\begin{algorithm}[!ht]
    \caption{Sample-efficient Generative Feedback with a VAR generator.}
    \label{alg:sgf_training}
    \renewcommand{\algorithmicrequire}{\textbf{Input:}}
    \renewcommand{\algorithmicensure}{\textbf{Output:}}
    \algrenewcommand{\alglinenumber}[1]{\scriptsize\textcolor{black!50}{#1:}}
    \begin{algorithmic}[1]
        \Require Dataset $\mathcal D$; models $E_\phi,P_\omega,G,\mathcal Q,P_{\mathrm{sos}}$;
        resolutions $\{(h_k,w_k)\}_{k=1}^{K}$; batch size $B\geq2$;
        stage lengths $T_1,T_2$ and schedules $\kappa_1,\kappa_2$;
        margin $m>0$ and weight $\lambda_{\mathrm{margin}}>0$.
        \Ensure Enhanced CLIP visual encoder $E_\phi$.
        \State Keep $G,\mathcal Q,P_{\mathrm{sos}}$ frozen throughout training.

        \Function{RecLoss}{$\{\mathbf r_{k,b},\mathbf q_{k,b}\},\{\mathbf c_b\},\mathcal S$}
            \State $\lambda_k(\mathcal S)\gets h_kw_k/\sum_{j\in\mathcal S}h_jw_j$,
            $\quad k\in\mathcal S$.
            \State $\mathbf f_{1,b}\gets P_{\mathrm{sos}}(\mathbf c_b)$.
            \State $\mathbf f_{k,b}\gets\sum_{i=1}^{k-1}
            \operatorname{resize}(\mathbf r_{i,b},(h_k,w_k))$,
            $\quad k\in\mathcal S\setminus\{1\}$.
            \State $(\widehat{\mathbf q}_{k,b})_{k\in\mathcal S}
            \gets G((\mathbf f_{k,b})_{k\in\mathcal S};\mathbf c_b)$.
            \State $\ell_k(\mathbf I_b,\mathbf c_b)\gets
            \operatorname{CE}(\mathbf q_{k,b},\widehat{\mathbf q}_{k,b})$,
            $\quad k\in\mathcal S$.
            \State \Return $\frac{1}{B}\sum_{b=1}^{B}
            \sum_{k\in\mathcal S}\lambda_k(\mathcal S)
            \,\ell_k(\mathbf I_b,\mathbf c_b)$.
        \EndFunction

        \Statex \textcolor{sgfstageone}{\(\triangleright\)\ \textbf{Stage 1: Projector training}}
        \State Freeze $E_\phi$; train $P_\omega$.
        \For{$\tau=1,\ldots,T_1$}
            \State Sample $\{\mathbf I_b\}_{b=1}^{B}\sim\mathcal D$;
            $\quad\mathcal S\gets\{1,\ldots,\kappa_1(\tau)\}$.
            \State $(\mathbf r_{1,b},\ldots,\mathbf r_{K,b})\gets\mathcal Q(\mathbf I_b)$;
            $\quad\mathbf q_{k,b}\gets\mathbf q_k(\mathbf I_b)$.
            \State $\mathbf c_b\gets P_\omega(E_\phi(\mathbf I_b))$;
            sample a random batch permutation $\pi$.
            \State $\mathcal L_{\mathrm{rec}}\gets
            \Call{RecLoss}{\{\mathbf r_{k,b},\mathbf q_{k,b}\},\{\mathbf c_b\},\mathcal S}$; $\quad\mathcal L_{\mathrm{stage1}}\gets\mathcal L_{\mathrm{rec}}$.
            \If{Margin regularization is enabled}
                \State $\mathcal L_{\mathrm{shuf}}\gets
                \Call{RecLoss}{\{\mathbf r_{k,b},\mathbf q_{k,b}\},\{\mathbf c_{\pi(b)}\},\mathcal S}$.
                \State $\delta\gets\mathcal L_{\mathrm{shuf}}-\mathcal L_{\mathrm{rec}}$;
                $\quad\mathcal L_{\mathrm{margin}}\gets[m-\delta]_+$.
                \State $\mathcal L_{\mathrm{stage1}}\gets\mathcal L_{\mathrm{rec}}
                +\lambda_{\mathrm{margin}}\mathcal L_{\mathrm{margin}}$.
            \EndIf
            \State Update $\omega$ using $\nabla_\omega\mathcal L_{\mathrm{stage1}}$.
        \EndFor
        \Statex \textcolor{sgfstageone}{\(\triangleright\)\ \textbf{Stage 2: CLIP refinement}}
        \State Freeze $P_\omega$; enable LoRA training in $E_\phi$.
        \For{$\tau=1,\ldots,T_2$}
            \State Sample $\{\mathbf I_b\}_{b=1}^{B}\sim\mathcal D$;
            $\quad\mathcal S\gets\{1,\ldots,\kappa_2(\tau)\}$.
            \State $(\mathbf r_{1,b},\ldots,\mathbf r_{K,b})\gets\mathcal Q(\mathbf I_b)$;
            $\quad\mathbf q_{k,b}\gets\mathbf q_k(\mathbf I_b)$.
            \State $\mathbf c_b\gets P_\omega(E_\phi(\mathbf I_b))$.
            \State $\mathcal L_{\mathrm{rec}}\gets
            \Call{RecLoss}{\{\mathbf r_{k,b},\mathbf q_{k,b}\},\{\mathbf c_b\},\mathcal S}$.
            \State Update $\phi$ through LoRA using $\nabla_\phi\mathcal L_{\mathrm{rec}}$.
        \EndFor
        \State \Return $E_\phi$.
    \end{algorithmic}
\end{algorithm}
\endgroup

\clearpage
\section{Proofs of the Propositions}
\label{app:sgf_proofs}

\subsection{Proof of Proposition~\ref{thm:collapse_gradient}}
\label{app:sgf_proof_one}

\paragraph{Notation and fixed quantities.}
Fix model parameters, a mini-batch of $B\geq2$ images, and a permutation
$\pi$ of its indices. Vectorize the CLIP features $\mathbf v_b$ and
projected conditions $\mathbf c_b=P_\omega(\mathbf v_b)$. Write the
weighted reconstruction loss for image $\mathbf I_b$ as
\begin{equation}
    \ell_b(\mathbf c)
    =\sum_{k\in\mathcal S_b}\lambda_k(\mathcal S_b)
      \ell_k(\mathbf I_b,\mathbf c),
    \qquad F_b(\mathbf v)=\ell_b(P_\omega(\mathbf v)).
    \label{eq:app_weighted_image_loss}
\end{equation}
The per-image loss excludes the outer batch averaging factor $1/B$.
The image, reconstruction targets, condition-independent visual inputs,
selected levels, weights, and auxiliary random draws remain fixed.
Every condition-dependent computation, including Infinity's initial
sequence feature, is recomputed using the supplied condition.

Let $\bar{\mathbf v}$ and $\bar{\mathbf c}$ be the respective batch means,
and define
\begin{equation}
    \begin{aligned}
        \boldsymbol\Sigma_v
        &=\frac1B\sum_{j=1}^B
          (\mathbf v_j-\bar{\mathbf v})(\mathbf v_j-\bar{\mathbf v})^\top,\\
        \boldsymbol\Sigma_c
        &=\frac1B\sum_{j=1}^B
          (\mathbf c_j-\bar{\mathbf c})(\mathbf c_j-\bar{\mathbf c})^\top,
        \qquad
        \varepsilon^2=\operatorname{tr}(\boldsymbol\Sigma_c).
    \end{aligned}
    \label{eq:app_covariances}
\end{equation}
Thus $\varepsilon$ is the RMS condition radius around the batch mean:
for any constant $\mathbf z$,
\begin{equation}
    \frac1B\sum_{b=1}^B\|\mathbf c_b-\mathbf z\|_2^2
    =\varepsilon^2+\|\bar{\mathbf c}-\mathbf z\|_2^2.
    \label{eq:app_collapse_center}
\end{equation}
At differentiable evaluation points, let
$\mathbf u_b=\nabla_{\mathbf c}\ell_b(\mathbf c_b)$,
$\mathbf J_b=DP_\omega(\mathbf v_b)$, and
$\mathbf h_b=\nabla_{\mathbf v}F_b(\mathbf v_b)=\mathbf J_b^\top\mathbf u_b$.
The gradient magnitudes are
\begin{equation}
    G_c^2=\frac1B\sum_{b=1}^B\|\mathbf u_b\|_2^2,
    \qquad
    G_{\mathrm{eff}}^2=\frac1B\sum_{b=1}^B
    \mathbf h_b^\top\boldsymbol\Sigma_v\mathbf h_b.
    \label{eq:app_gradient_magnitudes}
\end{equation}
These use per-image gradients, rather than gradients already divided by
$B$. The reconstruction loss gap is
\begin{equation}
    \delta=\frac1B\sum_{b=1}^B
       [\ell_b(\mathbf c_{\pi(b)})-\ell_b(\mathbf c_b)]
    =\mathcal L_{\mathrm{shuf}}-\mathcal L_{\mathrm{rec}}.
    \label{eq:app_loss_gap}
\end{equation}

\paragraph{Nonlinear projector and path amplification.}
To account for the practical nonlinear projector, define its centered
within-batch linearization error by
\begin{equation}
    \begin{aligned}
        \mathbf r_{bj}
        &=\mathbf J_b(\mathbf v_j-\bar{\mathbf v})
          -(\mathbf c_j-\bar{\mathbf c}),\\
        \eta_P
        &=\max_{1\leq b\leq B}
          \left(\frac1B\sum_{j=1}^B\|\mathbf r_{bj}\|_2^2\right)^{1/2}.
    \end{aligned}
    \label{eq:app_projector_linearization_error}
\end{equation}
Equivalently, $\mathbf r_{bj}$ is the negative of the centered Taylor
remainder of $P_\omega(\mathbf v_j)$ about $\mathbf v_b$.
In particular, $\eta_P=0$ for a common affine mapping
$P_\omega(\mathbf v)=\mathbf W\mathbf v+\mathbf d$ on a neighborhood of
the batch features. No affine approximation is used in the lower bound.

For $t\in[0,1]$, define feature interpolation paths and their gradients by
\begin{equation}
    \begin{aligned}
        \mathbf v_b(t)&=(1-t)\mathbf v_b+t\mathbf v_{\pi(b)},\\
        \mathbf h_b(t)&=\left.\nabla_{\mathbf v}F_b(\mathbf v)
                          \right|_{\mathbf v=\mathbf v_b(t)},\\
        G_{\mathrm{eff}}(t)
        &=\left(\frac1B\sum_{b=1}^B
        \mathbf h_b(t)^\top\boldsymbol\Sigma_v\mathbf h_b(t)\right)^{1/2}.
    \end{aligned}
    \label{eq:app_feature_interpolation}
\end{equation}
The covariance $\boldsymbol\Sigma_v$ remains fixed at its original-batch
value, so $G_{\mathrm{eff}}(0)=G_{\mathrm{eff}}$.
The actual projector is evaluated along these paths;
$P_\omega(\mathbf v_b(t))$ need not be the linear interpolation of the
endpoint conditions. A path amplification bound is a finite constant
$C_{\mathrm{amp}}\geq1$ satisfying
\begin{equation}
    \sup_{t\in[0,1]}G_{\mathrm{eff}}(t)
    \leq C_{\mathrm{amp}}G_{\mathrm{eff}}(0).
    \label{eq:app_path_amplification}
\end{equation}

\begin{sgfrestatedproposition}[\ref{thm:collapse_gradient} (Formal)]
For a differentiable projector, the quantities above satisfy
\begin{equation}
    G_{\mathrm{eff}}\leq(\varepsilon+\eta_P)G_c.
    \label{eq:app_gradient_upper_bound}
\end{equation}
If every weighted reconstruction loss $\ell_b$ is $L_c$-Lipschitz in its
condition on a domain containing the batch conditions, with $L_c>0$,
then
\begin{equation}
    \varepsilon^2\geq\frac{[\delta]_+^2}{4L_c^2}.
    \label{eq:app_condition_radius_bound}
\end{equation}
If each $F_b$ is continuously differentiable on a neighborhood of its
feature segment, then
\begin{equation}
    \int_0^1G_{\mathrm{eff}}(t)\,dt
    \geq\frac{[\delta]_+}{\sqrt{2B}}
    \geq\frac{[m-\mathcal L_{\mathrm{margin}}]_+}{\sqrt{2B}}.
    \label{eq:app_path_gradient_lower_bound}
\end{equation}
Under the additional amplification condition in
Eq.~\eqref{eq:app_path_amplification},
\begin{equation}
    G_{\mathrm{eff}}(0)
    \geq\frac{[\delta]_+}{C_{\mathrm{amp}}\sqrt{2B}}
    \geq\frac{[m-\mathcal L_{\mathrm{margin}}]_+}
                  {C_{\mathrm{amp}}\sqrt{2B}}.
    \label{eq:app_matched_gradient_lower_bound}
\end{equation}
The upper and radius bounds do not require the amplification condition.
\end{sgfrestatedproposition}

\begin{proof}
\textbf{Upper bound for a nonlinear projector.}
By the definition of the covariance and the triangle inequality for the
RMS norm over $j$,
\begin{align}
    \left[\operatorname{tr}
    (\mathbf J_b\boldsymbol\Sigma_v\mathbf J_b^\top)\right]^{1/2}
    &=\left(\frac1B\sum_{j=1}^B
    \|\mathbf J_b(\mathbf v_j-\bar{\mathbf v})\|_2^2\right)^{1/2}
    \notag\\
    &\leq\left(\frac1B\sum_{j=1}^B
    \|\mathbf c_j-\bar{\mathbf c}\|_2^2\right)^{1/2}
    +\left(\frac1B\sum_{j=1}^B\|\mathbf r_{bj}\|_2^2\right)^{1/2}
    \notag\\
    &\leq\varepsilon+\eta_P.
    \label{eq:app_nonlinear_trace_bound}
\end{align}
The matrix $\mathbf J_b\boldsymbol\Sigma_v\mathbf J_b^\top$ is positive
semidefinite. Applying its trace bound and the chain rule gives
\begin{align}
    G_{\mathrm{eff}}^2
    &=\frac1B\sum_{b=1}^B
      \mathbf u_b^\top\mathbf J_b\boldsymbol\Sigma_v
      \mathbf J_b^\top\mathbf u_b\notag\\
    &\leq\frac1B\sum_{b=1}^B\|\mathbf u_b\|_2^2
       \operatorname{tr}
       (\mathbf J_b\boldsymbol\Sigma_v\mathbf J_b^\top)
    \leq(\varepsilon+\eta_P)^2G_c^2.
\end{align}
Taking square roots proves Eq.~\eqref{eq:app_gradient_upper_bound}.
For a common affine projector, $\eta_P=0$ and
$\boldsymbol\Sigma_c=\mathbf W\boldsymbol\Sigma_v\mathbf W^\top$,
recovering $G_{\mathrm{eff}}\leq\varepsilon G_c$.

\medskip\noindent\textbf{Radius bound from the reconstruction loss gap.}
The Lipschitz and triangle inequalities yield
\begin{align}
    |\delta|
    &\leq\frac{L_c}{B}\sum_{b=1}^B
        \|\mathbf c_{\pi(b)}-\mathbf c_b\|_2\notag\\
    &\leq\frac{L_c}{B}\sum_{b=1}^B
       (\|\mathbf c_{\pi(b)}-\bar{\mathbf c}\|_2
        +\|\mathbf c_b-\bar{\mathbf c}\|_2)\notag\\
    &=\frac{2L_c}{B}\sum_{b=1}^B
       \|\mathbf c_b-\bar{\mathbf c}\|_2
    \leq2L_c\varepsilon.
    \label{eq:app_lipschitz_gap_bound}
\end{align}
Here the equality uses that $\pi$ is a permutation and the final
inequality is Cauchy--Schwarz. Since $[\delta]_+\leq|\delta|$,
squaring proves Eq.~\eqref{eq:app_condition_radius_bound}.
In particular, satisfying $\delta\geq m>0$ gives
$\varepsilon\geq m/(2L_c)>0$, excluding constant conditions.

\medskip\noindent\textbf{Path-integral lower bound.}
Let $\mathbf x_j=\mathbf v_j-\bar{\mathbf v}$ and define
$\mathbf A(t),\mathbf R\in\mathbb R^{B\times B}$ by
\begin{equation}
    A_{bj}(t)=\mathbf h_b(t)^\top\mathbf x_j,
    \qquad
    R_{bj}=\mathbf1_{\{j=\pi(b)\}}-\mathbf1_{\{j=b\}}.
\end{equation}
The fundamental theorem of calculus gives
\begin{align}
    \delta
    &=\int_0^1\frac1B\sum_{b=1}^B
      \mathbf h_b(t)^\top(\mathbf v_{\pi(b)}-\mathbf v_b)\,dt
      \notag\\
    &=\int_0^1\frac{\langle\mathbf A(t),\mathbf R\rangle_F}{B}\,dt.
    \label{eq:app_gap_path_integral}
\end{align}
The definitions imply
\begin{equation}
    \|\mathbf A(t)\|_F^2
    =B\sum_{b=1}^B\mathbf h_b(t)^\top
        \boldsymbol\Sigma_v\mathbf h_b(t)
    =B^2G_{\mathrm{eff}}(t)^2,
    \quad
    \|\mathbf R\|_F^2
    =2\,\#\{b:\pi(b)\ne b\}\leq2B.
\end{equation}
Applying the triangle and Frobenius Cauchy--Schwarz inequalities to
Eq.~\eqref{eq:app_gap_path_integral} yields
\begin{equation}
    |\delta|
    \leq\int_0^1\frac{\|\mathbf A(t)\|_F\|\mathbf R\|_F}{B}\,dt
    \leq\sqrt{2B}\int_0^1G_{\mathrm{eff}}(t)\,dt.
\end{equation}
Since $[\delta]_+\leq|\delta|$, this proves the first inequality of
Eq.~\eqref{eq:app_path_gradient_lower_bound}.

\medskip\noindent\textbf{Matched-point lower bound.}
The amplification assumption gives
\begin{equation}
    \int_0^1G_{\mathrm{eff}}(t)\,dt
    \leq C_{\mathrm{amp}}G_{\mathrm{eff}}(0).
\end{equation}
Combining with the path-integral bound proves the first inequality of
Eq.~\eqref{eq:app_matched_gradient_lower_bound}.
Finally,
$\mathcal L_{\mathrm{margin}}=[m-\delta]_+\geq m-\delta$, so
$[\delta]_+\geq[m-\mathcal L_{\mathrm{margin}}]_+$.
This proves the remaining inequalities in
Eqs.~\eqref{eq:app_path_gradient_lower_bound}
and~\eqref{eq:app_matched_gradient_lower_bound}.
\end{proof}

\paragraph{Interpretation.}
$G_{\mathrm{eff}}$ measures covariance-weighted feature-gradient magnitude within the original batch. For a nonlinear projector, a small
condition radius restricts the stated upper bound when the linearization
error $\eta_P$ is also controlled. In the affine special case, exact
collapse forces $G_{\mathrm{eff}}=0$.

\paragraph{Empirical assessment of the lower bound.}
We evaluated path amplification on 256 samples with batch size $B=2$;
all observed amplification values were at most 4. Using
$C_{\mathrm{amp}}=4$, we estimated the matched-point lower bound
$[\delta]_+/(C_{\mathrm{amp}}\sqrt{2B})$ and measured
$G_{\mathrm{eff}}(0)$ (Table~\ref{tab:mr_gradient_lower_bound}).
Margin regularization raises the estimated lower bound by approximately $2.2\times$ and
the measured effective gradient by approximately $2.0\times$.
The observed amplification values support this estimate on the evaluated
samples.

\begin{table}[htbp]
    \centering
    \caption{Estimated conditional lower bound and measured effective
    feature-gradient magnitude, evaluated on 256 samples with $B=2$ and
    an empirically chosen $C_{\mathrm{amp}}=4$.}
    \label{tab:mr_gradient_lower_bound}
    \begingroup
    \begin{tabular}{lcc}
        \toprule
        Setting & Estimated lower bound & Measured $G_{\mathrm{eff}}$ \\
        \midrule
        w/o MR & $0.533\times10^{-3}$ & $3.105\times10^{-3}$ \\
        w/ MR  & $1.178\times10^{-3}$ & $6.222\times10^{-3}$ \\
        \bottomrule
    \end{tabular}
    \endgroup
\end{table}

\subsection{Proof of Proposition~\ref{thm:interference_suppression}}
\label{app:sgf_proof_two}

\paragraph{Notation.}
During encoder refinement (Stage~2), fix the mini-batch and projector
and write the per-level loss as
\begin{equation*}
    \mathcal L_k(\phi)
    =\frac{1}{B}\sum_{b=1}^{B}
      \ell_k\bigl(\mathbf I_b,P_\omega(E_\phi(\mathbf I_b))\bigr).
\end{equation*}
Gradients and updates are taken with respect to the trainable encoder
parameters. Below, $\lambda_k$ abbreviates
$\lambda_k(\{1,\ldots,s\})$, the normalized weight after level $s$
is activated.

\begin{sgfrestatedproposition}[\ref{thm:interference_suppression}]
Let $\phi$ denote the current parameters of the CLIP visual encoder.
At the activation of level $s$, let
\begin{equation*}
    \begin{aligned}
        A_{s-1}(\phi)
        &=\sum_{k=1}^{s-1}\lambda_k\mathcal L_k(\phi),\\
        B_s(\phi)
        &=\lambda_s\mathcal L_s(\phi)
    \end{aligned}
\end{equation*}
denote the weighted losses of the previous levels and the new
level, respectively, with weights fixed at their values after activation.
Define
\begin{equation*}
    \begin{aligned}
        \mathbf a&=\nabla_\phi A_{s-1}(\phi),\\
        \mathbf b&=\nabla_\phi B_s(\phi).
    \end{aligned}
\end{equation*}
Suppose $A_{s-1}$ is $\beta_A$-smooth and
$\|\mathbf a\|_2,\|\mathbf b\|_2\leq M$.
For fixed $\rho>0$ and $0<\eta\leq1$,
the marginal interference
\begin{equation*}
    \mathcal I_s
    =A_{s-1}\bigl(\phi-\eta(\mathbf a+\mathbf b)\bigr)
     -A_{s-1}\bigl(\phi-\eta\mathbf a\bigr)
\end{equation*}
satisfies
\begin{equation*}
    |\mathcal I_s|
    \leq
    \begin{cases}
        C_2\eta^2,
        & \|\mathbf a\|_2\leq\rho\eta
          \quad\text{(second-order bound)},\\[3pt]
        C_1\eta,
        & \|\mathbf a\|_2>\rho\eta
          \quad\text{(first-order bound)},
    \end{cases}
\end{equation*}
where $C_1$ and $C_2$ are independent of $\eta$ and depend only
on the fixed $\beta_A$, $M$, and $\rho$.
Thus, when the accumulated objective for earlier levels is
sufficiently close to stationarity, adding a new level has at most
an $O(\eta^2)$ effect in the step size; away from this regime,
$O(\eta)$ interference may remain.
\end{sgfrestatedproposition}

\begin{proof}
For brevity, write $A=A_{s-1}$.
By integration along the segment joining the two updated parameters,
\begin{equation}
    \begin{aligned}
        \mathcal I_s
        &=-\eta\int_0^1
          \nabla A\bigl(\phi-\eta\mathbf a-t\eta\mathbf b\bigr)^\top
          \mathbf b\,dt\\
        &=-\eta\mathbf a^\top\mathbf b+r_s.
    \end{aligned}
    \label{eq:app_interference_expansion}
\end{equation}
Smoothness gives the remainder bound
\begin{align}
    |r_s|
    &\leq\beta_A\eta^2\|\mathbf b\|_2
      \int_0^1\|\mathbf a+t\mathbf b\|_2\,dt
      \nonumber\\
    &\leq\beta_A\eta^2
      \left(\|\mathbf a\|_2\|\mathbf b\|_2
      +\frac{1}{2}\|\mathbf b\|_2^2\right)
      \nonumber\\
    &\leq\frac{3}{2}\beta_A M^2\eta^2.
    \label{eq:app_interference_remainder}
\end{align}
Therefore,
\begin{equation}
    |\mathcal I_s|
    \leq\eta\|\mathbf a\|_2\|\mathbf b\|_2
       +\frac{3}{2}\beta_A M^2\eta^2.
    \label{eq:app_interference_general_bound}
\end{equation}
If $\|\mathbf a\|_2\leq\rho\eta$, then
\begin{equation}
    |\mathcal I_s|
    \leq
    \left(\rho M+\frac{3}{2}\beta_A M^2\right)\eta^2
    =C_2\eta^2.
    \label{eq:app_second_order_bound}
\end{equation}
Otherwise, using $\|\mathbf a\|_2,\|\mathbf b\|_2\leq M$
and $0<\eta\leq1$ gives
\begin{equation}
    \begin{aligned}
        |\mathcal I_s|
        &\leq M^2\eta+\frac{3}{2}\beta_A M^2\eta^2\\
        &\leq\left(1+\frac{3}{2}\beta_A\right)M^2\eta
         =C_1\eta.
    \end{aligned}
    \label{eq:app_first_order_bound}
\end{equation}
The resulting constants $C_1$ and $C_2$ depend only on
the fixed quantities $\beta_A$, $M$, and $\rho$, and are independent
of $\eta$.
This proves Eq.(\ref{eq:interference_cases}).
\end{proof}

\paragraph{Interpretation.}
$\mathcal I_s$ isolates the additional effect of the new level's update
on the previous objectives: positive values indicate a larger previous-level
loss than under their own update alone.
If $\mathbf a^\top\mathbf b<0$ at a fixed parameter point,
Eq.(\ref{eq:app_interference_expansion}) has a positive first-order
term, which dominates for sufficiently small $\eta$.
Near stationarity, the condition $\|\mathbf a\|_2\leq\rho\eta$
bounds the additional effect at second order; outside this regime, the
general bound is first order. This conditional result motivates introducing
finer objectives after the earlier ones stabilize.

\clearpage
\section{Additional Implementation Details}
\label{app:sgf_implementation}

\subsection{Generator Configuration and Two-Stage Training}
\label{app:sgf_training}

Both training stages obtain reconstruction supervision from a frozen Infinity-2B~\citep{han2025infinity} generator. We use its $512\times512$ configuration, which comprises ten scales: $(1,1)$, $(2,2)$, $(4,4)$, $(6,6)$, $(8,8)$, $(12,12)$, $(16,16)$, $(20,20)$, $(24,24)$, and $(32,32)$. We find that the first seven scales already provide effective supervision for CLIP, while subsequent scales mainly refine textures with limited additional semantic information. We therefore restrict supervision to the first seven scales in both stages, with $\mathcal S(\tau)\subseteq\{1,\ldots,7\}$. Tab.~\ref{tab:sgf_training_config} summarizes the training configurations.

\noindent\textbf{Stage~1: Projector training.}
Following GenHancer~\citep{ma2025genhancer} and DCR~\citep{han2026dcr}, we use only the global visual token, corresponding to the \texttt{[CLS]} token when available. We repeat this token to the conditioning sequence length $L$ before passing it to $P_\omega$. The projector is a two-layer MLP with GELU between the linear layers and LayerNorm applied before the first and after the second linear layer. It maps each token to the condition dimension $C$, producing $\mathbf c\in\mathbb R^{L\times C}$. Hierarchical Boosting is also enabled during projector training. We train for 15,000 parameter updates with 4 samples per update, processing 60K training samples.

\noindent\textbf{Stage~2: CLIP refinement.}
We use LoRA with rank 16 to adapt the CLIP visual encoder. We train for 6,000 parameter updates with 4 samples per update, processing 24K training samples.

\begin{table}[!ht]
    \centering
    \caption{Training configuration of \textsc{SGF} with Infinity-2B.}
    \label{tab:sgf_training_config}
    \small
    \renewcommand{\arraystretch}{1.}
    \begin{tabularx}{0.7\linewidth}{@{\extracolsep{\fill}}lcc@{}}
        \toprule
        Setting & Stage~1 & Stage~2 \\
        \midrule
        Learning rate & $4.0 \times 10^{-5}$ & $1.5 \times 10^{-5}$ \\
        Batch size & $4$ & $4$ \\ 
        Training steps & $15000$ & $6000$ \\
        Training samples & $60K$ & $24K$ \\
        Optimizer & Adam & Adam \\
        Weight decay & $0.01$ & $0.01$ \\
        Margin regularization & \checkmark & -- \\
        Hierarchical Boosting & \checkmark & \checkmark \\
        \bottomrule
    \end{tabularx}
\end{table}

\subsection{Margin Regularization}
\label{app:sgf_margin_details}
We detail the implementation of margin regularization during projector training. Matched and shuffled conditions are evaluated on the same images, active scales, and normalized weights. Reconstruction targets and visual inputs independent of the condition remain fixed, while all conditioning pathways, including the initial feature and cross-attention, use the condition supplied to each branch. Gradients from both branches update the projector.

In practice, we activate margin regularization only when the finest active scale is at most 5. By the time finer scales are introduced, the projector has already learned to encode image-specific information. We therefore disable regularization and omit the shuffled forward pass thereafter, avoiding its additional computational cost at finer scales.

We apply the hinge penalty to the batch-averaged loss gap, with a default margin of $m=0.05$ and regularization weight of $\lambda_{\mathrm{margin}}=0.5$.

\subsection{Hierarchical Boosting}
\label{app:sgf_hb_details}
We detail how the activation schedule for Hierarchical Boosting is constructed. We first estimate the additional visual information contributed by each scale to guide the allocation of training intervals. Let $\widehat{\mathbf I}_k$ denote the image decoded from the accumulated residuals after adding scale $k$. Using $E_\phi$ with its pretrained parameters frozen during calibration, we compute
\begin{equation}
    \begin{aligned}
        d_k
        &=
        1-\operatorname{cos}\!\left(
            E_\phi(\widehat{\mathbf I}_k),
            E_\phi(\mathbf I)
        \right), \\
        \Delta_k
        &=
        d_{k-1}-d_k,
        \qquad k=2,\ldots,K,
    \end{aligned}
    \label{eq:app_scale_information_gain}
\end{equation}
where cosine similarity is computed between the encoder's global image embeddings. A larger $\Delta_k$ indicates a greater contribution from scale $k$ in CLIP's embedding space. We average these gains over calibration images to guide the initial allocation, assigning longer training intervals to scales with larger gains.

Considering that the pretrained CLIP encoder may overlook finer visual details, we further allocate additional updates to intervals with finer supervision while keeping each stage's total training budget fixed. New scales are activated at the boundaries of the resulting intervals. Tab.~\ref{tab:sgf_activation_schedule} reports the schedule used in Stage~2.

\begin{table}[!ht]
    \centering
    \caption{Hierarchical Boosting schedule. Each active set is retained until the next activation.}
    \label{tab:sgf_activation_schedule}
    \small
    \renewcommand{\arraystretch}{1.12}
    \begin{tabular*}{0.4\linewidth}{@{\extracolsep{\fill}}cl@{}}
        \toprule
        Training step $\tau$ & Active scales $\mathcal S(\tau)$ \\
        \midrule
        0     & $\{1,2,3\}$ \\
        800   & $\{1,2,3,4,5\}$ \\
        2,400 & $\{1,2,3,4,5,6\}$ \\
        3,600 & $\{1,2,3,4,5,6,7\}$ \\
        \bottomrule
    \end{tabular*}
\end{table}

\subsection{Extension to Diffusion}
\label{app:sgf_diffusion}

We extend \textsc{SGF} to Stable Diffusion v1.5~\citep{rombach2022high} with the Hyper-SD weights~\citep{ren2024hyper}, enhancing OpenAI CLIP ViT-L/14@224. Its compact set of generation timesteps makes it practical to combine supervision from multiple noise levels within our GPU memory budget. We first summarize the additional notation in Sec.~\ref{app:sgf_diffusion_symbols}, then describe the implementation in Sec.~\ref{app:sgf_diffusion_implementation} and provide the training algorithm in Sec.~\ref{app:sgf_diffusion_algorithm}.

\subsubsection{Symbol Definitions for SGF with Diffusion}
\label{app:sgf_diffusion_symbols}

We retain the notation in Appendix~\ref{app:sgf_symbols}, including the image $\mathbf I$, visual features $\mathbf v$, projected condition $\mathbf c$, encoder $E_\phi$, projector $P_\omega$, and generator $G$. The dataset $\mathcal D$, batch size $B$, and training step $\tau$ also retain their meanings. 

\begin{table}[!ht]
    \centering
    \caption{Additional notation for the diffusion implementation of \textsc{SGF}.}
    \label{tab:sgf_diffusion_symbols}
    \small
    \renewcommand{\arraystretch}{1.10}
    \begin{tabularx}{\linewidth}{@{}p{0.25\linewidth}X@{}}
        \toprule
        Symbol & Meaning \\
        \midrule
        $\mathbf z_0$ & Clean latent sampled from the VAE posterior and scaled. \\
        $t$ & A diffusion timestep from the candidate sequence. \\
        $\bar\alpha_t$ & Cumulative signal coefficient at timestep $t$. \\
        $\boldsymbol\epsilon_t$ & Standard Gaussian noise sampled for timestep $t$. \\
        $\mathbf z_t$ & Noisy latent at timestep $t$. \\
        $\widehat{\boldsymbol\epsilon}_t$ & Noise predicted by the conditional UNet. \\
        \bottomrule
    \end{tabularx}
\end{table}

\subsubsection{Training Implementation}
\label{app:sgf_diffusion_implementation}

We use Stable Diffusion v1.5 with Hyper-SD weights for 8 steps sampling. Its sampling timesteps define the candidate supervision levels:
\begin{equation}
    (t_1,\ldots,t_K)
    =
    (999,874,749,624,499,374,249,124).
    \label{eq:app_diffusion_timesteps}
\end{equation}

Given an image $\mathbf I_b$, the VAE produces its clean latent $\mathbf z_{b,0}$ after latent scaling, while the projector maps its CLIP features to the condition $\mathbf c_b=P_\omega(E_\phi(\mathbf I_b))$. For each selected timestep $t$, we independently sample standard Gaussian noise $\boldsymbol\epsilon_{b,t}$ and construct the noisy input
\begin{equation}
    \mathbf z_{b,t}
    =
    \sqrt{\bar\alpha_t}\,\mathbf z_{b,0}
    +
    \sqrt{1-\bar\alpha_t}\,\boldsymbol\epsilon_{b,t}.
    \label{eq:app_diffusion_noisy_latent}
\end{equation}
The conditional UNet predicts the added noise from $\mathbf z_{b,t}$, $t$, and $\mathbf c_b$, yielding the feedback loss
\begin{equation}
    \ell_t(\mathbf I_b,\mathbf c_b)
    =
    \frac{1}{D_z}
    \left\|
        G(\mathbf z_{b,t},t;\mathbf c_b)
        -
        \boldsymbol\epsilon_{b,t}
    \right\|_2^2,
    \label{eq:app_diffusion_level_loss}
\end{equation}
where $D_z$ is the number of latent elements. Following Sec.~\ref{sec:generative_feedback}, reconstruction gradients first train the projector with CLIP frozen in Stage~1, then refine CLIP with the projector frozen in Stage~2.

\noindent\textbf{Margin Regularization.}
We apply the same regularization as in the VAR implementation. 

\noindent\textbf{Hierarchical Boosting.}
In both stages, we progressively introduce supervision from higher to lower noise levels while retaining previously activated levels. At step $\tau$ of stage $j$, the active timesteps are $\mathcal T_j(\tau)=\{t_1,\ldots,t_{\kappa_j(\tau)}\}\subseteq \{t_1,\ldots,t_K\}$. All active timesteps receive equal weights, giving
\begin{equation}
    \mathcal L_{\mathrm{rec}}
    =
    \frac{1}{B|\mathcal T_j(\tau)|}
    \sum_{b=1}^{B}
    \sum_{t\in\mathcal T_j(\tau)}
    \ell_t(\mathbf I_b,\mathbf c_b).
    \label{eq:app_diffusion_reconstruction}
\end{equation}
The noisy inputs at different timesteps are constructed independently from the same clean latent and processed in parallel along the batch dimension. Their losses jointly contribute to each parameter update.

\subsubsection{Training Algorithm}
\label{app:sgf_diffusion_algorithm}

For clarity, Algorithm~\ref{alg:sgf_diffusion_training} provides the pseudocode for the diffusion implementation of \textsc{SGF}.
\begingroup
\providecolor{sgfstageone}{RGB}{35,86,142}
\providecolor{sgfstagetwo}{RGB}{152,80,25}
\begin{algorithm}[!ht]
    \caption{Sample-efficient Generative Feedback with a diffusion generator.}
    \label{alg:sgf_diffusion_training}
    \small
    \renewcommand{\algorithmicrequire}{\textbf{Input:}}
    \renewcommand{\algorithmicensure}{\textbf{Output:}}
    \algrenewcommand{\alglinenumber}[1]{\scriptsize\textcolor{black!50}{#1:}}
    \begin{algorithmic}[1]
        \Require Dataset $\mathcal D$; models $E_\phi,P_\omega,G$ and a pretrained VAE;
        candidate timesteps $(t_1,\ldots,t_K)$ and coefficients
        $\{\bar\alpha_{t_k}\}_{k=1}^{K}$; batch size $B\geq2$;
        stage lengths $T_1,T_2$; schedules $\kappa_1,\kappa_2$;
        margin $m$ and weight $\lambda_{\mathrm{margin}}$.
        \Ensure Enhanced CLIP visual encoder $E_\phi$.
        \State Keep $G$ and the VAE frozen throughout training.

        \Function{BuildInputs}{$\{\mathbf I_b\}_{b=1}^{B},\mathcal T$}
            \State Encode each image $\mathbf I_b$ with the frozen VAE to obtain its clean latent $\mathbf z_{b,0}$.
            \ForAll{$b\in\{1,\ldots,B\}$ and $t\in\mathcal T$}
                \State Independently sample $\boldsymbol\epsilon_{b,t}\sim\mathcal N(\mathbf0,\mathbf I_{D_z})$.
                \State $\mathbf z_{b,t}\gets
                \sqrt{\bar\alpha_t}\,\mathbf z_{b,0}
                +\sqrt{1-\bar\alpha_t}\,\boldsymbol\epsilon_{b,t}$.
            \EndFor
            \State \Return $\mathcal U=\{(\mathbf z_{b,t},t,\boldsymbol\epsilon_{b,t})\}_{b=1,\ldots,B;\,t\in\mathcal T}$.
        \EndFunction

        \Function{RecLoss}{$\mathcal U,\{\mathbf c_b\}_{b=1}^{B},\mathcal T$}
            \State $\widehat{\boldsymbol\epsilon}_{b,t}\gets
            G(\mathbf z_{b,t},t;\mathbf c_b)$
            for all $b$ and $t\in\mathcal T$, in one batched evaluation.
            \State \Return $\dfrac{1}{B|\mathcal T|D_z}
            \sum_{b=1}^{B}\sum_{t\in\mathcal T}
            \|\widehat{\boldsymbol\epsilon}_{b,t}-\boldsymbol\epsilon_{b,t}\|_2^2$.
        \EndFunction

        \Statex \textcolor{sgfstageone}{\(\triangleright\)\ \textbf{Stage 1: Projector training}}
        \State Freeze $E_\phi$; train $P_\omega$.
        \For{$\tau=1,\ldots,T_1$}
            \State Sample $\{\mathbf I_b\}_{b=1}^{B}\sim\mathcal D$;
            $\quad\mathcal T\gets\{t_1,\ldots,t_{\kappa_1(\tau)}\}$.
            \State $\mathcal U\gets\Call{BuildInputs}{\{\mathbf I_b\}_{b=1}^{B},\mathcal T}$;
            $\quad\mathbf c_b\gets P_\omega(E_\phi(\mathbf I_b))$.
            \State $\mathcal L_{\mathrm{rec}}\gets
            \Call{RecLoss}{\mathcal U,\{\mathbf c_b\},\mathcal T}$;
            $\quad\mathcal L_{\mathrm{stage1}}\gets\mathcal L_{\mathrm{rec}}$.
            \If{Margin regularization is enabled}
                \State Sample a random batch permutation $\pi$.
                \State $\mathcal L_{\mathrm{shuf}}\gets
                \Call{RecLoss}{\mathcal U,\{\mathbf c_{\pi(b)}\},\mathcal T}$.
                \State $\mathcal L_{\mathrm{margin}}\gets
                [m-(\mathcal L_{\mathrm{shuf}}-\mathcal L_{\mathrm{rec}})]_+$.
                \State $\mathcal L_{\mathrm{stage1}}\gets
                \mathcal L_{\mathrm{rec}}
                +\lambda_{\mathrm{margin}}\mathcal L_{\mathrm{margin}}$.
            \EndIf
            \State Update $\omega$ using $\nabla_\omega\mathcal L_{\mathrm{stage1}}$.
        \EndFor

        \Statex \textcolor{sgfstageone}{\(\triangleright\)\ \textbf{Stage 2: CLIP refinement}}
        \State Freeze $P_\omega$; enable LoRA training in $E_\phi$.
        \For{$\tau=1,\ldots,T_2$}
            \State Sample $\{\mathbf I_b\}_{b=1}^{B}\sim\mathcal D$;
            $\quad\mathcal T\gets\{t_1,\ldots,t_{\kappa_2(\tau)}\}$.
            \State $\mathcal U\gets\Call{BuildInputs}{\{\mathbf I_b\}_{b=1}^{B},\mathcal T}$;
            $\quad\mathbf c_b\gets P_\omega(E_\phi(\mathbf I_b))$.
            \State $\mathcal L_{\mathrm{rec}}\gets
            \Call{RecLoss}{\mathcal U,\{\mathbf c_b\},\mathcal T}$.
            \State Update $\phi$ through LoRA using $\nabla_\phi\mathcal L_{\mathrm{rec}}$.
        \EndFor
        \State \Return $E_\phi$.
    \end{algorithmic}
\end{algorithm}
\endgroup

\clearpage
\section{Additional Experimental Settings}
\label{app:sgf_settings}

\subsection{CLIP Backbones}
\label{app:sgf_backbones}

We evaluate six backbone configurations spanning three families of pretrained vision-language models, covering different model sizes, input resolutions, and pretraining objectives:
\begin{itemize}
    \item \textbf{OpenAI CLIP ViT-L@224 and OpenAI CLIP ViT-L@336}~\citep{radford2021learning}. OpenAI CLIP jointly trains image and text encoders with a contrastive objective that aligns matched image-text pairs and separates mismatched pairs. This alignment supports zero-shot recognition through similarity between image and text embeddings. 

    \item \textbf{MetaCLIP ViT-L@224 and MetaCLIP ViT-H@224}~\citep{xu2024demystifying}. MetaCLIP focuses on the role of data curation in CLIP pretraining. It uses metadata to filter image-text pairs and balance their distribution across visual concepts, while retaining the contrastive learning framework. 

    \item \textbf{SigLIP ViT-SO@224 and SigLIP ViT-SO@384}~\citep{zhai2023sigmoid}. SigLIP replaces the softmax-based contrastive objective with a pairwise sigmoid loss that distinguishes matched from mismatched image-text pairs without global normalization over pairwise similarities.
\end{itemize}

\subsection{Competitors}
\label{app:sgf_competitors}

We compare \textsc{SGF} with the original pretrained encoders and four generative-feedback methods that differ in their conditioning mechanisms, reconstruction objectives, and training procedures:
\begin{itemize}
    \item \textbf{Original CLIPs} denotes each pretrained backbone without additional refinement. Its original image and text encoders provide the reference performance for measuring improvements from generative feedback.

    \item \textbf{DIVA}~\citep{wang2024diva} uses a pretrained text-to-image diffusion model as a visual assistant for CLIP. Its visual dense recap strategy incorporates local patch information alongside global visual features to condition image reconstruction. The denoising loss is backpropagated to refine CLIP, while the diffusion model remains frozen. This refinement uses images without requiring paired text and is performed through end-to-end optimization.

    \item \textbf{GenHancer}~\citep{ma2025genhancer} studies how conditioning and denoising configurations affect visual representation enhancement. It uses global CLIP features as conditions and trains lightweight generative models from scratch. In its two-stage procedure, the projector and denoiser are first trained with CLIP frozen; the visual encoder is then refined using reconstruction feedback. The framework supports both continuous and discrete denoising models.

    \item \textbf{un$^2$CLIP}~\citep{li2025un2clip} refines CLIP by inverting an unCLIP generator, which reconstructs images directly from CLIP image embeddings. Because the generator already accepts embeddings in the corresponding CLIP space, the framework requires no additional alignment projector. During refinement, the generator remains frozen and the image encoder is optimized through the denoising objective, aiming to capture more visual details while preserving compatibility with the original text encoder.

    \item \textbf{DCR}~\citep{han2026dcr} introduces contrastive supervision into diffusion-based reconstruction to balance fine-grained perception and discriminative ability. It contrasts noise predictions obtained under conditions from the original image, an augmented view, and other images, while also incorporating the ground-truth noise as a positive target. With the diffusion model frozen, DCR first trains the alignment projector and then fixes it to refine the CLIP visual encoder.
\end{itemize}

\subsection{Evaluation of Efficiency}
\label{app:sgf_efficiency}

We report training sample counts, directly measured training costs, and GPU memory under each baseline's official configuration. Measurements use NVIDIA RTX 4090 GPUs, with configurations distributed across multiple devices when needed. SGF fits on one RTX 4090. Table~\ref{tab:efficiency} reports the measured costs for each stage and overall.

Training sample counts represent processed samples across parameter updates, including both stages when applicable. GPU hours are the sum of device-hours across the participating GPUs: for a run using a fixed number of GPUs throughout, this equals the number of GPUs multiplied by elapsed training time. Overall training time includes all stages. Reported memory is the total across GPUs with duplicate copies of model parameters removed. For two-stage methods, the overall memory is the larger stage-specific value.

\subsection{Evaluation of Fine-Grained Perception}
\label{app:sgf_mmvp}

We use MMVP-VLM~\citep{tong2024eyes} to assess fine-grained image-text discrimination. A pair is correct only if both image-text matches are correct. We report pair accuracy for nine visual patterns: orientation and direction; presence of specific features; state and condition; quantity and count; positional and relational context; color and appearance; structural and physical characteristics; texts; and viewpoint and perspective. The overall score is the average across these categories. Original and enhanced versions of each backbone follow the same evaluation protocol.

To assess downstream performance, we further evaluate MLLMs built with Vicuna-7B and enhanced CLIP visual encoders on the following benchmarks:
\begin{itemize}
    \item \textbf{NaturalBench}~\citep{li2024naturalbench} evaluates visual understanding using groups of two images and two questions whose answers differ across images, requiring attention to visual details. We report four metrics: \emph{Acc} measures accuracy over individual image-question pairs; \emph{Q-Acc} requires a question to be answered correctly for both images; \emph{I-Acc} requires both questions to be answered correctly for an image; and \emph{G-Acc} requires all four answers in a group to be correct.

    \item \textbf{POPE}~\citep{li2023evaluating} evaluates object hallucination through yes-or-no questions about object presence. Negative questions concern absent objects selected randomly, by their frequency in the dataset, or by their co-occurrence with objects present in the image. We report scores for these three settings: random, popular, and adversarial, abbreviated as \emph{rand}, \emph{pop}, and \emph{adv}, respectively.

    \item \textbf{HallusionBench}~\citep{guan2024hallusionbench} evaluates visual reasoning failures involving language hallucination and visual illusion. Its image-question groups assess whether models interpret visual content correctly and respond consistently when visual evidence changes. We report the score denoted by \emph{Hallusion Avg.} in the main paper.
\end{itemize}

\section{Additional Experimental Results}
\label{app:sgf_additional_results}

\subsection{Additional Quantitative Results}
\label{app:sgf_quantitative_results}
Here, we provide additional quantitative results about \textsc{SGF}.

\begin{figure}[t]
    \centering
    \begin{subfigure}[t]{0.32\linewidth}
        \centering
        \includegraphics[width=\linewidth]{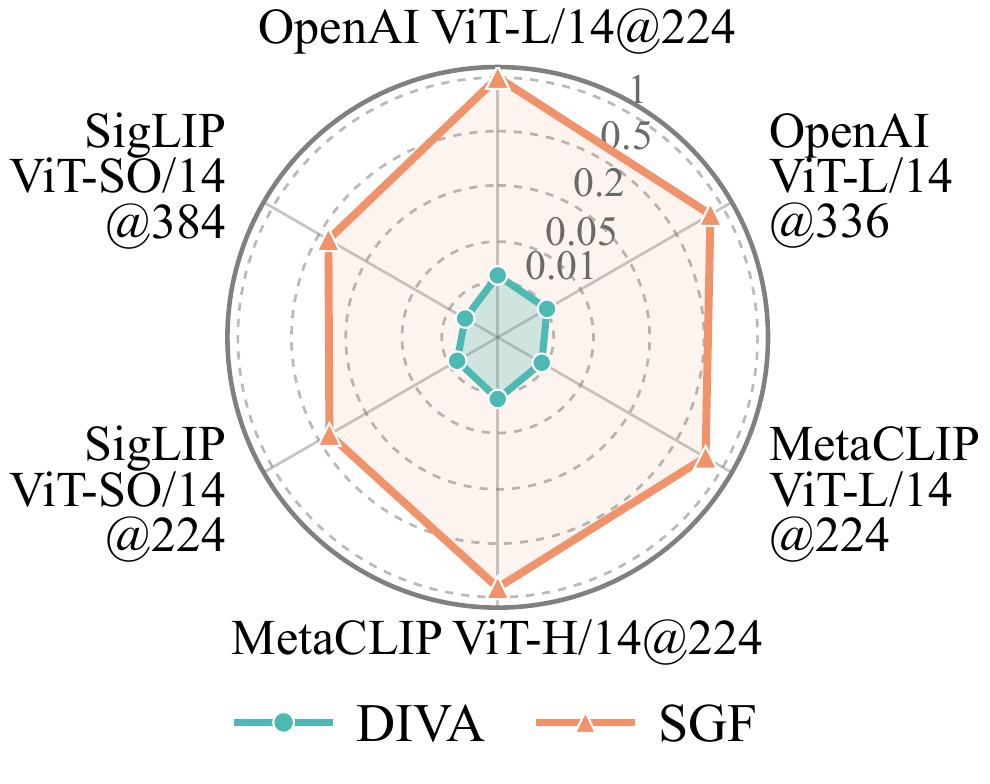}
    \end{subfigure}
    \hfill
    \begin{subfigure}[t]{0.32\linewidth}
        \centering
        \includegraphics[width=\linewidth]{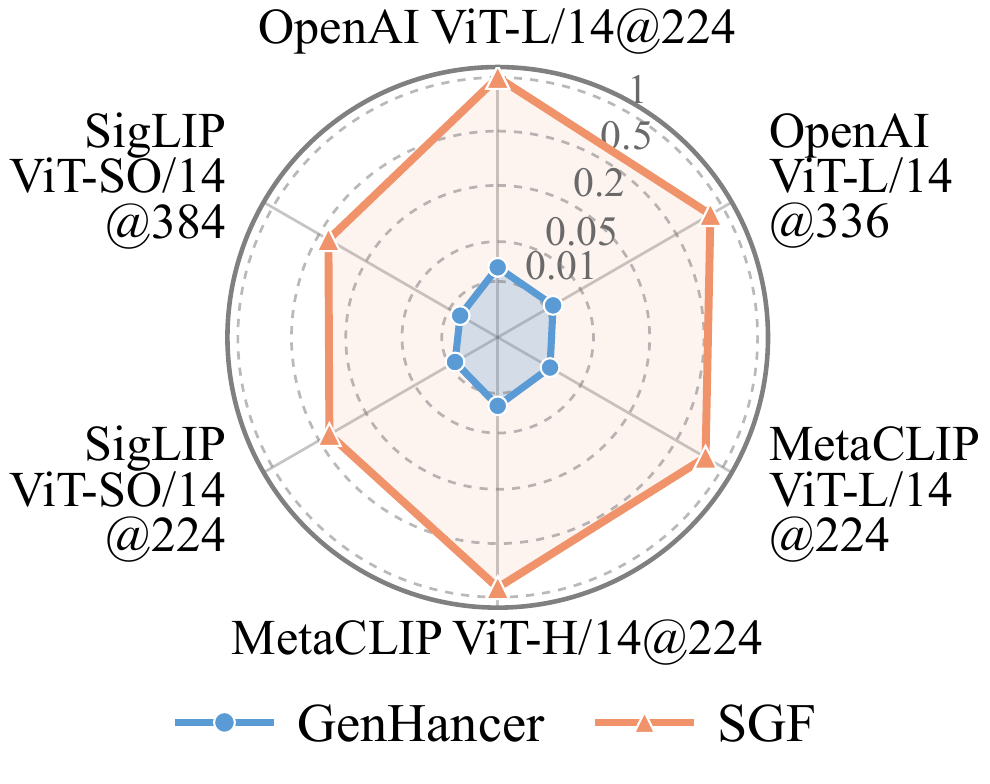}
    \end{subfigure}
    \hfill
    \begin{subfigure}[t]{0.32\linewidth}
        \centering
        \includegraphics[width=\linewidth]{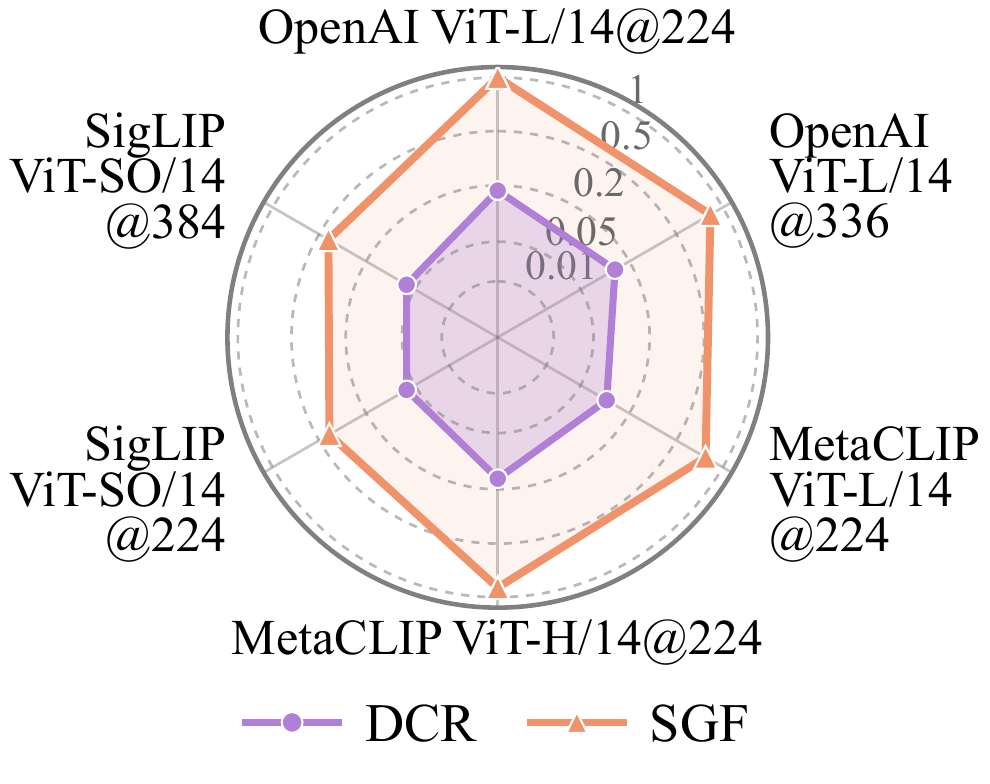}
    \end{subfigure}
    \caption{MMVP score gains over the original encoders per 1K training samples across six CLIP backbones. Values are normalized by the global maximum across all compared methods and backbones. Higher values indicate greater sample efficiency.}
    \label{fig:radar1}
\end{figure}
\noindent\textbf{Sample efficiency.}
Fig.~\ref{fig:radar1} compares the MMVP-VLM score gain per 1K training samples, defined as
\begin{equation}
    \text{Gain per 1K samples}
    =
    \frac{\text{MMVP score after training} - \text{Original MMVP score}}
         {\text{Total training samples (K)}}.
    \label{eq:app_sample_efficiency}
\end{equation}
The sample count covers the full training process, we divide these ratios by the global maximum across all compared methods and backbones. \textsc{SGF} achieves greater gains per training sample, demonstrating more effective use of the training data.

\begin{figure}[t]
    \centering
    \begin{subfigure}[t]{0.32\linewidth}
        \centering
        \includegraphics[width=\linewidth]{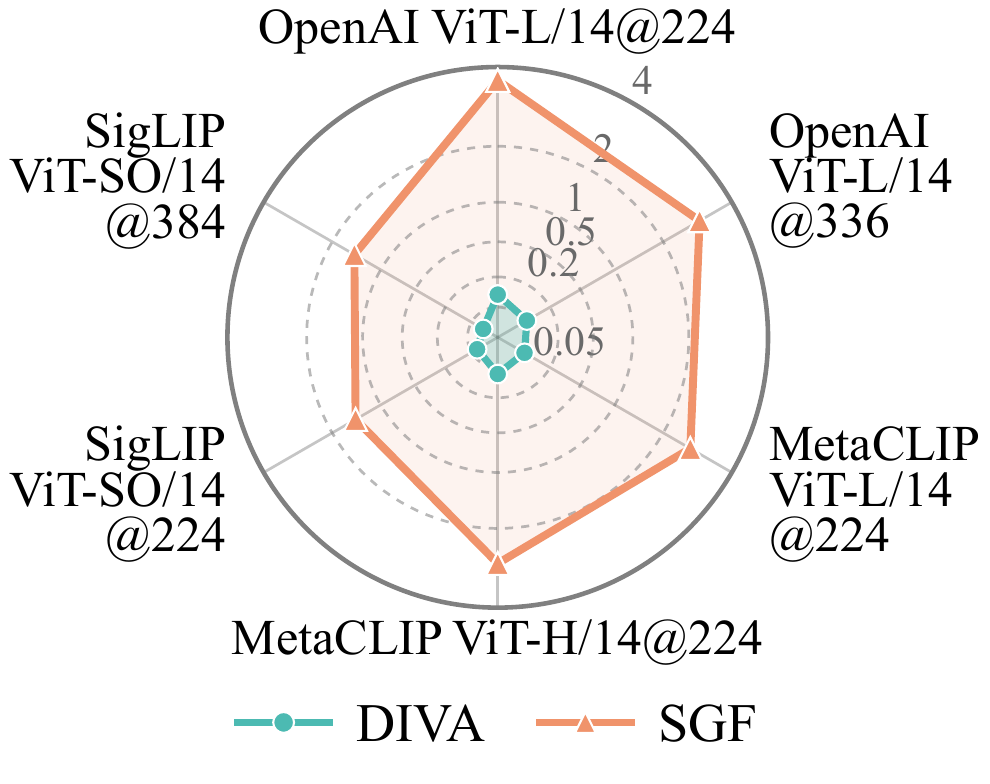}
    \end{subfigure}
    \hfill
    \begin{subfigure}[t]{0.32\linewidth}
        \centering
        \includegraphics[width=\linewidth]{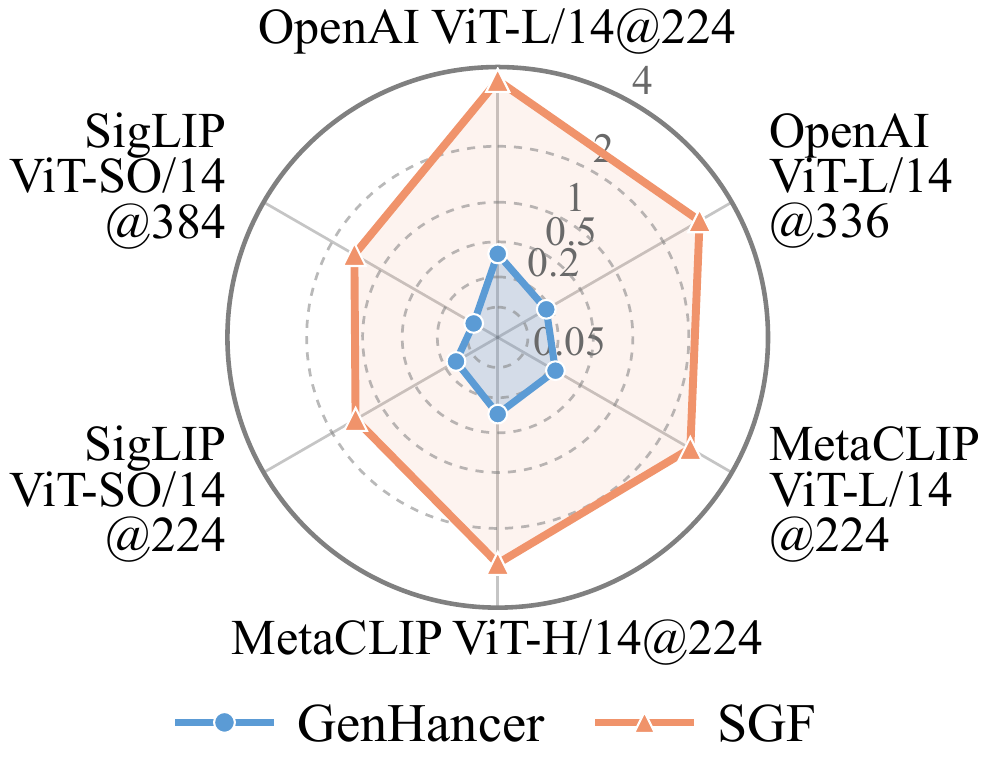}
    \end{subfigure}
    \hfill
    \begin{subfigure}[t]{0.32\linewidth}
        \centering
        \includegraphics[width=\linewidth]{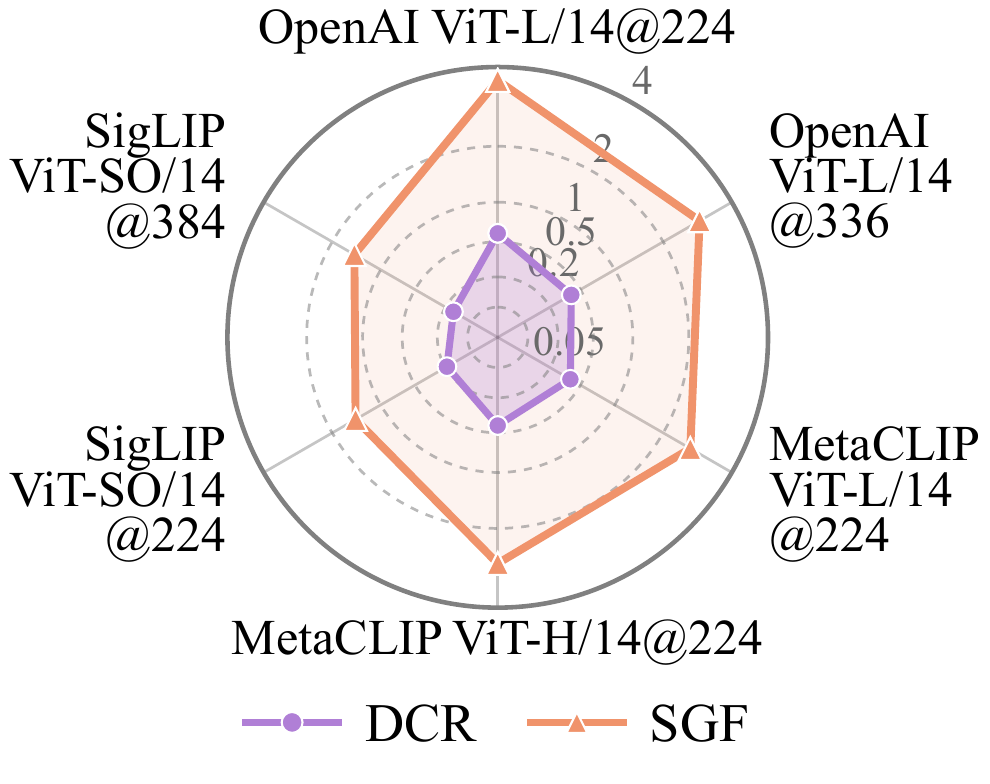}
    \end{subfigure}
    \caption{MMVP-VLM score gains over the original encoders per measured GPU hour across six CLIP backbones. Higher values indicate greater computational efficiency.}
    \label{fig:radar2}
\end{figure}
\noindent\textbf{Computational efficiency.}
Fig.~\ref{fig:radar2} compares the MMVP-VLM score gain per GPU hour, defined as
\begin{equation}
    \text{Gain per GPU hour}
    =
    \frac{\text{MMVP score after training} - \text{Original MMVP score}}
         {\text{Total training cost (GPU hours)}}.
    \label{eq:app_compute_efficiency}
\end{equation}
The training cost includes all stages. \textsc{SGF} achieves greater improvements per GPU hour, showing that its sample efficiency is accompanied by higher computational efficiency.

We omit un$^2$CLIP~\citep{li2025un2clip} from both comparisons because it does not report results for MetaCLIP ViT-L/H@224 or SigLIP ViT-SO@224.

\FloatBarrier
\subsection{Controlled Comparisons of Training Budget and Generator}
\label{app:ext_budget}
\label{app:ext_generator}

\noindent\textbf{Equal training-sample budget.}
We restrict every method to 84K processed training samples and tune the baselines for this smaller budget, including moderate learning-rate increases and batch-size reductions. Table~\ref{tab:ext_budget} reports average MMVP-VLM scores across six backbone configurations. These controls complement the comparisons using the baselines' official training budgets: under the same sample budget, SGF consistently achieves higher scores than the adapted baselines.

\begin{table}[!htbp]
    \centering
    \caption{Average MMVP-VLM scores with a fixed budget of 84K processed training samples. All trained methods are adapted and tuned for this budget.}
    \label{tab:ext_budget}
    \small
    \renewcommand{\arraystretch}{1.12}
    \begin{tabular*}{\linewidth}{@{\extracolsep{\fill}}lrrrrrr@{}}
        \toprule
        Backbone & Original & DIVA & GenHancer & un$^2$CLIP & DCR & SGF \\
        \midrule
        OpenAI ViT-L/14@224  & 19.2 & 23.7 & 23.0 & 24.4 & 20.7 & \textbf{33.3} \\
        OpenAI ViT-L/14@336  & 20.0 & 18.5 & 21.5 & 21.5 & 22.2 & \textbf{31.9} \\
        MetaCLIP ViT-L/14@224 & 23.7 & 24.4 & 28.9 & -- & 26.7 & \textbf{34.8} \\
        MetaCLIP ViT-H/14@224 & 25.2 & 26.7 & 28.2 & -- & 28.9 & \textbf{37.8} \\
        SigLIP ViT-SO/14@224 & 37.8 & 38.5 & 39.3 & -- & 38.5 & \textbf{43.7} \\
        SigLIP ViT-SO/14@384 & 37.0 & 37.0 & 41.5 & -- & 40.7 & \textbf{43.0} \\
        \bottomrule
    \end{tabular*}
\end{table}

\begin{figure}[!htbp]
    \centering
    \includegraphics[width=0.45\linewidth]{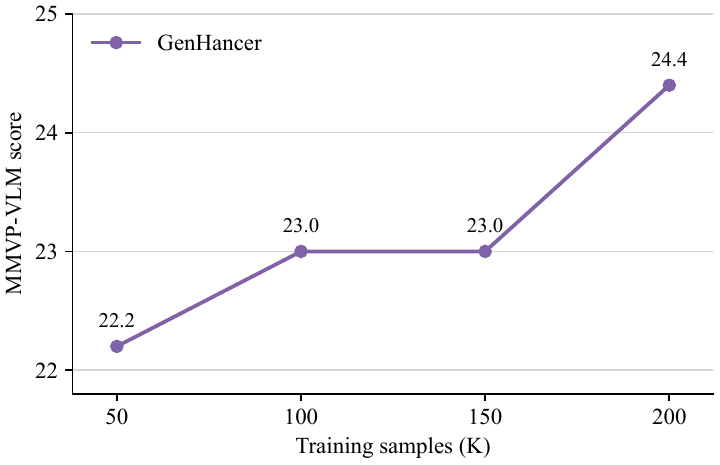}
    \caption{GenHancer's average MMVP-VLM score at processed-sample budgets of 50K, 100K, 150K, and 200K.}
    \label{fig:ext_genhancer_budget}
\end{figure}

We additionally vary GenHancer's training-sample budget (Fig.~\ref{fig:ext_genhancer_budget}).

\noindent\textbf{Controlling for the generator.}
To separate the effects of the feedback method and the generator, we also adapt DIVA, GenHancer, and DCR to Infinity and train these variants on 84K samples. For DIVA and DCR, Infinity replaces the pretrained denoising model. For GenHancer, a frozen Infinity model replaces the small denoiser originally trained in Stage~1. We tune these variants for the limited sample budget. We do not include an Infinity-based un$^2$CLIP variant because its formulation relies on a specific generator. Table~\ref{tab:ext_generator} shows that using Infinity alone does not close the performance gap to SGF.

\begin{table}[!htbp]
    \centering
    \caption{Average MMVP-VLM scores using Infinity and the same 84K-sample budget. DIVA, GenHancer, and DCR denote their Infinity-adapted variants.}
    \label{tab:ext_generator}
    \small
    \renewcommand{\arraystretch}{1.12}
    \begin{tabular*}{0.95\linewidth}{@{\extracolsep{\fill}}lrrrrr@{}}
        \toprule
        Backbone & Original & DIVA & GenHancer & DCR & SGF \\
        \midrule
        OpenAI ViT-L/14@224 & 19.2 & 22.2 & 22.2 & 21.5 & \textbf{33.3} \\
        OpenAI ViT-L/14@336 & 20.0 & 20.0 & 23.7 & 20.7 & \textbf{31.9} \\
        \bottomrule
    \end{tabular*}
\end{table}

\FloatBarrier
\subsection{Applying SGF to Existing Feedback Frameworks}
\label{app:ext_transfer}

We also incorporate SGF into existing generative-feedback frameworks and evaluate OpenAI CLIP ViT-L/14@224 with a budget of 84K processed samples. Table~\ref{tab:ext_transfer} reports the results alongside the corresponding limited-budget baselines from Table~\ref{tab:ext_budget}. Under the same 84K-sample budget, adding SGF improves each framework's MMVP-VLM score over its corresponding baseline.

\begin{table}[!htbp]
    \centering
    \caption{Applying SGF to existing frameworks on OpenAI CLIP ViT-L/14@224 under the same 84K-sample budget. Values are average MMVP-VLM scores.}
    \label{tab:ext_transfer}
    \small
    \renewcommand{\arraystretch}{1.12}
    \begin{tabular*}{0.8\linewidth}{@{\extracolsep{\fill}}lrrrr@{}}
        \toprule
        & DIVA & GenHancer & un$^2$CLIP & DCR \\
        \midrule
        Without SGF & 23.7 & 23.0 & 24.4 & 20.7 \\
        With SGF & 25.2 & 28.2 & 28.9 & 25.2 \\
        \bottomrule
    \end{tabular*}
\end{table}

\FloatBarrier
\subsection{Representation Collapse and Gradient Conflicts in Existing Methods}
\label{app:ext_cross_method_diagnostics}

\noindent\textbf{Representation collapse.}
We examine DIVA, GenHancer, and DCR, each of which trains a projection layer to condition reconstruction. We exclude un$^2$CLIP from this diagnostic because it does not train such a layer. Table~\ref{tab:ext_cross_method_collapse} reports the average pairwise cosine distance between projected representations at 50K and 200K processed training samples. For DIVA, which uses dense conditioning, we measure the projected CLS tokens. The distance decreases in all three methods, indicating reduced inter-image variation as training progresses. In particular, collapse in DIVA shows that this behavior can also arise under dense conditioning rather than only when a global token is repeated.

\begin{figure}[p]
    \centering
    \setlength{\parskip}{0pt}
    \begin{subfigure}[t]{0.75\linewidth}
        \centering
        \includegraphics[width=\linewidth]{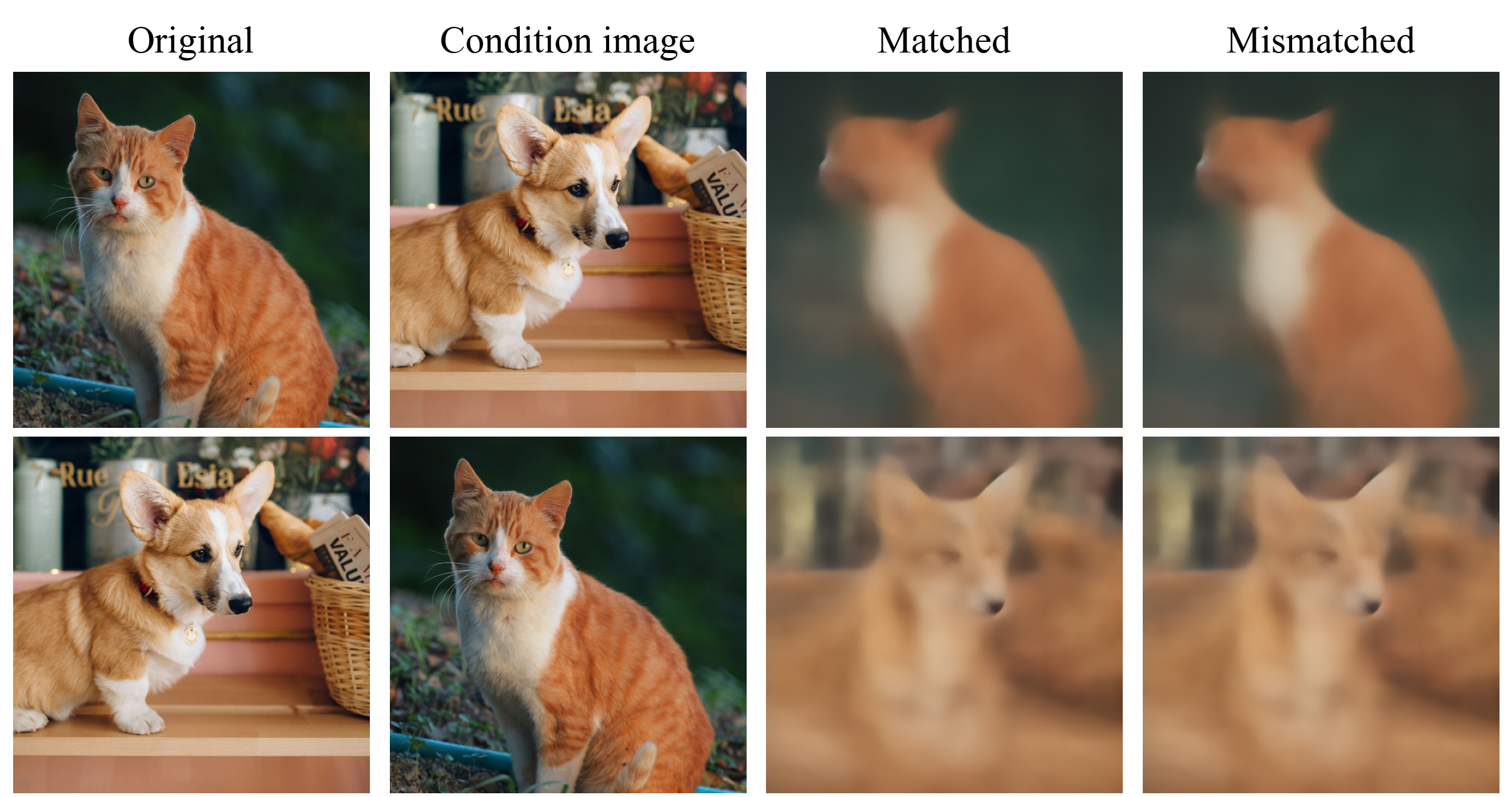}
        \captionsetup{skip=2pt}
        \caption{DIVA}
        \label{fig:ext_mismatch_diva}
    \end{subfigure}\par\smallskip
    \begin{subfigure}[t]{0.75\linewidth}
        \centering
        \includegraphics[width=\linewidth]{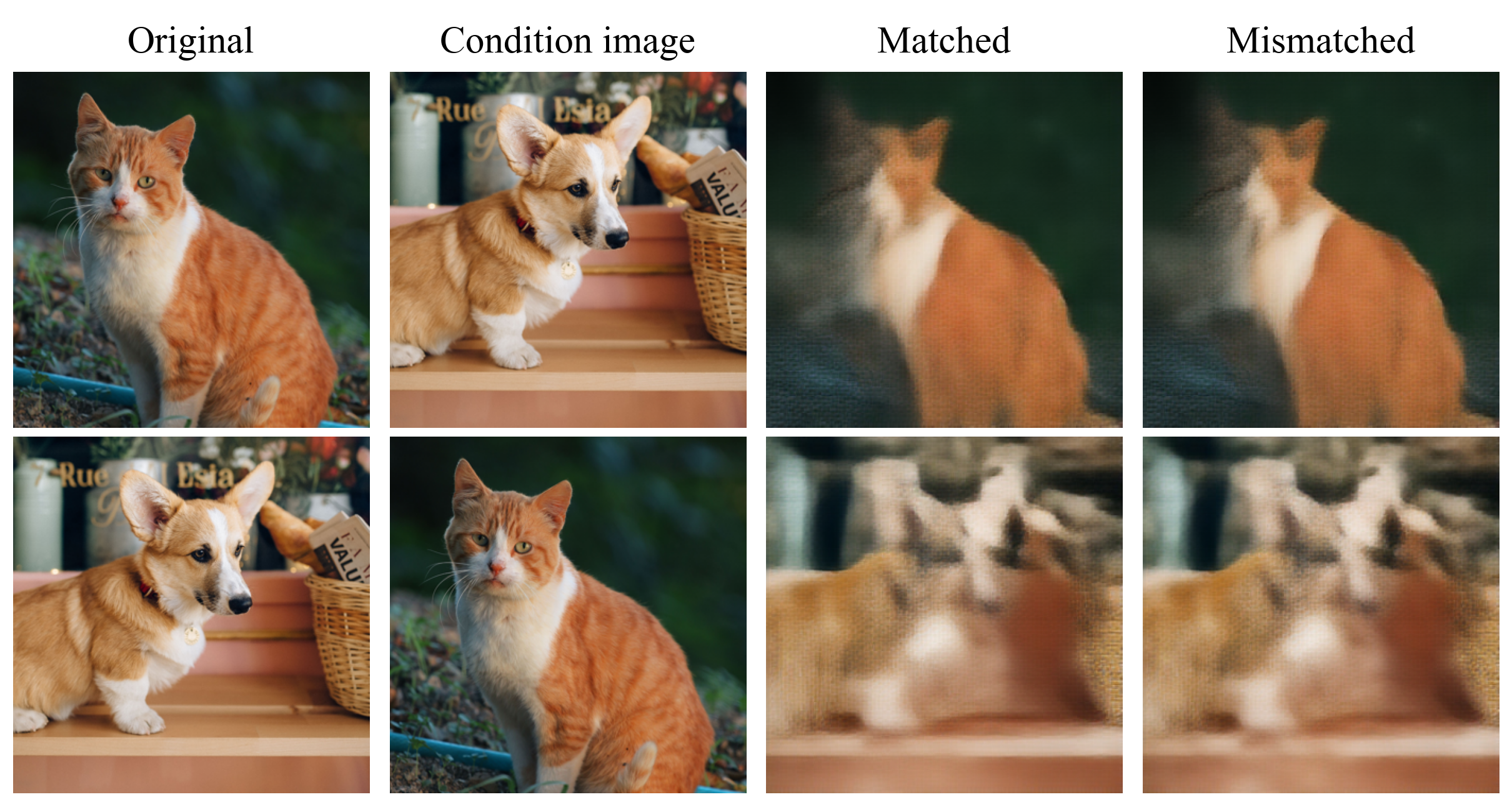}
        \captionsetup{skip=2pt}
        \caption{GenHancer}
        \label{fig:ext_mismatch_genhancer}
    \end{subfigure}\par\smallskip
    \begin{subfigure}[t]{0.75\linewidth}
        \centering
        \includegraphics[width=\linewidth]{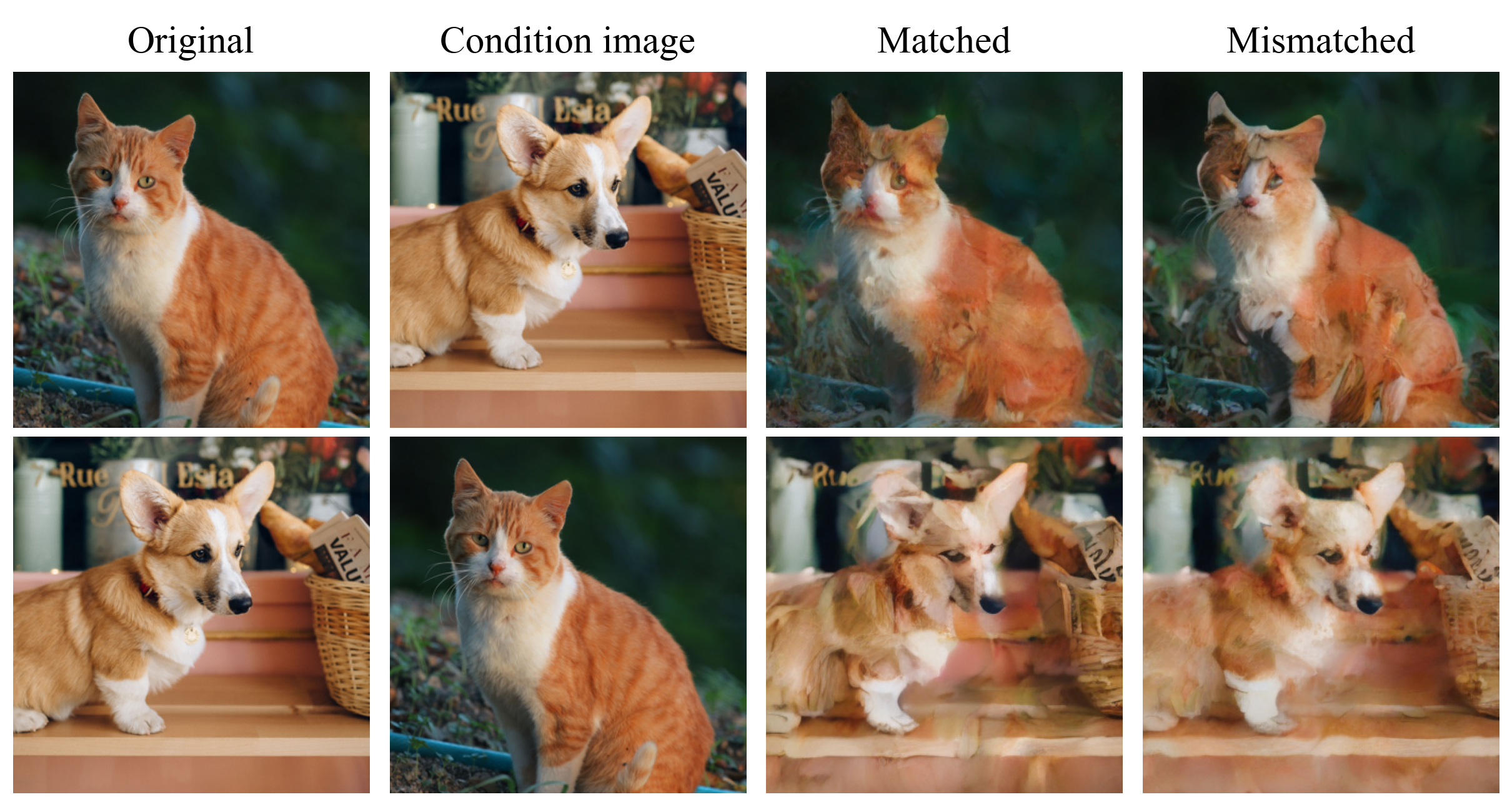}
        \captionsetup{skip=2pt}
        \caption{DCR}
        \label{fig:ext_mismatch_dcr}
    \end{subfigure}
    \caption{Reconstruction under matched and mismatched image conditions in DIVA, GenHancer, and DCR. Each row shows the original image, the image supplying the mismatched condition, and reconstructions using matched and mismatched conditions, from left to right. In these examples, matched and mismatched reconstructions retain similar coarse content, although some details change.}
    \label{fig:ext_condition_mismatch}
\end{figure}

Reconstruction in all three methods is also relatively insensitive to mismatched conditions (Fig.~\ref{fig:ext_condition_mismatch}), consistent with insufficient use of image-specific information in those conditions. As a complementary control, swapping intermediate visual inputs while holding conditions fixed produces substantial reconstruction changes. These observations support the interpretation that intermediate visual inputs and pretrained generator priors can supply substantial reconstruction information, weakening the incentive to preserve image-specific conditions.

\begin{table}[!htbp]
    \centering
    \caption{Average pairwise cosine distance between projected representations in existing feedback methods. Lower distances indicate less inter-image variation. DIVA is measured using its projected CLS tokens.}
    \label{tab:ext_cross_method_collapse}
    \small
    \renewcommand{\arraystretch}{1.12}
    \begin{tabular*}{0.75\linewidth}{@{\extracolsep{\fill}}lrrr@{}}
        \toprule
        Processed samples & DIVA & GenHancer & DCR \\
        \midrule
        50K & 0.72 & 0.56 & 0.50 \\
        200K & 0.20 & 0.28 & 0.08 \\
        \bottomrule
    \end{tabular*}
\end{table}

\begin{figure}[!htbp]
    \centering
    \begin{subfigure}[t]{0.24\linewidth}
        \centering
        \includegraphics[width=\linewidth]{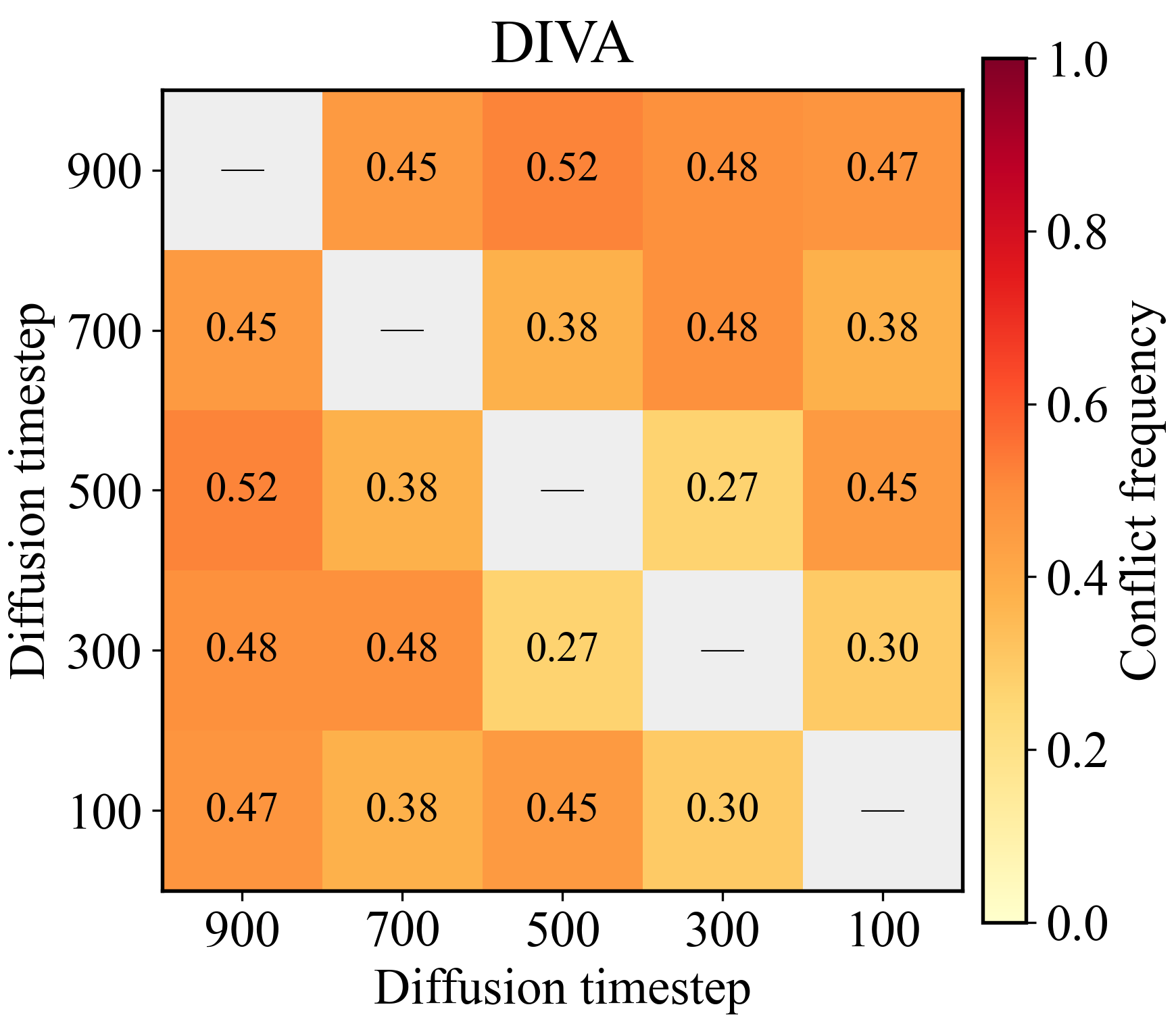}
        \caption{DIVA}
        \label{fig:ext_conflict_diva}
    \end{subfigure}\hfill
    \begin{subfigure}[t]{0.24\linewidth}
        \centering
        \includegraphics[width=\linewidth]{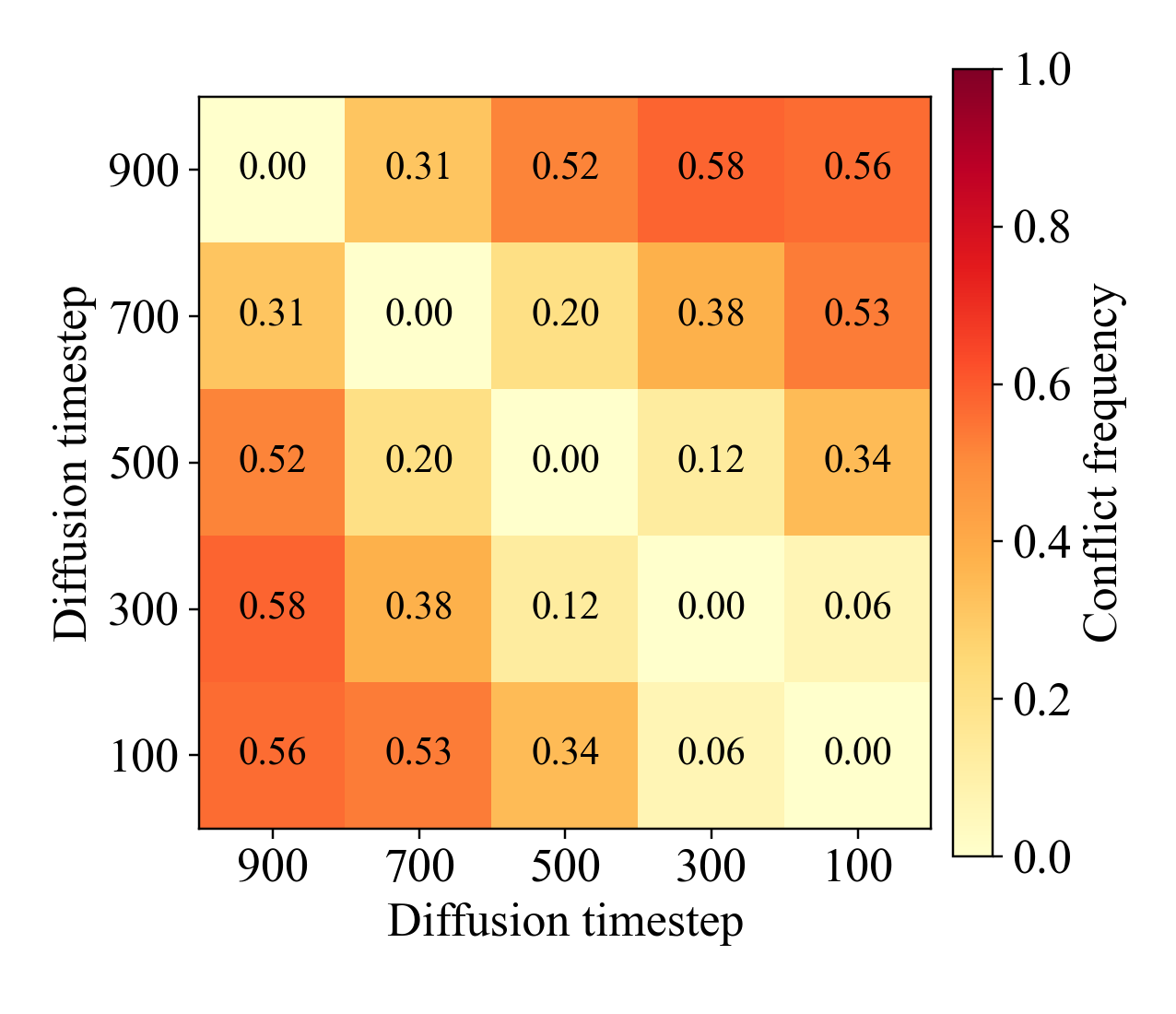}
        \caption{GenHancer}
        \label{fig:ext_conflict_genhancer}
    \end{subfigure}\hfill
    \begin{subfigure}[t]{0.24\linewidth}
        \centering
        \includegraphics[width=\linewidth]{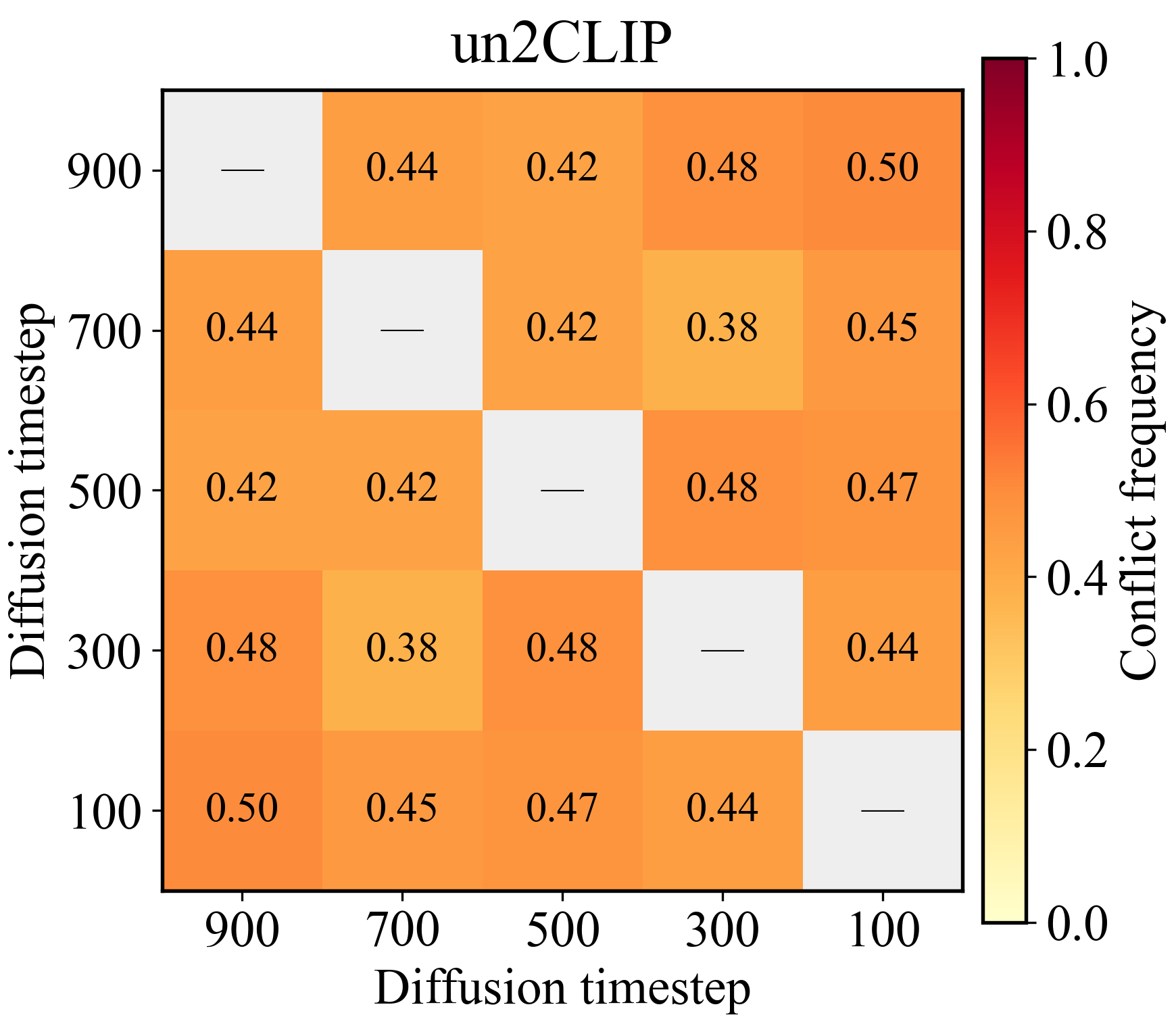}
        \caption{un$^2$CLIP}
        \label{fig:ext_conflict_un2clip}
    \end{subfigure}\hfill
    \begin{subfigure}[t]{0.24\linewidth}
        \centering
        \includegraphics[width=\linewidth]{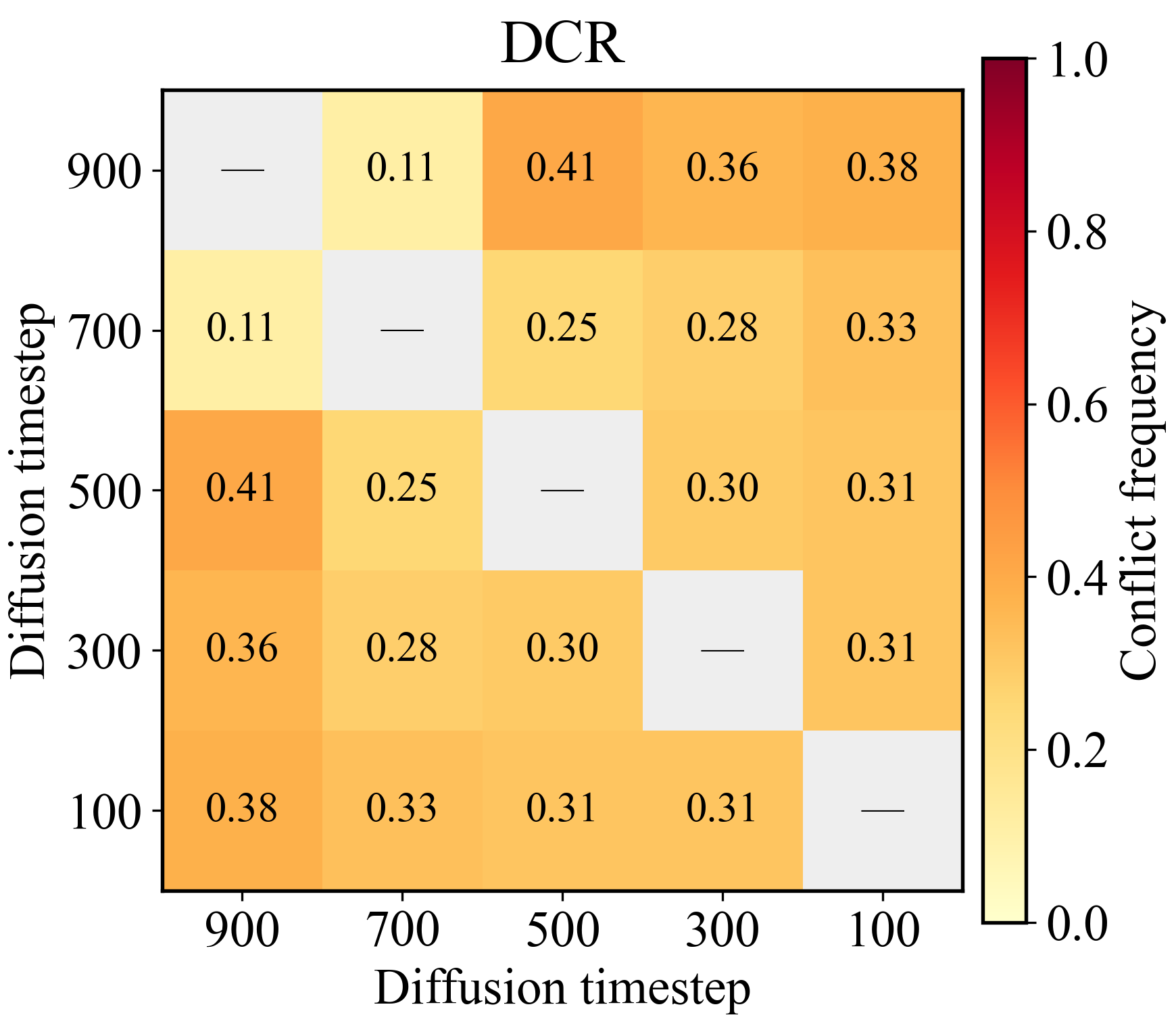}
        \caption{DCR}
        \label{fig:ext_conflict_dcr}
    \end{subfigure}
    \caption{Gradient-conflict frequencies between diffusion timesteps in DIVA, GenHancer, un$^2$CLIP, and DCR. Each off-diagonal entry reports the conflict frequency for a pair of denoising timesteps; darker colors indicate more frequent conflicts.}
    \label{fig:ext_timestep_conflicts}
\end{figure}

\FloatBarrier
\noindent\textbf{Cross-denoising-step gradient conflict.}
Existing diffusion-based feedback methods typically supervise only one or two denoising steps, leaving feedback from other steps unused. Figure~\ref{fig:ext_timestep_conflicts} reports pairwise gradient-conflict frequencies across denoising timesteps in DIVA, GenHancer, un$^2$CLIP, and DCR. Conflicts occur in all four methods, showing that interference between supervision signals also arises in diffusion-based feedback and motivating progressive integration of these signals. Table~\ref{tab:ext_transfer} further shows that incorporating SGF into existing frameworks improves their fine-grained performance under the same 84K-sample budget.

\FloatBarrier
\subsection{Variation Across Training Seeds}
\label{app:ext_seeds}

We train SGF with three different random seeds for each of three backbone
configurations and report the mean MMVP score and the 95\%
confidence interval based on the Student $t$-distribution across the three
runs in Table~\ref{tab:ext_seeds}.
The mean score improves over the corresponding original encoder in each
configuration.
These means summarize three training runs and are reported separately
from the individual-checkpoint scores in the main comparison table.

\begin{table}[!htbp]
    \centering
    \small
    \setlength{\tabcolsep}{8pt}
    \renewcommand{\arraystretch}{1.15}
    \caption{MMVP results across training seeds. SGF entries are means with 95\% confidence intervals based on the Student $t$-distribution across three training runs. Original entries are pretrained reference scores.}
    \label{tab:ext_seeds}
    \begin{tabular}{@{}llrc@{}}
        \toprule
        Backbone & Method & MMVP Avg. & 95\% CI \\
        \midrule
        OpenAI ViT-L/14@224 & Original & 19.2 & -- \\
        OpenAI ViT-L/14@224 & SGF & 32.8 & [30.8, 34.8] \\
        \midrule
        OpenAI ViT-L/14@336 & Original & 20.0 & -- \\
        OpenAI ViT-L/14@336 & SGF & 31.4 & [30.2, 32.5] \\
        \midrule
        MetaCLIP ViT-L/14@224 & Original & 23.7 & -- \\
        MetaCLIP ViT-L/14@224 & SGF & 35.3 & [31.5, 39.1] \\
        \bottomrule
    \end{tabular}
\end{table}

\FloatBarrier
\subsection{Additional Component Analyses}
\label{app:ext_component_analyses}

\noindent\textbf{Representation diversity.}
We further examine the effect of margin regularization using Vendi Score
and 5-nearest-neighbor (5-NN) cosine distance.
Vendi Score measures global diversity through the spectral entropy of the
cosine similarity matrix, retaining the shared mean component.
The 5-NN metric averages the cosine distance from each image representation
to its five nearest neighbors and measures local crowding.
Both metrics increase with margin regularization
(Table~\ref{tab:ext_mr_diversity}), indicating more diverse
representations globally and less crowding locally.

\begin{table}[!htbp]
    \centering
    \small
    \setlength{\tabcolsep}{12pt}
    \renewcommand{\arraystretch}{1.15}
    \caption{Effect of margin regularization on representation diversity. Higher values are better for both metrics.}
    \label{tab:ext_mr_diversity}
    \begin{tabular}{@{}lrr@{}}
        \toprule
        Setting & Vendi Score $\uparrow$ & 5-NN Distance $\uparrow$ \\
        \midrule
        Without margin regularization & 1.302 & 0.014 \\
        With margin regularization & \textbf{1.554} & \textbf{0.023} \\
        \bottomrule
    \end{tabular}
\end{table}

\noindent\textbf{Activation schedule.}
We compare the Hierarchical Boosting schedule with uniformly spaced
scale activation, reverse scheduling, and a variant that perturbs the
original activation points by $\pm10\%$.
Table~\ref{tab:ext_hb_schedule} shows that the standard schedule
achieves the highest MMVP score.
Uniform and reverse scheduling yield lower scores, highlighting the
importance of both the coarse-to-fine order and the allocation of
training intervals.
Meanwhile, the perturbed schedule shows that, as long as this allocation broadly follows the principles described in the paper, small perturbations have little effect on performance, suggesting robustness to variations in the schedule.

\begin{table}[!htbp]
    \centering
    \small
    \setlength{\tabcolsep}{16pt}
    \renewcommand{\arraystretch}{1.15}
    \caption{MMVP scores under alternative Hierarchical Boosting schedules. Original denotes the pretrained encoder.}
    \label{tab:ext_hb_schedule}
    \begin{tabular}{@{}lr@{}}
        \toprule
        Setting & MMVP Score \\
        \midrule
        Original & 20.0 \\
        Uniformly spaced activation & 25.9 \\
        Reverse scheduling & 21.5 \\
        Perturbed activation points ($\pm10\%$) & 29.6 \\
        Hierarchical Boosting & \textbf{31.9} \\
        \bottomrule
    \end{tabular}
\end{table}

\FloatBarrier
\subsection{Additional Qualitative Results}
\label{app:sgf_qualitative_results}
\begin{figure}[h]
    \centering
    \includegraphics[width=\linewidth]{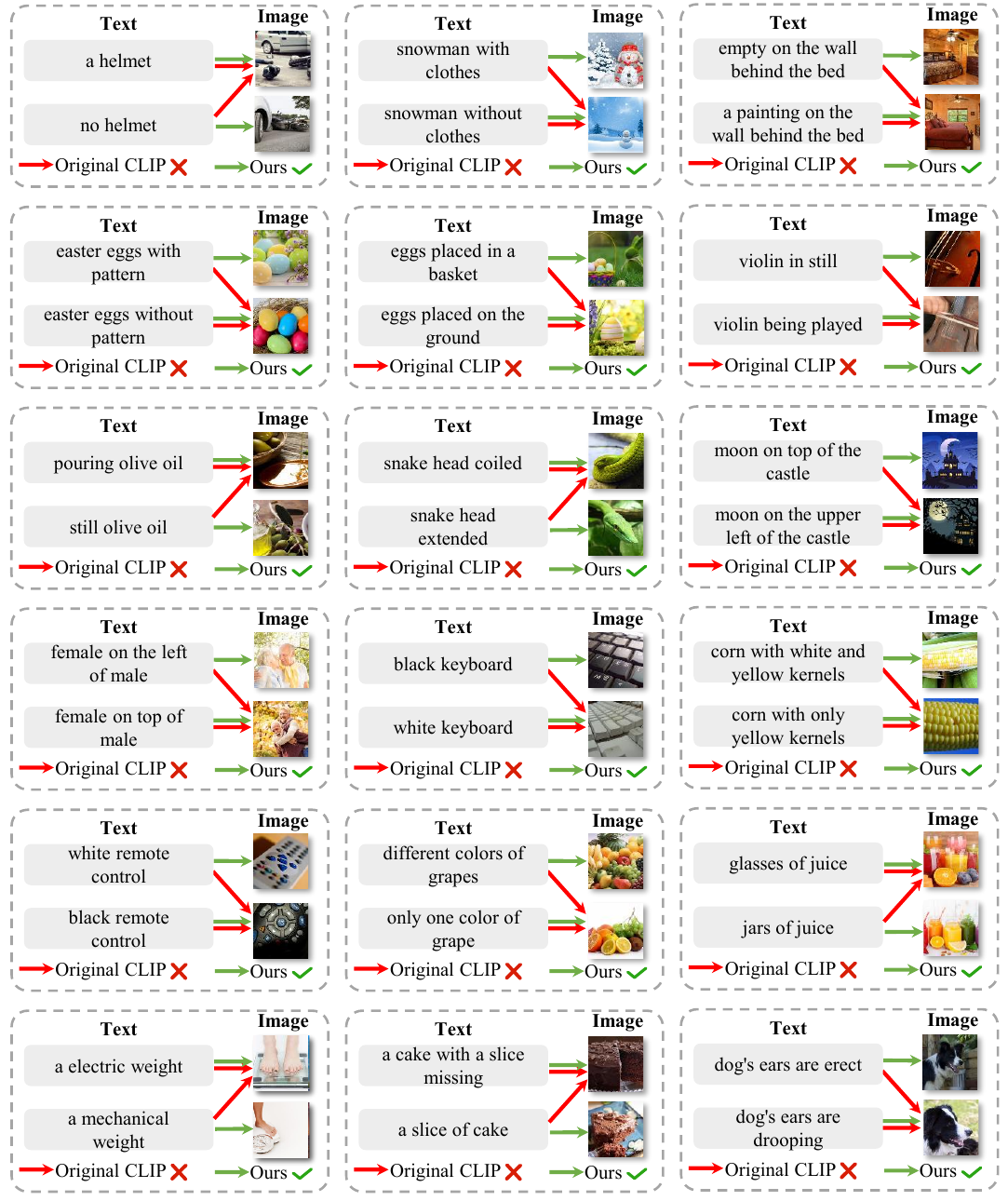}
    \caption{Expanded version of qualitative results on the MMVP-VLM benchmark. The predictions  from the original CLIP and SGF improved version are indicated by red and green arrows,  respectively. The improved CLIP effectively addresses the original model's limitations in capturing fine-grained visual details.}
    \label{fig:visualization}
\end{figure}

Fig.~\ref{fig:visualization} presents some qualitative examples from the MMVP-VLM benchmark. The results show that SGF enhances fine-grained visual perception.

\FloatBarrier
\section{Future Work}
\label{app:sgf_future_work}

We plan to extend \textsc{SGF} to other tasks that use generative feedback to improve visual and multimodal understanding, broadening its applicability beyond CLIP refinement. We also aim to investigate whether supervision from different generation levels strengthens distinct capabilities, providing deeper insights into how generation enhances understanding.

\end{document}